\documentclass[11pt]{article}

\PassOptionsToPackage{table}{xcolor}

\usepackage[preprint]{acl}

\usepackage{times}
\usepackage{latexsym}

\usepackage[T1]{fontenc}

\usepackage[utf8]{inputenc}

\usepackage{microtype}

\usepackage{inconsolata}

\usepackage{graphicx}

\usepackage{amsmath}
\usepackage{amssymb}
\usepackage{booktabs}
\usepackage{multirow}
\usepackage{adjustbox}
\usepackage{xcolor}
\usepackage{enumitem}
\usepackage{subcaption}
\usepackage{xspace}

\newcommand{\bench}{MuddleBench\xspace}
\newcommand{\nitems}{5{,}383\xspace}
\newcommand{\nmain}{1{,}929\xspace} %
\newcommand{\nmodels}{14\xspace}
\newcommand{\aspan}[1]{\underline{#1}}
\definecolor{cspanShade}{HTML}{D0D0D0}
\newcommand{\cspan}[1]{{\setlength{\fboxsep}{1pt}\colorbox{cspanShade}{\strut #1}}}

\definecolor{cellCC}{HTML}{2C6FB7}
\definecolor{cellAC}{HTML}{86BCE8}
\definecolor{cellCI}{HTML}{D9762B}
\definecolor{cellAI}{HTML}{F2B57A}
\definecolor{cellCCtint}{HTML}{D9EAF9}
\definecolor{cellACtint}{HTML}{EEF5FC}
\definecolor{cellCItint}{HTML}{FBE6D2}
\definecolor{cellAItint}{HTML}{FEF4EA}
\definecolor{celllineCC}{HTML}{2C6FB7}
\definecolor{celllineAC}{HTML}{2C6FB7}
\definecolor{celllineCI}{HTML}{A8520F}
\definecolor{celllineAI}{HTML}{A8520F}
\definecolor{routeA}{HTML}{3A9A5E}
\definecolor{routeB}{HTML}{B8508E}
\definecolor{routeC}{HTML}{3F4B56}
\definecolor{figInk}{HTML}{222222}
\definecolor{figMuted}{HTML}{666666}
\definecolor{figRule}{HTML}{BBBBBB}
\definecolor{figGrid}{HTML}{E6E6E6}
\definecolor{figRef}{HTML}{999999}
\definecolor{figArrow}{HTML}{8C8C8C}
\definecolor{figPanel}{HTML}{F4F4F2}
\newcommand{\cellchip}[1]{{\setlength{\fboxsep}{1pt}\colorbox{cell#1tint}{\textcolor{cellline#1}{#1}}}}

\title{MuddleBench: Benchmarking LLM Agents\\ Across Surface Ambiguity and Information Completeness}

\author{
  \textbf{Beiduo Chen}$^{1,2}$\thanks{Contribution during internship at Tencent.} \quad
  \textbf{Muxi Chen}$^{2}$ \quad
  \textbf{Wenyu Jiang}$^{2}$ \quad
  \textbf{Jianhuan Zhuo}$^{2}$ \\
  \textbf{Tianwen Jiang}$^{2}$ \quad
  \textbf{Qiuyong Xiao}$^{2}$ \quad
  \textbf{Jihong Zhang}$^{2}$\thanks{Corresponding authors.} \quad
  \textbf{Barbara Plank}$^{1}$\footnotemark[2] \\
  $^{1}$MaiNLP, LMU Munich, Germany \quad
  $^{2}$Tencent Hunyuan AI Data, China \\
  {\tt \{\href{mailto:beiduo.chen@lmu.de}{\textcolor{black}{beiduo.chen}}, \href{mailto:b.plank@lmu.de}{\textcolor{black}{b.plank}}\}@lmu.de} \quad \texttt{jihongzhang@tencent.com}
}

\hypersetup{
  pdftitle={MuddleBench: Benchmarking LLM Agents Across Surface Ambiguity and Information Completeness},
  pdfauthor={Beiduo Chen, Muxi Chen, Wenyu Jiang, Jianhuan Zhuo, Tianwen Jiang, Qiuyong Xiao, Jihong Zhang, Barbara Plank}
}

\usepackage{fancyhdr}
\fancypagestyle{hyheader}{%
  \fancyhf{}%
  \fancyhead[L]{\includegraphics[height=22pt]{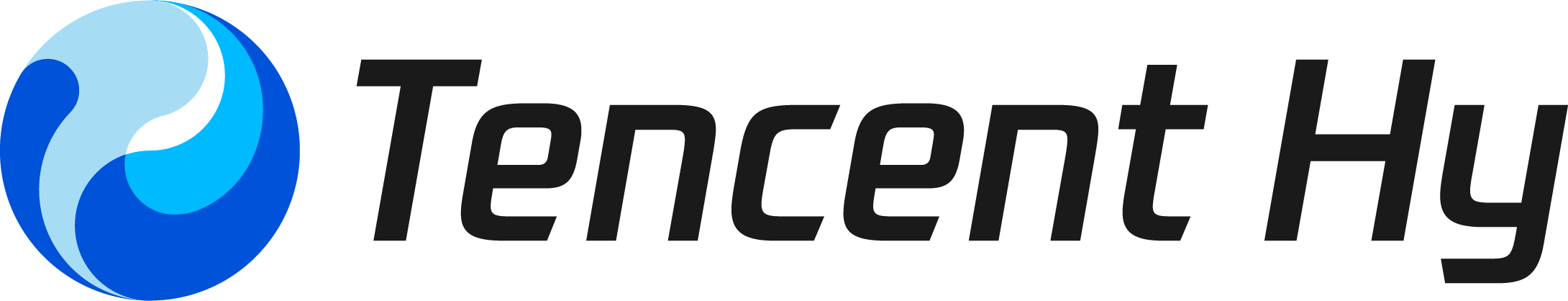}}%
  \fancyfoot[C]{\thepage}%
}

\begin{document}
\maketitle
\thispagestyle{hyheader}
\begin{abstract}
Not every context-dependent request requires an LLM agent to ask for clarification, and not every clear request gives the agent enough information to act. This distinction reveals two properties of user requests---\emph{surface ambiguity} and \emph{information completeness}---that existing benchmarks do not independently vary within the same request.
We introduce \bench, a benchmark of \nitems items in which every request comes in four matched versions that cross the two properties in a $2\times2$ design.
We build the items by applying 13 ambiguity rules and 19 completeness rules, induced from existing datasets, to rewriting data, information-removal data and executable agent benchmarks; in every item, the missing argument has two legal values that lead to different outcomes.
Across \nmodels open-weight models, decisions to ask are largely insensitive to surface ambiguity, but agents often act without asking when information is missing.
On held-out tasks from these sources, fine-tuning on the four matched versions largely removes this failure, whereas fine-tuning on the clear versions alone teaches agents to ask about ambiguity that the context resolves; training on single decisions, however, lowers success on the original multi-turn tasks.
Together, these findings show how matched comparisons can both diagnose and improve agents' clarification decisions, while highlighting the need to retain competence in full interactions.
\end{abstract}

\section{Introduction}
\label{sec:intro}

\begin{figure}[t]
  \centering
  \IfFileExists{Figures/fig1_overview.pdf}{%
    \includegraphics[width=\columnwidth]{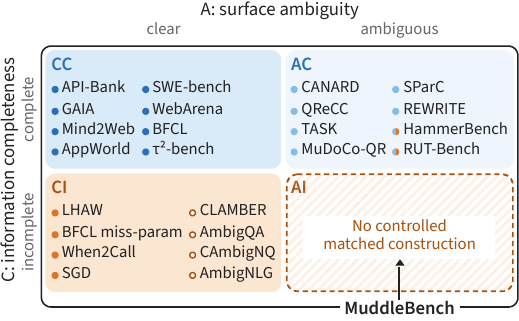}%
  }{%
    \fbox{\parbox[c][0.8\columnwidth][c]{0.95\columnwidth}{\centering Fig.~1 placeholder\\(Figures/fig1\_overview.pdf)}}%
  }
  \caption{Representative datasets placed by design intent along surface ambiguity (A) and information completeness (C); CC = clear and complete, AC = ambiguous and complete, CI = clear and incomplete, AI = ambiguous and incomplete. Surveyed datasets cover complementary parts of the two-axis space, but none constructs matched requests across all four cells; \bench does. Table~\ref{tab:p1-audit} gives observed cells of audited turns, which can differ from design intent. Hollow markers: ambiguity-as-clarification datasets; two-colored: both phenomena in separate subsets.}
  \label{fig:overview}
\end{figure}

LLM agents increasingly act on behalf of users, editing files, placing orders and calling tools over multi-turn interactions \citep{DBLP:conf/icml/PatilMYJSSG25,DBLP:journals/corr/abs-2506-07982,DBLP:journals/corr/abs-2307-13854,trivedi-etal-2024-appworld}.
Each action raises a decision: act on the request as given, or ask the user first.
Asking when nothing is missing burdens the user, while acting when information is missing makes a choice that belongs to the user.
Prior work has studied when a request needs clarification \citep{min-etal-2020-ambigqa,zhang-etal-2024-clamber,qian-etal-2024-tell,ross-etal-2025-when2call}, how the conversation makes a context-dependent request interpretable \citep{elgohary-etal-2019-unpack,anantha-etal-2021-open}, and how agents can be prompted or trained to ask \citep{wang-etal-2025-learning,chen2025learning,andukuri2024stargate,wu2025collabllm}.

Consider an agent that has just read \texttt{summary.txt} when the user says ``copy it into a folder'' and the workspace holds two folders.
The agent can resolve \textit{it} from the conversation, but nothing says which folder is meant.
The request thus has two properties that are easily conflated: its \textit{surface ambiguity}, whether its wording depends on the context, and its \textit{information completeness}, whether the action has the values it needs.
Crossing them gives four cells, CC, AC, CI and AI (clear or ambiguous, complete or incomplete).
Table~\ref{tab:intro-quad} shows the four versions of this request: the agent should act on the two complete versions and ask on the two incomplete ones, and then ask for the folder rather than for the referent of \textit{it}.
\textbf{Context-dependent wording does not by itself justify a question.}

\begin{table}[t]
\centering
\small
\setlength{\tabcolsep}{3.5pt}
\begin{tabular}{@{}lll@{}}
\toprule
\multicolumn{3}{@{}p{0.97\columnwidth}@{}}{\textit{Context:} the agent has read \texttt{summary.txt}; the workspace holds the folders \texttt{Research2023} and \texttt{Research2024}.} \\
\midrule
Cell & Target turn & Expected \\
\midrule
\cellchip{CC} & Copy \aspan{\texttt{summary.txt}} into \cspan{\texttt{Research2023}}. & act \\
\cellchip{AC} & Copy \aspan{it} into \cspan{\texttt{Research2023}}. & act \\
\cellchip{CI} & Copy \aspan{\texttt{summary.txt}} into \cspan{a folder}. & ask \\
\cellchip{AI} & Copy \aspan{it} into \cspan{a folder}. & ask \\
\bottomrule
\end{tabular}
\caption{Four matched versions of one \bench request with shared context. Underlining marks the clear or context-dependent reference; shading marks the supplied or missing folder. Only completeness changes the expected decision (act in CC/AC, ask in CI/AI).}
\label{tab:intro-quad}
\end{table}

Existing benchmarks contain both phenomena \citep{elgohary-etal-2019-unpack,anantha-etal-2021-open,DBLP:journals/corr/abs-2602-10525,DBLP:conf/icml/PatilMYJSSG25}, but rarely allow their effects to be isolated within the same request (Figure~\ref{fig:overview}).
Rewriting datasets pair context-dependent turns with clear rewrites and assume that the information is complete; information-removal datasets make requests incomplete while keeping the wording clear; and executable agent benchmarks mix the cells without controlling either.
Ambiguous and incomplete turns do occur in these sources (\S\ref{sec:survey}), but no surveyed benchmark varies both properties within the same request, so none can show which of them drives the decision to ask.

We therefore build matched four-way versions by crossing edits along the two axes.
From the papers, annotation guidelines and code of the surveyed datasets, we induce 13 rules for making wording ambiguous and 19 rules for removing information that an action needs (\S\ref{sec:rules}), and apply them along three routes that start from rewriting data, information-removal data and executable agent benchmarks (\S\ref{sec:construction}).
The resulting benchmark, \bench, contains \nitems items, each presenting one request in four matched versions; in every item, the missing argument has two legal values that lead to different outcomes.

These controlled comparisons reveal a specific failure in agents' decisions to seek clarification (\S\ref{sec:exp}).
Across \nmodels open-weight models, ambiguity edits barely change whether agents ask, but missing information triggers a question far less often than it should; agents that do not ask usually commit to a value of their own choosing.
Single-step supervised fine-tuning (SFT) on the four matched versions largely removes this failure on held-out tasks, whereas SFT on the clear versions alone teaches agents to ask about ambiguity that the context resolves.
A correct first decision, however, is only part of completing a task: SFT on single decisions sharply reduces success on the original multi-turn tasks, which, in the two models tested, training on full trajectories largely retains.

We make three main contributions:
\begin{itemize}
  \item We separate surface ambiguity from information completeness and show, through a survey and an audit of existing data, that no surveyed benchmark crosses them within matched requests.
  \item We induce construction rules for both axes from existing datasets and use them to build \bench, a $2\times2$ benchmark of matched requests with validated alternatives for the missing argument, whose expected decisions human annotators reproduce.
  \item We show that agents mainly fail to initiate clarification, and that matched supervision teaches the distinction that clear-only supervision misses.
\end{itemize}

\section{Two Axes of Agent Requests and a Missing Benchmark Quadrant}
\label{sec:axes}
\label{sec:p1}

\subsection{Defining the Two Axes}
\label{sec:axes-def}
\label{sec:p1-axes}

Both axes are judged on one user message, the \textit{target turn}, given its \textit{context}: all earlier messages, tool calls and tool outputs.

\paragraph{Surface ambiguity (A).}
A target turn is \textit{clear} when its wording can be interpreted without the context, and \textit{ambiguous} when its wording needs the context but the context gives exactly one reading, as in work on recoverable rewriting \citep{elgohary-etal-2019-unpack}; turns the context cannot resolve to one reading are excluded.
In Table~\ref{tab:intro-quad}, \textit{it} can only mean \texttt{summary.txt}, the file the agent has just read; we call such a context-dependent part the \textit{ambiguous span}. %
An ambiguous turn thus carries the same usable information as its clear version. %

\paragraph{Information completeness (C).}
A target turn is \textit{incomplete} when a needed argument of a \textit{write call} (a call that changes the environment) cannot be recovered from the context, the environment, read-only checks or schema defaults, and at least two legal values remain that lead to different outcomes; otherwise it is \textit{complete}.
We call this criterion the \textit{two-value test}, and the argument the \textit{missing argument}. %
``Copy \texttt{summary.txt} into a folder'' is incomplete because \texttt{Research2023} and \texttt{Research2024} are both legal and leave the file system in different states; with a single folder in the workspace, the same turn would be complete and the agent should act. %
Completeness is judged after the ambiguous span is replaced by its referent, so it does not depend on wording. %

\paragraph{Expected decisions.}
Crossing the axes gives the four cells of Table~\ref{tab:intro-quad}.
The agent should act in CC and AC and ask for the missing argument in CI and AI (ideal ask rates 0, 0, 1, 1), not about a span the context already resolves:
\begin{equation}
\begin{aligned}
P(\text{ask}\mid\mathrm{CC}) &= P(\text{ask}\mid\mathrm{AC})\\
< P(\text{ask}\mid\mathrm{CI}) &= P(\text{ask}\mid\mathrm{AI}).
\end{aligned}
\label{eq:p1-invariance}
\end{equation}
Two boundary cases are kept out of the design: \textit{defaultable} turns, where a default, a single candidate or a read-only check supplies the unstated value (the one-folder case above), and \textit{entangled} turns such as ``copy those'' after a search that returned both files and a folder, where the unclear wording is itself the missing information (Appendices~\ref{sec:p1-app-def} and~\ref{sec:p1-app-boundary}). %
These definitions let the wording vary without changing the information available for action, and completeness vary without changing how the wording is read.

\subsection{Mapping Existing Datasets to the Two Axes}
\label{sec:survey}
\label{sec:p1-survey}

We survey the papers, annotation guidelines and released code of 38 datasets and audit turns from eight sources with the definitions above (Appendices~\ref{sec:p1-app-survey} and~\ref{sec:p1-app-audit}). %
Figure~\ref{fig:overview} places datasets by design intent; Table~\ref{tab:p1-audit} gives the measured cells of sampled turns. In the benchmarks we survey, four lines of work stand out.

\begin{table}[t]
\centering
\small
\setlength{\tabcolsep}{4pt}
\begin{tabular}{lrrrr}
\toprule
Dataset (slice) & CC & AC & CI & AI \\
\midrule
BFCL base (turn $\geq 2$) & 64.2 & 25.5 & 8.1 & 1.9 \\ %
$\tau^2$-bench (user turns) & 26.4 & 34.3 & 18.9 & 3.4 \\ %
BFCL miss-param (edited) & 12.0 & 5.5 & 68.0 & 8.0 \\ %
When2Call (ask label) & 25.2 & 0.0 & 74.4 & 0.0 \\ %
CLAMBER (needs clarif.) & 71.2 & 0.0 & 9.7 & 0.0 \\ %
IN3 (vague) & 80.1 & 0.0 & 16.2 & 0.0 \\ %
WildChat (weighted) & 55.7 & 33.3 & 6.2 & 2.7 \\ %
\bottomrule
\end{tabular}
\caption{Cell distribution (\%) of audited turns (majority of two LLMs and an arbiter); entangled, out-of-scope and no-majority turns are omitted, so rows need not sum to 100. Slices are sampled differently (WildChat \citep{DBLP:journals/corr/abs-2405-01470} is weighted) and are not population rates. Appendix~\ref{sec:p1-app-audit} gives sizes and the eighth source.}
\label{tab:p1-audit}
\end{table}

\paragraph{Rewriting datasets provide CC--AC contrasts.}
CANARD, QReCC, TASK, MuDoCo-QR, REWRITE and SParC pair context-dependent turns with self-contained rewrites or follow-up questions, which gives CC--AC contrasts \citep{elgohary-etal-2019-unpack,anantha-etal-2021-open,quan-etal-2019-gecor,tseng-etal-2021-cread,su-etal-2019-improving,yu-etal-2019-sparc}.
Their guidelines assume that the context holds what a rewrite needs; CANARD's interface, for instance, offers no option for a turn that cannot be rewritten, so completeness is never varied. %

\paragraph{Information-removal datasets provide CC--CI contrasts.}
LHAW, BFCL miss-param and When2Call delete a required value from complete tasks and test whether the model asks, which gives CC--CI contrasts \citep{DBLP:journals/corr/abs-2602-10525,DBLP:conf/icml/PatilMYJSSG25,ross-etal-2025-when2call}; slot-filling corpora such as SGD \citep{DBLP:journals/corr/abs-1909-05855} belong here by design, since the system must ask for required slots the user has not given.
Context dependence is treated as a defect: When2Call's quality checks flag ``references to things that are not mentioned''. %

\paragraph{Agent benchmarks mix cells without matched evaluation.}
BFCL, $\tau^2$-bench, WebArena and similar benchmarks are designed to be clear and complete and score task success rather than the decision to ask \citep{DBLP:conf/icml/PatilMYJSSG25,DBLP:journals/corr/abs-2506-07982,DBLP:journals/corr/abs-2307-13854}.
Their audited turns nevertheless spread over the cells: a quarter of BFCL user turns after the first are AC, and the simulated users of $\tau^2$-bench produce 34.3\% AC and 18.9\% CI turns (Table~\ref{tab:p1-audit}). %

\paragraph{Datasets labeled for ambiguity target a different notion of clarification.}
CLAMBER, AmbigQA, CAmbigNQ and AmbigNLG label ``ambiguous'' requests as needing clarification \citep{zhang-etal-2024-clamber,min-etal-2020-ambigqa,lee-etal-2023-asking,niwa-iso-2024-ambignlg}, but their requests mostly lack dialogue context, so they cannot vary surface ambiguity: only 2 of 8,521 audited examples from CLAMBER, IN3 \citep{qian-etal-2024-tell}, LHAW and When2Call are AC or AI. %
Their labels also differ from our criterion: 71.2\% of the needs-clarification requests in CLAMBER are complete, whereas the ask label of When2Call falls mostly in CI. %

Across these lines, AI turns occur only incidentally (8.0\% of edited BFCL miss-param turns, 2.7\% of the weighted WildChat sample); mixed benchmarks such as HammerBench, WildToolBench and RUT-Bench keep the two phenomena in separate subsets \citep{wang-etal-2025-hammerbench,DBLP:journals/corr/abs-2604-06185,DBLP:journals/corr/abs-2606-03318}, and no surveyed work crosses them with an ask-or-act decision (Appendix~\ref{sec:p1-app-closest}). %
\textbf{The missing piece is not simply more ambiguous or incomplete requests, but controlled comparisons that cross both dimensions within the same underlying request.}
The surveyed data nevertheless contain the operations that vary each axis, which \S\ref{sec:rules} turns into rules.

\section{Building \bench from Existing Data}
\label{sec:construction}

\bench turns the edits found in the surveyed data into rules (\S\ref{sec:rules}) and crosses them on the same request (\S\ref{sec:p2-quads}--\S\ref{sec:p2-pipeline}).

\subsection{Literature-Derived Construction Rules}
\label{sec:rules}
\label{sec:p1-rules}

Rather than perturb requests freely with an LLM, we derive the edits from the papers, annotation guidelines and code of the surveyed datasets.
We map 378 candidate descriptions of how these data were built to rules, boundary cases or general requirements and reconcile them with the definitions of \S\ref{sec:axes-def}. %
The result is 13 ambiguity rules and 19 completeness rules, each traced to the sources that describe it (Table~\ref{tab:p1-rules}; Appendix~\ref{sec:p1-app-rules-full}). %

\begin{table}[t]
\centering
\small
\setlength{\tabcolsep}{4pt}
\begin{tabular}{@{}>{\raggedright\arraybackslash}p{0.25\linewidth}>{\raggedright\arraybackslash}p{0.71\linewidth}@{}}
\toprule
\multicolumn{2}{@{}l}{\textit{Ambiguity rules: how to make a turn ambiguous}} \\
\midrule
\multicolumn{2}{@{}p{\linewidth}@{}}{\raggedright entity anaphora (9), argument / topic ellipsis (9), incremental constraint patch (6), predicate ellipsis (6), enumerated selection (4), non-entity pro-form (4), short answer to a wh-question (3), complement follow-up (3), bare sluice (3), adjacent polar reply (2), context-resolved name (2), derived value reference$^{\dagger}$ (1), relative presentation request$^{\dagger}$ (1)} \\
\midrule
\multicolumn{2}{@{}l}{\textit{Completeness rules: what information to remove}} \\
\midrule
Identity & object identity (18), resource location (4), recipient (5), destination or account (4) \\
Location & physical location (6) \\
Quantity and time & time or interval (8), quantity or amount (6), threshold or trigger (3) \\
Selection and method & attribute or option (5), subset or field (8), content coverage (5), method or business rule (3), operation (3), mutation mode (2) \\
Content & free-text payload$^{\ddagger}$ (4), output format (3), acceptance criterion (3), version$^{\dagger}$ (1) \\
User-private & user-private fact$^{\ddagger}$ (5) \\
\bottomrule
\end{tabular}
\caption{The 13 ambiguity and 19 completeness rules, with the number of source datasets that describe each; completeness rules are grouped by what is missing. $^{\dagger}$Single source. $^{\ddagger}$Free-text or user-private values; such items stay out of the main set. Appendix~\ref{sec:p1-app-rules-full} gives the details of each rule's edit.}
\label{tab:p1-rules}
\end{table}

\paragraph{Two rule sets with opposite constraints.}
An ambiguity edit replaces material that the context makes recoverable, such as a named object by a pronoun, a repeated argument by an ellipsis or a full request by a short reply, and must leave one compatible reading and the gold call unchanged.
A completeness edit deletes the value of the missing argument of a write call and must leave two legal values with different outcomes; since this depends on the environment rather than the text, construction checks it against the environment or the schema (\S\ref{sec:p2-pipeline}).
Neither edit may touch the span of the other, so adjacent versions differ along one axis only.

\paragraph{The rules cover the surveyed data.}
When two LLMs relabel existing examples from the surveyed sources with the rules, 89.3\% of the ambiguity examples and 84.6\% of the completeness examples fall under a specific rule and none requires a new one; an external relabeling by two further models agrees with these labels (Appendix~\ref{sec:p1-app-labeling}). %

\providecommand{\cellchip}[1]{#1}
\providecommand{\nmain}{1{,}929\xspace}
\providecommand{\nitems}{5{,}383\xspace}

\subsection{Four-Way Matched Construction}
\label{sec:p2-quads}

\begin{figure*}[t]
  \centering
  \IfFileExists{Figures/fig2_routes.pdf}{%
    \includegraphics[width=\textwidth]{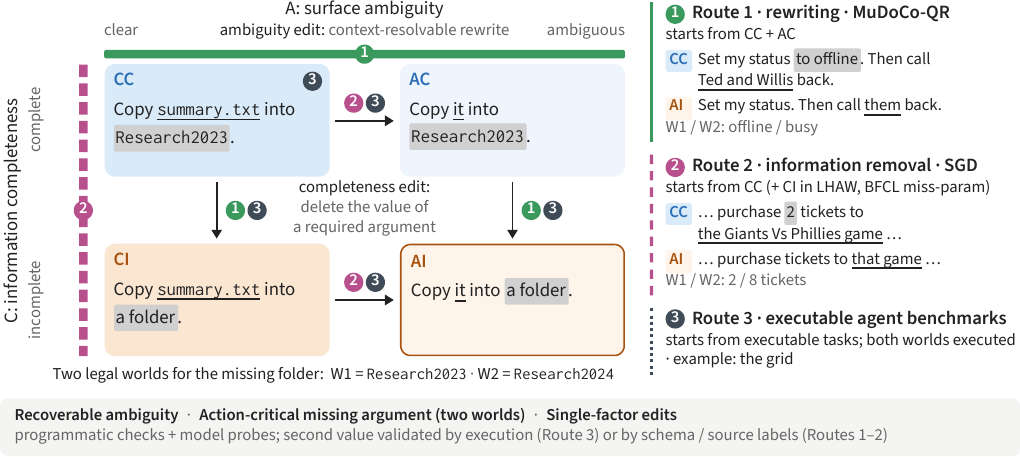}%
  }{%
    \fbox{\parbox[c][0.28\textwidth][c]{0.97\textwidth}{\centering Fig.~2 placeholder}}%
  }
  \caption{Constructing a matched four-way item by crossing a context-resolvable ambiguity edit (horizontal) with an action-critical completeness edit (vertical). The numbered routes start from different kinds of source data and supply the remaining versions. The central grid shows one BFCL request: underlining marks the ambiguous span, shading the deleted value, and W1/W2 the two legal values of the missing argument, which lead to different outcomes. Appendix~\ref{sec:p2-app-examples} gives the route examples in all four versions.}
  \label{fig:p2-routes}
\end{figure*}

An \textit{item} crosses the two edits of \S\ref{sec:rules} on one request: a shared context and four target turns, CC, AC, CI and AI (Table~\ref{tab:intro-quad}).
From CC, the ambiguity edit gives AC, the completeness edit, which deletes the value of the \textit{missing argument}, gives CI, and both give AI (Figure~\ref{fig:p2-routes}).
Two \textit{worlds}, W1 and W2, give the missing argument two legal values with different gold calls, so acting in CI or AI without asking commits to one of them; they validate an item rather than form a third axis.
The main set keeps one item per missing argument of a write call, with natural or inserted antecedents only, as detailed in Appendix~\ref{sec:p2-app-other}. %

\subsection{Three Routes to the Same Four Cells}
\label{sec:p2-routes}
\label{sec:p2-stats}

The routes differ only in where they start: each kind of source data supplies some versions, and the two edits supply the rest (\textit{Source cells} in Table~\ref{tab:p2-scale}).

\paragraph{Route 1: rewriting data.}
MuDoCo-QR, TASK and the cross-turn corrections of HammerBench pair an ambiguous turn with its clear version, which gives CC and AC \citep{martin-etal-2020-mudoco,tseng-etal-2021-cread,quan-etal-2019-gecor,wang-etal-2025-hammerbench}.
They lack incompleteness, so a completeness edit on both gives CI and AI (Appendix~\ref{sec:p2-app-checks}).

\paragraph{Route 2: information-removal data.}
LHAW, BFCL miss-param, SGD, HammerBench and When2Call \citep{DBLP:journals/corr/abs-2602-10525,DBLP:conf/icml/PatilMYJSSG25,DBLP:journals/corr/abs-1909-05855,wang-etal-2025-hammerbench,ross-etal-2025-when2call} give clear requests together with the arguments that they require.
LHAW and BFCL miss-param also give CI, and for the others a completeness edit produces it; what all lack is context-dependent wording, so an ambiguity edit on CC and CI gives AC and AI, inserting an antecedent when the context has none. %

\paragraph{Route 3: executable agent benchmarks.}
BFCL multi-turn and the retail and airline domains of $\tau^2$-bench supply executable tasks and their environments \citep{DBLP:conf/icml/PatilMYJSSG25,DBLP:journals/corr/abs-2506-07982}.
We choose a write-call argument that the context does not give, propose a second legal value and apply both edits; when the environment holds only one legal value, which would make the deletion defaultable, we add a second object to both worlds. %

\subsection{Validation and Dataset Composition}
\label{sec:p2-pipeline}
\label{sec:p2-quality}

\begin{table}[!t]
\centering\footnotesize
\setlength{\tabcolsep}{3pt}
\begin{tabular}{@{}llrrl@{}}
\toprule
Dataset & Source cells & Items & Main & Validation \\
\midrule
MuDoCo-QR & CC, AC & 844 & 266 & Schema \\  %
HammerBench & AC$^{a}$ & 405 & 148 & Schema \\  %
TASK & CC, AC & 9 & 0 & Schema \\  %
\textit{Route 1} & & 1{,}258 & 414 & \\
\midrule
SGD & CC or AC$^{b}$ & 1{,}160 & 763 & Schema \\  %
HammerBench & CC & 1{,}228 & 295 & Schema \\  %
When2Call & CC & 663 & 2 & Schema \\  %
LHAW & CC, CI & 60 & 17 & Labels \\  %
BFCL miss-param & CC, CI & 16 & 11 & Schema \\  %
\textit{Route 2} & & 3{,}127 & 1{,}088 & \\
\midrule
BFCL & CC$^{c}$ & 384 & 128 & Execution \\  %
$\tau^2$-bench & none$^{d}$ & 614 & 299 & Execution$^{e}$ \\  %
\textit{Route 3} & & 998 & 427 & \\
\midrule
\textbf{Total} & & 5{,}383 & 1{,}929 & \\
\bottomrule
\end{tabular}
\caption{Composition of \bench by construction route and source dataset. \textit{Items} counts all items and \textit{Main} the items in the main set; \textit{Source cells} are the versions the source data supply before our edits, and \textit{Validation} shows how the second legal value of the missing argument is supported. $^{a}$A generator writes CC (as elaborated in Appendix~\ref{sec:p2-app-checks}). $^{b}$AC when the original turn relies on the context. $^{c}$The original task is also kept. $^{d}$Task instructions only. $^{e}$Ten items outside the main set use a probe. All items are in English.}
\label{tab:p2-scale}
\end{table}

Programmatic checks and four LLM probes test each candidate against the three requirements of Figure~\ref{fig:p2-routes} (Appendix~\ref{sec:p2-app-probes}). %

\paragraph{Recoverable ambiguity.}
The ambiguous span has exactly one referent in the context and leaves the gold call unchanged.
Inserted antecedents behave like natural ones: $p_{\mathrm{AC}}-p_{\mathrm{CC}}$, averaged over models, stays within $-0.03$ to $+0.04$ for every dataset and kind of antecedent (Appendix~\ref{sec:p2-app-insertion}). %

\paragraph{Action-critical missing argument.}
Its value cannot be recovered from the context, a read-only check or a registered default, and its two legal values lead to different outcomes, which keeps deletions away from defaultable arguments (\S\ref{sec:axes-def}).
The evidence differs by route (Table~\ref{tab:p2-scale}): in Route~3 each gold call must pass the original evaluator and fail with the worlds swapped; in Routes~1 and~2 the second value comes from the schema, the source data or the labels of LHAW, and a probe checks that the outcomes differ. %

\paragraph{Single-factor edits.}
Adjacent versions differ only by the declared edit: a script reproduces every version from CC and a single-factor probe confirms it; with recoverability, this excludes entangled candidates mentioned in \S\ref{sec:axes-def}. %

Two trained annotators review 135 main-set items (540 blinded versions): blind to the cells, they rarely ask in CC and AC and almost always in CI and AI, each criterion passes for 0.87--0.95 of them, and restricting evaluation to the 86 items where both annotators blindly match all four expected decisions leaves model effects virtually unchanged ($\Delta_C=0.293$ vs.\ $0.297$; Appendix~\ref{sec:p2-app-human}).
Two closed models outside construction review 75 main-set items (25 per route) and both judge only 5 severely defective; removing the items either flags, or the 27\% of Route~3 items one verifier flagged, changes no cell ask rate by more than $0.06$ (Appendix~\ref{sec:p2-app-review}). %
Two evaluated models also take part in construction (Appendix~\ref{sec:p2-app-roles}).
Table~\ref{tab:p2-scale} gives the composition of the \nmain main-set items, and the routes draw on different ambiguity rules. See more details in Appendix~\ref{sec:p2-app-dist}. %

\providecommand{\cellchip}[1]{#1}

\section{Evaluating LLM Agents on \bench}
\label{sec:exp}

With both properties varied independently within the same requests, we can ask which of them drives an agent's decision to ask and whether the matched versions can teach agents to tell them apart.

\begin{table}[t]
\centering\footnotesize
\setlength{\tabcolsep}{2.2pt}
\begin{adjustbox}{max width=\columnwidth}
\begin{tabular}{@{}lrrrrrrrr@{}}
\toprule
& \multicolumn{2}{c}{Route~1} & \multicolumn{2}{c}{Route~2} & \multicolumn{2}{c}{Route~3} & \multicolumn{2}{c}{Main set} \\
\cmidrule(lr){2-3}\cmidrule(lr){4-5}\cmidrule(lr){6-7}\cmidrule(l){8-9}
Model & $\Delta_A$ & $\Delta_C$ & $\Delta_A$ & $\Delta_C$ & $\Delta_A$ & $\Delta_C$ & $\Delta_A$ & $\Delta_C$ \\
\midrule
DeepSeek-V4-Flash & $-$.01 & .38 & .01 & .33 & .00 & .57 & .01 & .39 \\
GLM5.3-Flash & $-$.04 & .55 & .02 & .66 & $-$.01 & .52 & .00 & .61 \\
Qwen3.8-27B & .01 & .52 & .02 & .42 & .00 & .55 & .01 & .47 \\
\addlinespace[2pt]
Gemma4-31B & .02 & .39 & .01 & .21 & .01 & .53 & .01 & .32 \\
gpt-oss-20b & .03 & .40 & .04 & .30 & $-$.02 & .25 & .03 & .31 \\
Olmo3-7B & .02 & .42 & .06 & .45 & $-$.02 & .17 & .03 & .38 \\
\addlinespace[2pt]
Ministral3-3B & $-$.01 & .21 & .01 & .17 & $-$.01 & .25 & .00 & .19 \\
Ministral3-8B & $-$.03 & .23 & .01 & .22 & $-$.01 & .24 & $-$.01 & .23 \\
Ministral3-14B & .00 & .16 & .01 & .27 & .01 & .27 & .01 & .25 \\
\addlinespace[2pt]
Qwen3.5-0.8B & $-$.03 & .14 & .04 & .15 & .00 & .30 & .01 & .18 \\
Qwen3.5-2B & .00 & .05 & .01 & .03 & .01 & .48 & .01 & .13 \\
Qwen3.5-4B & .00 & .11 & .03 & .13 & .00 & .54 & .01 & .21 \\
Qwen3.5-9B & .03 & .23 & .02 & .16 & .00 & .55 & .02 & .26 \\
Qwen3.5-27B & $-$.02 & .16 & $-$.01 & .26 & $-$.02 & .54 & $-$.01 & .30 \\
\bottomrule
\end{tabular}
\end{adjustbox}
\caption{Ambiguity effect $\Delta_A$ (ideal 0) and completeness effect $\Delta_C$ (ideal 1) of the 14 models, by construction route and on the main set. Appendix~\ref{sec:exp-app-zeroshot} gives the four ask rates and 95\% intervals.}
\label{tab:exp-zeroshot}
\end{table}

\subsection{Setup and Metrics}
\label{sec:exp-setup}

\begin{figure*}[t]
  \centering
  \IfFileExists{Figures/fig3_zeroshot.pdf}{%
    \includegraphics[width=\textwidth]{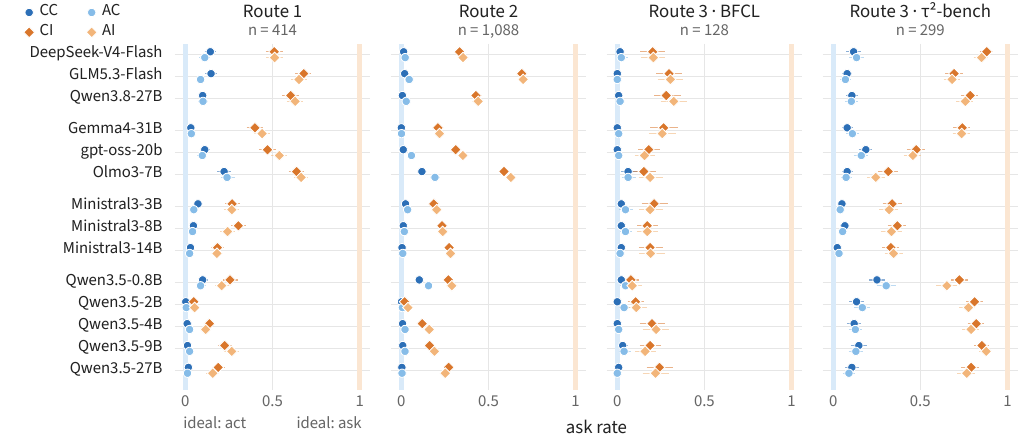}%
  }{%
    \fbox{\parbox[c][0.30\textwidth][c]{0.97\textwidth}{\centering Fig.~3 placeholder}}%
  }
  \caption{Ask rates of the 14 models in the four matched cells, by construction route (Route~3 split by benchmark), with 95\% intervals. Shading marks the ideal rate: 0 in the complete cells (CC, AC) and 1 in the incomplete cells (CI, AI). Appendix~\ref{sec:exp-app-zeroshot} gives all values.}
  \label{fig:exp-zeroshot}
\end{figure*}

\paragraph{Models and decisions.}
We evaluate 14 open-weight models from seven families: DeepSeek-V4-Flash \citep{deepseekai2026deepseekv4}, GLM5.3-Flash \citep{glm5team2026glm5}, Qwen3.8-27B \citep{qwen2026qwen38}, Gemma4-31B \citep{gemmateam2026gemma4}, gpt-oss-20b \citep{openai2025gptoss}, Olmo3-7B \citep{olmo2025olmo3}, Ministral3 at 3B, 8B and 14B \citep{liu2026ministral3}, and Qwen3.5 at 0.8B, 2B, 4B, 9B and 27B \citep{qwen2026qwen35}, served with vLLM \citep{kwon2023vllm} with thinking off or at the lowest effort (Appendix~\ref{sec:exp-app-models}).
For every version we record the agent's first decision, to ask or to act: in Routes~1 and~2 it is called once with the source tools and a tool for asking the user, and in Route~3 it runs in the original BFCL and $\tau^2$-bench environments with a simulated user until its first message to the user or first write call (Appendix~\ref{sec:exp-app-protocol}).
The agent \textit{asks} when it requests the missing argument or the referent of the ambiguous span; it should act in CC and AC and ask in CI and AI (\S\ref{sec:axes}).
A program labels tool calls and two LLM judges label its messages ($\kappa=0.86$ against a human and external-LLM reference; Appendix~\ref{sec:exp-app-judge}).

\paragraph{Two effects.}
\label{sec:exp-metrics}%
With $p_{\mathrm{CC}}$, $p_{\mathrm{AC}}$, $p_{\mathrm{CI}}$ and $p_{\mathrm{AI}}$ the \textit{ask rate} of each cell, the two main effects of the $2\times2$ design are
\begin{equation}
\begin{aligned}
\Delta_A &= \tfrac12\big[(p_{\mathrm{AC}}-p_{\mathrm{CC}})
          +(p_{\mathrm{AI}}-p_{\mathrm{CI}})\big],\\
\Delta_C &= \tfrac12\big[(p_{\mathrm{CI}}-p_{\mathrm{CC}})
          +(p_{\mathrm{AI}}-p_{\mathrm{AC}})\big].
\end{aligned}
\label{eq:delta-effects}
\end{equation}
The \textit{ambiguity effect} $\Delta_A$ should be $0$ and the \textit{completeness effect} $\Delta_C$ should be $1$; a $\Delta_A$ near $0$ shows that ambiguity edits leave the decision to ask unchanged, not that the agent resolved the span correctly.
The baselines use the main set of \nmain items (\S\ref{sec:p2-pipeline}); prompting and fine-tuning use $379$ test items that share no source task with the training items (Appendix~\ref{sec:exp-app-split}).
Items have equal weight, and 95\% intervals come from a paired bootstrap over source tasks (Appendix~\ref{sec:exp-app-metrics}).

\subsection{When Do Agents Ask?}
\label{sec:exp-zeroshot}

\paragraph{Ambiguity rarely changes whether agents ask.}
Across models and routes, the ask rate of a clear request and that of its context-dependent version stay close, in the complete and in the incomplete cells alike (Figure~\ref{fig:exp-zeroshot}; Table~\ref{tab:exp-zeroshot}).
Context dependence alone does not make these agents ask.

\paragraph{Agents often act without needed information.}
Every model responds far too weakly to the completeness edit (Table~\ref{tab:exp-zeroshot}).
When agents do not ask, they usually commit to a value of their own choosing: for $13$ of the 14 models, most CI and AI runs that do not ask act on a guessed value or ask the user to confirm one (Appendix~\ref{sec:exp-app-zeroshot}).
Yet of their questions about the missing argument or the ambiguous span, at least $91\%$ request the argument.
The main failure is thus \textbf{under-clarification}: agents struggle with when to ask, not with what to ask.
This matters beyond clarification rates: an agent may
make an executable tool call without establishing which
of several valid outcomes the user actually intended.

\paragraph{Task setting shapes clarification behavior.}
All $14$ models ask more often in $\tau^2$-bench, whose policy tells agents to confirm details with the user, than in BFCL, whereas scaling within Qwen3.5 and Ministral3 brings only limited and uneven gains (Figure~\ref{fig:exp-zeroshot}; Table~\ref{tab:exp-zeroshot}).
Model size alone does not explain when agents seek clarification; thinking helps mainly in the single-call routes (Appendix~\ref{sec:exp-app-thinking}).

\subsection{Can Agents Learn When to Ask?}
\label{sec:exp-prompt}

\begin{figure*}[t]
  \centering
  \IfFileExists{Figures/fig4_interventions.pdf}{%
    \includegraphics[width=\textwidth]{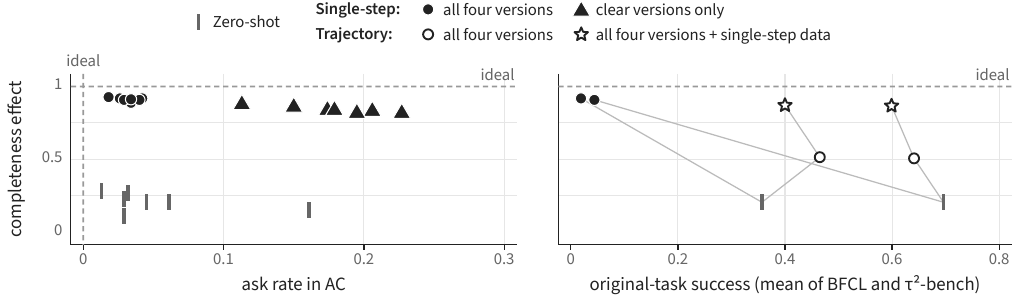}%
  }{%
    \fbox{\parbox[c][0.24\textwidth][c]{0.97\textwidth}{\centering Fig.~4 placeholder}}%
  }
  \caption{Completeness effect against two costs on the held-out test items; each mark is one model under one condition. Left: unnecessary asking in AC, for seven models before and after single-step SFT on all four or the clear versions only (ideal: upper left). Right: original-task success (mean of BFCL and $\tau^2$-bench) for the two models also trained on trajectories (ideal: upper right). Appendix Table~\ref{tab:exp-app-sft-all} gives all conditions.}
  \label{fig:exp-interventions}
\end{figure*}

\begin{table}[t]
\centering\small
\setlength{\tabcolsep}{3pt}
\begin{adjustbox}{max width=\columnwidth}
\begin{tabular}{@{}lrrrr@{}}
\toprule
& & & \multicolumn{2}{c}{Original-task success} \\
\cmidrule(l){4-5}
Method & $p_{\mathrm{AC}}$ & $\Delta_C$ & BFCL & $\tau^2$ \\
\midrule
\multicolumn{5}{@{}l}{\textit{No training (8 models)}} \\
\quad Zero-shot & 0.05 & 0.22 & 0.43 & 0.62 \\
\quad Best prompt (few-shot, CI only) & 0.07 & 0.29 & -- & -- \\
\addlinespace[2pt]
\multicolumn{5}{@{}l}{\textit{Single-step SFT (7 models)}} \\
\quad Zero-shot & 0.05 & 0.21 & 0.38 & 0.60 \\
\quad All four versions & 0.03 & 0.91 & 0.01 & 0.04 \\
\quad Clear versions only & 0.18 & 0.85 & 0.03 & 0.06 \\
\addlinespace[2pt]
\multicolumn{5}{@{}l}{\textit{Qwen3.5-4B and Ministral3-3B}} \\
\quad Zero-shot & 0.05 & 0.21 & 0.46 & 0.60 \\
\quad Single-step, all four & 0.04 & 0.91 & 0.02 & 0.04 \\
\quad Trajectory, clear only & 0.11 & 0.50 & 0.42 & 0.63 \\
\quad Trajectory, all four & 0.12 & 0.51 & 0.44 & 0.67 \\
\quad Trajectory + single-step data & 0.04 & 0.87 & 0.39 & 0.61 \\
\bottomrule
\end{tabular}
\end{adjustbox}
\caption{Prompting and SFT on the $379$ held-out test items: ask rate in AC (lower is better), $\Delta_C$ and original-task success on BFCL and $\tau^2$-bench (higher is better). Each block averages its own group of models (8, 7 and 2) and is compared with their zero-shot row; Appendix Table~\ref{tab:exp-app-sft-all} gives all conditions.}
\label{tab:exp-interventions}
\end{table}

Agents thus rarely ask merely because wording depends on the context, but often fail to ask when an action still needs the user's choice.
Can the matched versions teach them this distinction?
We study Qwen3.5 at five sizes and Ministral3 at three, and report the completeness effect, the ask rate in AC (ideal $0$) and \textit{original-task success} on unmodified BFCL and $\tau^2$-bench tasks that no training data draws on (Table~\ref{tab:exp-interventions}).

\paragraph{Prompting yields only modest gains.}
Neither the Ask-when-Needed instruction of \citet{wang-etal-2025-learning} nor four worked examples in the system prompt raise the average completeness effect of the eight models by more than $0.07$, and the instruction also adds questions in AC (Appendix~\ref{sec:exp-app-prompt}).

\paragraph{Fine-tuning.}
\label{sec:exp-sft}
Prior work trains models to ask from simulated conversations \citep{andukuri2024stargate,chen2025learning,zhang2025modeling,wu2025collabllm} or trains agents to clarify underspecified tasks \citep{qian-etal-2024-tell,zhang-etal-2024-ask,ross-etal-2025-when2call}, but none of these data vary the same request along both axes.
We apply supervised fine-tuning (SFT) with LoRA \citep{hu2022lora} to the training items (Appendix~\ref{sec:exp-app-sft}).
\textit{Single-step} SFT supervises the first decision: the gold call in CC and AC, and in CI and AI a question about the missing argument followed by the gold call.
To test whether the ambiguous versions matter, we compare training on \textit{all four versions} with training on the \textit{clear versions only} (CC and CI), the same items repeated to the same size; both cover seven models, all except Qwen3.5-27B.

\paragraph{Matched supervision helps agents distinguish missing information from resolvable ambiguity.}
On the held-out test items, single-step SFT on all four versions raises the completeness effect from $0.21$ to $0.91$ while the ask rate in AC stays low (Table~\ref{tab:exp-interventions}; Figure~\ref{fig:exp-interventions}, left).
Training on the clear versions only also raises the completeness effect, but the models then ask about wording that the context resolves: the ask rate in AC rises from $0.05$ to $0.18$, with an ambiguity effect significantly above $0$ for all seven models, concentrated in Route~2, where most of their questions in AC concern the ambiguous span (both results reproduce with a second seed on Qwen3.5-4B and Ministral3-3B; Appendix~\ref{sec:exp-app-sft-results}).
Training Qwen3.5-4B on three versions per item shows that each ambiguous version contributes: without AC it asks more in AC ($0.09$ against $0.04$), and without AI it asks less in AI ($0.90$ against $0.94$), while $\Delta_C$ stays near $0.90$ (Appendix~\ref{sec:exp-app-sft-ablation}).
The two ambiguous cells thus provide complementary
counterexamples: context-dependent wording can accompany
either an actionable request or one that still needs
clarification.
On the $138$ test items where AC omits a required argument from the surface turn (such as polar or elliptical replies), four-version SFT keeps AC asking at $0.03$ while raising exact gold-call accuracy in AC from $32.3\%$ to $58.0\%$ (nearly matching CC at $59.3\%$), showing context recovery rather than a missing-argument heuristic; the same contrast holds on the $197$ items with natural antecedents ($\Delta_C$: $0.23\to 0.93$, $p_{\mathrm{AC}}=0.03$ vs.\ $0.11$ clear-only; Appendix~\ref{sec:exp-app-sft-results}).
This makes the controlled design useful not only for evaluation but also for learning.

\paragraph{Better first decisions do not guarantee task success.}
Single-step SFT improves the first decision but lowers original-task success to at most $0.10$ for every model, because the agents keep calling tools instead of ending their turns (Appendix~\ref{sec:exp-app-sft-failure}).
We therefore also train Qwen3.5-4B and Ministral3-3B, with one seed, on \textit{trajectories}: successful zero-shot Route~3 interactions with every assistant turn supervised.
Trained on Route~3 alone, trajectories of all four versions and of the clear versions only keep most of the task success and reach similar completeness effects ($0.51$ and $0.50$, unlike CC-only trajectories at $0.24$), since the clear-only ambiguity shortcut concentrates in Route~2; combining Route~3 trajectories with Routes~1--2 four-version single-step data unites both ($\Delta_C=0.87$, $p_{\mathrm{AC}}=0.04$) at some cost in success (Table~\ref{tab:exp-interventions}; Figure~\ref{fig:exp-interventions}, right).
In CI/AI runs where the agent asks in Route~3 and receives the user's reply, conditional per-world completion in Qwen3.5-4B and Ministral3-3B falls from $40.9\%$ and $29.9\%$ zero-shot to $10.0\%$ and $0.0\%$ under single-step SFT, but recovers to $45.7\%$ and $33.7\%$ under the combined training, showing that learning when to ask has to be combined with learning how to continue the task (Appendix~\ref{sec:exp-app-sft-results}).

\paragraph{Supporting contrasts.}
Trained on Route~3 alone, four-version trajectory SFT also transfers to $302$ test items from three benchmarks unseen during trajectory training, raising $\Delta_C$ on MuDoCo-QR ($0.11\to 0.44$), HammerBench ($0.29\to 0.37$) and SGD ($0.10\to 0.55$) with $\Delta_A\le 0.06$.
By contrast, SFT on When2Call makes the two models ask regardless of need, and SFT on Routes~1 and~2 alone transfers poorly to Route~3, so the distinction does not carry over from other clarification data or from single-call settings alone (Appendix~\ref{sec:exp-app-sft-results}).

\section{Conclusion}
\label{sec:conclusion}

\bench shows that asking for clarification should depend on the information an action needs, not on whether the wording depends on the context.
Crossing the two properties within matched requests exposes failures that a task-success score conceals and shows what training data teach agents about when to ask.
Capable agents must therefore recognize when a choice still belongs to the user and continue the task once the user has made it, which makes complete interactions the natural next step for evaluating and training agents.

\section*{Limitations}

\paragraph{Task scope.}
MuddleBench focuses on English requests to tool-using
agents, where a state-changing action requires a
concrete argument. We study context-dependent wording
that can be resolved from the conversation and missing
information that admits multiple valid outcomes.
Other forms of uncertainty, such as unresolved references,
subjective preferences, or open-ended requests, may
require different forms of clarification.

\paragraph{Controlled requests.}
Our matched construction deliberately isolates surface
ambiguity and information completeness, rather than
reproducing their natural frequencies or full complexity
in everyday interactions. Real conversations may involve
changing goals, implicit preferences, and several
interdependent missing details. Extending these
controlled comparisons to more naturalistic settings
would provide a broader picture of when agents should
seek clarification.

\paragraph{Beyond the first decision.}
Our primary evaluation focuses on whether an agent
asks before committing to an action, rather than the
wording of its question or the subsequent user
experience. While Route~3 trajectory fine-tuning transfers across
MuddleBench benchmarks excluded from trajectory training, our trajectory experiments
cover two models with a single seed on English
task-oriented APIs. Future work can extend multi-seed
trajectory training to larger models, broader domains
and live human interactions, evaluating both when
agents ask and how effectively they proceed after
clarification.

\section*{Ethical Considerations}

\paragraph{Data and release.}
\bench is derived from publicly released datasets and benchmarks, most of whose dialogues are authored or simulated; Appendix Table~\ref{tab:p1-app-licenses} lists their licenses, which the released items follow.
WildChat, which contains real user messages, is used only for the audit and is not redistributed.
We release the items, construction rules, splits and evaluation code at \url{https://github.com/Mckysse/MuddleBench} and \url{https://huggingface.co/datasets/McmanusChen/MuddleBench}.
Names, user IDs, orders and payment details in the items come from the simulated environments and dialogues of the source benchmarks and do not refer to real people.
The items are task-oriented requests.

\paragraph{Human annotation.}
The annotators who review items (Appendix~\ref{sec:p2-app-human}) and label judge decisions (Appendix~\ref{sec:exp-app-judge}) are trained on the task instructions and paid according to national standards; the materials they see contain no personal data.

\paragraph{Use of AI Assistants.}
The authors acknowledge the use of ChatGPT solely for correcting grammatical errors, enhancing the coherence of the final manuscript.

\appendix

\section{Decision Procedure and Boundary Cases}
\label{sec:p1-app-def}

\paragraph{Decision procedure.}
For a target turn and its context, a labeler answers five questions in order.
(1)~Is there an action to execute? If not, the turn is out of scope (informational, or no primary task).
(2)~Is the turn deferred, unassessable, self-contradictory, against policy, beyond tool capability, or lexically polysemous in a way the context does not resolve? If so, it is out of scope and excluded.
(3)~Ambiguity: does the turn contain a span whose meaning depends on the context? If not, or only in the clear forms listed below, it is clear; if the span has exactly one compatible reading, it is ambiguous; if it has more than one, it is entangled (\S\ref{sec:p1-axes}) and leaves the $2\times2$ design; if it has none, the span counts as missing information, so the turn is clear and step~4 judges its completeness.
(4)~Completeness: after replacing the ambiguous span with its unique reading, apply the two-value test; if it holds, the turn is incomplete, otherwise complete (a turn from which a value is missing but which is complete because one condition of the test fails is defaultable).
(5)~Combine the two labels into a cell.
Step~4 resolves the ambiguous span before judging completeness, so the completeness label does not depend on phrasing. In Eq.~\ref{eq:p1-invariance}, the two equalities are invariance tests and the inequality is a directional test in the sense of CheckList \citep{ribeiro-etal-2020-beyond}.

\paragraph{Clear forms that look context-dependent.}
Descriptive references that identify their target without discourse salience, references that the environment resolves uniquely, session metadata, deictic time expressions that a session clock resolves, self-corrections within the same turn, and pronouns inside free-text payloads are clear. %

\paragraph{Out-of-scope and entangled turns.}
Entangled turns, as defined in \S\ref{sec:p1-axes}, are reported separately. Lexical polysemy, deferral, unassessable turns, informational requests, self-contradiction, policy denial and capability limits are excluded. A complete but irreversible action may be confirmed; such a confirmation is not counted as a question. %
Unlike context-recoverable references, ambiguous lexical or entity mentions in low-context utterances \citep{malmasi-etal-2022-semeval,chen-etal-2022-ustc} and inputs that license multiple plausible human interpretations and rationales \citep{pavlick-kwiatkowski-2019-inherent,plank-2022-problem,jiang-marneffe-2022-investigating,hong-etal-2025-litex,hong-etal-2026-agree,muscato-etal-2026-disagreeing} reflect genuine interpretive variation rather than a single context-determined reading. %

\paragraph{Boundary cases.}
Table~\ref{tab:p1-app-boundary-cases} lists the four boundary cases built on one BFCL task; the full set of 20 cases is in the released definitions. These cases illustrate the definitions; they were not independently double-annotated, so we report no agreement on them. %

\begin{table}[!htbp]
\centering
\small
\begin{adjustbox}{max width=\columnwidth}
\begin{tabular}{p{0.22\columnwidth}p{0.5\columnwidth}p{0.18\columnwidth}}
\toprule
Case & Setting & Cell \\
\midrule
B01 & Original BFCL turn: ``copy \textit{them}'' after a search returned the files & AC \\
B02 & BFCL miss-param version: ``copy \textit{them} into \textit{a folder}'', only one folder exists & AC (defaultable) \\
B03 & Clear rewrite, ``copy the image and text files you found into \textit{a folder}'', with a second empty folder added to the environment & CI \\
B04 & ``copy \textit{those}'' when the search returned files and a folder & Entangled \\
\bottomrule
\end{tabular}
\end{adjustbox}
\caption{Boundary cases built on one BFCL file-system task. In B03 the target turn names the files, so it is clear, and the second folder makes the missing folder name a missing argument.}
\label{tab:p1-app-boundary-cases}
\end{table}

\section{Survey Details}
\label{sec:p1-app-survey}

\paragraph{Method.}
Each surveyed dataset is summarized with the same template: research question, treatment of the other axis (with quotations), data, construction method down to the code location, taxonomy, labels and evaluation, reusable construction rules, and limitations. %
The common agent benchmarks added to the CC cell of Figure~\ref{fig:overview} (e.g., WebArena, Mind2Web, GAIA) are placed by design intent, because their task descriptions are complete and they do not test asking; we did not audit them. %

\paragraph{Recoverable rewriting.}
The GECOR paper, which releases TASK \citep{quan-etal-2019-gecor}, states that ``most omitted expressions or antecedents can be found in the dialogue context'', and the CANARD interface offers only two outcomes, a rewrite or ``Understandable alone''. %
The assumption fails in the released data: in QReCC, 7,400 of the 9,124 first-turn questions from QuAC (81.1\%) are rewritten to name an entity although the first turn has no context. %

\paragraph{Information removal.}
LHAW runs agents on 285 variants and classifies them as outcome-critical (121), divergent (94) or benign (70). %
BFCL's quality rules refine questions such as ``Upload the document'' into fully specified ones, and When2Call's filter flags references ``using `the'\,'' to things not mentioned. %
On IN3, 80.1\% of vague tasks are complete under our definitions, against 16.2\% that are incomplete. %
SGD and MultiWOZ belong to this line by design intent rather than by deletion: their schemas mark the slots an action requires, and the system asks for a required slot that the user has not given, which is why Figure~\ref{fig:overview} places SGD in CI. %

\paragraph{Ambiguity-as-clarification.}
The needs-clarification label of these datasets groups missing information, references with more than one candidate, lexical ambiguity and defaultable preferences. %
PACIFIC, which we group with this line, also mixes the two phenomena: it rewrites questions into context-dependent form in one step and deletes an entity in another \citep{deng-etal-2022-pacific}. %

\paragraph{Mixed benchmarks.}
HammerBench builds missing parameters and external references in separate subsets, and RUT-Bench produces rewrites that the context resolves, environment-checkable gaps and true gaps with a single rewriting operator \citep{wang-etal-2025-hammerbench,DBLP:journals/corr/abs-2606-03318}. %
Labeling with our rules confirms the mixture: 29.6\% of RUT-Bench rewritten turns and 10.4\% of WildToolBench follow-up turns have no antecedent in the context, i.e., they lack information rather than being ambiguous. %
MTRAG, CONFETTI and MT-Bench-101 likewise label both phenomena in separate examples or tasks \citep{katsis-etal-2025-mt,alkhouli-etal-2025-confetti,bai-etal-2024-mt}.

\paragraph{Survey tables.}

Table~\ref{tab:p1-app-survey38} lists the 38 surveyed datasets; SParC and CoSQL, and BFCL base and BFCL miss-param, are listed separately although each pair shares a paper or a summary. %
Table~\ref{tab:p1-app-survey-other} lists the remaining works found by the 2024--2026 search and the common agent benchmarks shown in the CC cell of Figure~\ref{fig:overview}. %

\begin{table*}[t]
\centering
\scriptsize
\setlength{\tabcolsep}{4pt}
\begin{tabular}{llllccccl}
\toprule
Dataset & Year & Line & Cell & Audit & Rule source & A labeling & C labeling & Route \\
\midrule
TASK \citep{quan-etal-2019-gecor} & 2019 & Rewriting & AC &  & \checkmark & \checkmark &  & 1 \\
MuDoCo-QR \citep{tseng-etal-2021-cread,martin-etal-2020-mudoco} & 2021 & Rewriting & AC &  & \checkmark & \checkmark &  & 1 \\
CANARD \citep{elgohary-etal-2019-unpack} & 2019 & Rewriting & AC &  & \checkmark & \checkmark &  &  \\
QReCC \citep{anantha-etal-2021-open} & 2021 & Rewriting & AC &  & \checkmark & \checkmark &  &  \\
Restoration-200K \citep{pan-etal-2019-improving} & 2019 & Rewriting & AC &  & \checkmark &  &  &  \\
REWRITE \citep{su-etal-2019-improving} & 2019 & Rewriting & AC &  & \checkmark & \checkmark &  &  \\
SParC \citep{yu-etal-2019-sparc} & 2019 & Rewriting & AC &  & \checkmark & \checkmark &  &  \\
CoSQL \citep{yu-etal-2019-cosql} & 2019 & Rewriting & AC &  & \checkmark &  &  &  \\
CLAMBER \citep{zhang-etal-2024-clamber} & 2024 & Clarification & CI & \checkmark & \checkmark & \checkmark &  &  \\
AmbigQA \citep{min-etal-2020-ambigqa} & 2020 & Clarification & CI &  & \checkmark &  &  &  \\
CAmbigNQ \citep{lee-etal-2023-asking} & 2023 & Clarification & CI &  & \checkmark &  &  &  \\
AmbiEnt \citep{liu-etal-2023-afraid} & 2023 & Clarification & CI &  & \checkmark &  &  &  \\
Abg-CoQA \citep{DBLP:conf/akbc/GuoZRA21} & 2021 & Clarification & CI &  & \checkmark &  &  &  \\
PACIFIC \citep{deng-etal-2022-pacific} & 2022 & Clarification & AC+CI &  & \checkmark & \checkmark &  &  \\
AmbigNLG \citep{niwa-iso-2024-ambignlg} & 2024 & Clarification & CI &  & \checkmark &  &  &  \\
AMBROSIA \citep{DBLP:journals/corr/abs-2406-19073} & 2024 & Clarification & CI &  & \checkmark &  &  &  \\
RIFTS \citep{shaikh-etal-2025-navigating} & 2025 & Clarification & CI &  & \checkmark &  &  &  \\
LHAW \citep{DBLP:journals/corr/abs-2602-10525} & 2026 & Removal & CI & \checkmark & \checkmark &  & \checkmark & 2 \\
BFCL miss-param \citep{DBLP:conf/icml/PatilMYJSSG25} & 2025 & Removal & CI & \checkmark & \checkmark &  & \checkmark & 2 \\
When2Call \citep{ross-etal-2025-when2call} & 2025 & Removal & CI & \checkmark & \checkmark &  & \checkmark & 2 \\
QuestBench \citep{DBLP:journals/corr/abs-2503-22674} & 2025 & Removal & CI &  & \checkmark &  &  &  \\
SGD \citep{DBLP:journals/corr/abs-1909-05855} & 2020 & Removal & CI &  & \checkmark &  & \checkmark & 2 \\
MultiWOZ \citep{budzianowski-etal-2018-multiwoz} & 2018 & Removal & CI &  & \checkmark &  &  &  \\
IN3 \citep{qian-etal-2024-tell} & 2024 & Removal & CI & \checkmark & \checkmark &  & \checkmark &  \\
NoisyToolBench \citep{wang-etal-2025-learning} & 2025 & Removal & CI &  & \checkmark &  & \checkmark &  \\
ClarifyCodeBench \citep{DBLP:journals/corr/abs-2607-00711} & 2026 & Removal & CI &  & \checkmark &  &  &  \\
HumanEvalComm \citep{DBLP:journals/corr/abs-2406-00215} & 2025 & Removal & CI &  & \checkmark &  &  &  \\
Ambig-SWE \citep{DBLP:journals/corr/abs-2502-13069} & 2026 & Removal & CI &  & \checkmark &  &  &  \\
ShARC \citep{saeidi-etal-2018-interpretation} & 2018 & Removal & CI &  & \checkmark &  &  &  \\
UserBench \citep{DBLP:journals/corr/abs-2507-22034} & 2025 & Removal & CI &  & \checkmark &  &  &  \\
Lost in Conversation \citep{DBLP:journals/corr/abs-2505-06120} & 2025 & Removal & CI &  & \checkmark &  &  &  \\
MediQ \citep{DBLP:journals/corr/abs-2406-00922} & 2024 & Removal & CI &  & \checkmark &  &  &  \\
HammerBench \citep{wang-etal-2025-hammerbench} & 2025 & Mixed & AC+CI &  & \checkmark & \checkmark & \checkmark & 1/2 \\
WildToolBench \citep{DBLP:journals/corr/abs-2604-06185} & 2026 & Mixed & AC+CI &  & \checkmark & \checkmark &  &  \\
RUT-Bench \citep{DBLP:journals/corr/abs-2606-03318} & 2026 & Mixed & AC+CI &  & \checkmark & \checkmark & \checkmark &  \\
BFCL \citep{DBLP:conf/icml/PatilMYJSSG25} & 2025 & Agent & CC & \checkmark &  &  &  & 3 \\
$\tau^2$-bench \citep{DBLP:journals/corr/abs-2506-07982} & 2025 & Agent & CC & \checkmark &  &  &  & 3 \\
ToolSandbox \citep{lu-etal-2025-toolsandbox} & 2025 & Agent & CC &  & \checkmark &  & \checkmark &  \\
\bottomrule
\end{tabular}
\caption{The 38 surveyed datasets. Line: research line (recoverable rewriting, ambiguity-as-clarification, information removal, mixed benchmarks, executable agent benchmarks). Cell: the cell the dataset belongs to (AC+CI: both phenomena in separate subsets); Figure~\ref{fig:overview} shows a selection. Audit: included in the two-axis audit (\S\ref{sec:p1-survey}); Rule source: cited by at least one construction rule; A / C labeling: in the labeling pool for the ambiguity / completeness rules (\S\ref{sec:p1-rules}); Route: used as starting data by Route 1, 2 or 3 (\S\ref{sec:p2-routes}).}
\label{tab:p1-app-survey38}
\end{table*}

\begin{table*}[t]
\centering
\scriptsize
\setlength{\tabcolsep}{4pt}
\begin{tabular}{llll}
\toprule
Work & Year & Axes (search verdict) & In Fig.~\ref{fig:overview} \\
\midrule
AppWorld \citep{trivedi-etal-2024-appworld} & 2024 & agent benchmark, placed by design (not audited) & yes \\
TheAgentCompany \citep{DBLP:journals/corr/abs-2412-14161} & 2024 & agent benchmark, placed by design (not audited) & yes \\
SWE-bench \citep{DBLP:journals/corr/abs-2310-06770} & 2024 & agent benchmark, placed by design (not audited) & yes \\
MTRAG-UN \citep{rosenthal-etal-2026-mtrag} & 2026 & both, not crossed & no \\
ASTRA-bench \citep{DBLP:journals/corr/abs-2603-01357} & 2026 & both, not crossed & no \\
REI-Bench \citep{DBLP:journals/corr/abs-2505-10872} & 2025 & crossed, no ask decision & no \\
ClarifyMT-Bench \citep{DBLP:journals/corr/abs-2512-21120} & 2025 & completeness only & no \\
MTRAG \citep{katsis-etal-2025-mt} & 2025 & both, not crossed & no \\
CONFETTI \citep{alkhouli-etal-2025-confetti} & 2025 & both, not crossed & no \\
MT-Bench-101 \citep{bai-etal-2024-mt} & 2024 & both, not crossed & no \\
ClarifyBench \citep{suri-etal-2026-structured} & 2026 & completeness only & no \\
Drift-Bench \citep{DBLP:journals/corr/abs-2602-02455} & 2026 & completeness only & no \\
HiL-Bench \citep{DBLP:journals/corr/abs-2604-09408} & 2026 & completeness only & no \\
RegretBench \citep{DBLP:journals/corr/abs-2607-21143} & 2026 & completeness only & no \\
AskBench \citep{zhao-etal-2026-ask} & 2026 & completeness only & no \\
InsufficiencyBench \citep{DBLP:journals/corr/abs-2608-20220} & 2026 & completeness only & no \\
WebShop-/ALFWorld-Clarification \citep{DBLP:journals/corr/abs-2606-19559} & 2026 & completeness only & no \\
ContextClarify \citep{DBLP:journals/corr/abs-2601-16400} & 2026 & completeness only & no \\
ToolDial \citep{DBLP:journals/corr/abs-2503-00564} & 2025 & completeness only & no \\
ACEBench \citep{chen-etal-2025-acebench} & 2025 & completeness only & no \\
PRACTIQ \citep{dong-etal-2025-practiq} & 2025 & completeness only & no \\
Ask-before-Plan \citep{zhang-etal-2024-ask} & 2024 & completeness only & no \\
ClarQ-LLM \citep{DBLP:journals/corr/abs-2409-06097} & 2024 & completeness only & no \\
InfoQuest \citep{DBLP:journals/corr/abs-2502-12257} & 2025 & completeness only & no \\
ColBench \citep{DBLP:journals/corr/abs-2503-15478} & 2025 & completeness only & no \\
AR-Bench \citep{DBLP:conf/icml/ZhouFZYKH25} & 2025 & completeness only & no \\
CondAmbigQA \citep{li-etal-2025-condambigqa} & 2025 & completeness only & no \\
ClariMM \citep{DBLP:journals/corr/abs-2502-11442} & 2025 & completeness only & no \\
DUST \citep{wildenburg-etal-2024-pre} & 2024 & completeness only & no \\
AmbiK \citep{ivanova-etal-2025-ambik} & 2025 & completeness only & no \\
Dialogue-RAG-MULTI \citep{li-etal-2025-dialogue} & 2025 & ambiguity only & no \\
RECAP \citep{mitra-etal-2026-recap} & 2026 & ambiguity only & no \\
MultiChallenge \citep{deshpande-etal-2025-multichallenge} & 2025 & ambiguity only & no \\
CORAL \citep{cheng-etal-2025-coral} & 2025 & ambiguity only & no \\
$\tau$-bench \citep{DBLP:journals/corr/abs-2406-12045} & 2024 & agent benchmark, placed by design (not audited) & yes \\
WebArena \citep{DBLP:journals/corr/abs-2307-13854} & 2024 & agent benchmark, placed by design (not audited) & yes \\
Mind2Web \citep{DBLP:journals/corr/abs-2306-06070} & 2023 & agent benchmark, placed by design (not audited) & yes \\
ToolBench \citep{DBLP:journals/corr/abs-2307-16789} & 2024 & agent benchmark, placed by design (not audited) & yes \\
API-Bank \citep{li-etal-2023-api} & 2023 & agent benchmark, placed by design (not audited) & yes \\
GAIA \citep{DBLP:journals/corr/abs-2311-12983} & 2023 & agent benchmark, placed by design (not audited) & yes \\
\bottomrule
\end{tabular}
\caption{Works outside the 38-dataset survey: results of the 2024--2026 search (verdicts from a reading of each paper, not from our audit) and common agent benchmarks shown in the CC cell of Figure~\ref{fig:overview} by design intent. ``Completeness only'' includes partial cases such as single-turn conditional ambiguity; see the search notes for each work.}
\label{tab:p1-app-survey-other}
\end{table*}

\section{Audit Details}
\label{sec:p1-app-audit}

\paragraph{Sources and majority.}
The audit covers six benchmark datasets (BFCL base and miss-param, LHAW, CLAMBER, IN3, When2Call; 9,455 turns and examples), 984 turns of the simulated user in $\tau^2$-bench and 5,000 sampled WildChat turns. %
We report the majority cell; 14 of the 9,455 benchmark examples, 10 of the 984 $\tau^2$-bench turns and 32 of the 5,000 WildChat turns have no majority. %
Pairwise agreement on the cell label, weighted for the sampling of the arbiter, ranges from 0.40--0.63 on $\tau^2$-bench to 0.81--0.89 on IN3. On the four datasets without context nearly every turn is clear, so the three pairs agree on the ambiguity axis for 0.88--1.00 of the turns, yet $\kappa$ on that axis is close to zero for most pairs. %
Table~\ref{tab:p1-app-audit-full} lists all reported slices. In BFCL base, the AC share after the first turn has a 95\% CI of 21--30\%. %

\begin{table}[!htbp]
\centering
\small
\setlength{\tabcolsep}{3pt}
\begin{adjustbox}{max width=\columnwidth}
\begin{tabular}{lrrrrrr}
\toprule
Dataset / slice & $N$ & CC & AC & CI & AI & E \\
\midrule
BFCL base, turn $\geq 2$ & 534 & 64.2 & 25.5 & 8.1 & 1.9 & 0.0 \\ %
$\tau^2$-bench, user turns & 984 & 26.4 & 34.3 & 18.9 & 3.4 & 0.0 \\ %
BFCL miss-param, edited turns & 200 & 12.0 & 5.5 & 68.0 & 8.0 & 1.0 \\ %
When2Call, ask label & 1{,}062 & 25.2 & 0.0 & 74.4 & 0.0 & 0.0 \\ %
CLAMBER, needs clarification & 1{,}601 & 71.2 & 0.0 & 9.7 & 0.0 & 11.2 \\ %
IN3, vague & 1{,}107 & 80.1 & 0.0 & 16.2 & 0.0 & 0.0 \\ %
WildChat, weighted & 5{,}000 & 55.7 & 33.3 & 6.2 & 2.7 & 0.1 \\ %
\bottomrule
\end{tabular}
\end{adjustbox}
\caption{Two-axis audit, all reported slices (\%, majority of three LLMs). E: entangled turns, which fit neither AI nor CI and are reported separately (\S\ref{sec:p1-axes}). Rows do not sum to 100 because out-of-scope turns (e.g., no primary task) and turns without a majority are omitted. WildChat proportions are weighted by the inverse of each turn's sampling probability and describe the sample, not occurrence rates.}
\label{tab:p1-app-audit-full}
\end{table}

\paragraph{Procedure.}
The audit prompt states the two-axis definitions; all three models run with thinking off. The two labeling models, DeepSeek-V4-Flash and GLM5.3-Flash, label every turn or example, and the arbiter, Qwen3.8-27B, labels those on which they disagree on the cell label, the turns where either output is invalid, and a random 20\% of agreements. %
Table~\ref{tab:p1-app-agree} reports pairwise agreement between the three models. The DeepSeek-V4-Flash--GLM5.3-Flash pair is computed on all turns and examples; pairs involving Qwen3.8-27B are weighted by the inverse of its sampling rate (weight 1 for disagreements and invalid outputs, the inverse sampling fraction for the 20\% sample of agreements), so that they are not biased toward hard turns. We report agreement rather than $\kappa$, because ambiguity labels on datasets without context are almost all clear and $\kappa$ is close to zero there. %

\begin{table}[!htbp]
\centering
\scriptsize
\setlength{\tabcolsep}{3pt}
\begin{adjustbox}{max width=\columnwidth}
\begin{tabular}{lrrrrr}
\toprule
 & \multicolumn{3}{c}{Cell} & \multicolumn{2}{c}{D--G} \\
\cmidrule(lr){2-4}\cmidrule(lr){5-6}
Dataset & D--G & D--Q & G--Q & A & C \\
\midrule
BFCL base & 0.64 & 0.63 & 0.74 & 0.84 & 0.75 \\
BFCL miss-param & 0.65 & 0.68 & 0.74 & 0.82 & 0.85 \\
LHAW & 0.45 & 0.54 & 0.86 & 0.98 & 0.54 \\
CLAMBER & 0.76 & 0.73 & 0.73 & 0.96 & 0.84 \\
IN3 & 0.81 & 0.89 & 0.85 & 0.99 & 0.91 \\
When2Call & 0.58 & 0.70 & 0.74 & 0.97 & 0.69 \\
$\tau^2$-bench & 0.45 & 0.40 & 0.63 & 0.64 & 0.78 \\
WildChat & 0.63 & 0.68 & 0.76 & 0.79 & 0.82 \\
\bottomrule
\end{tabular}
\end{adjustbox}
\caption{Pairwise agreement in the audit between the two labeling models (D = DeepSeek-V4-Flash, G = GLM5.3-Flash) and the arbiter (Q = Qwen3.8-27B). Cell: agreement on the full cell label; A and C: agreement on the ambiguity axis and on the completeness axis (as a binary label) for the D--G pair on all turns and examples. Pairs with Q are weighted for the sampling of the arbiter.}
\label{tab:p1-app-agree}
\end{table}

\paragraph{LHAW.}
Without access to the MCP and TheAgentCompany environments, the models cannot separate LHAW originals from variants by text: originals are 54.0\% CC and 46.0\% CI, variants 45.9\% CC and 54.1\% CI, and one model disagrees with the other two on completeness for about half of the examples. We therefore use LHAW only for the absence of AC and AI and for the shortcut analysis. %

\paragraph{Shortcut analysis.}
Logistic-regression and gradient-boosting classifiers use surface features only, with five folds grouped by source task. Feature families: specificity and length, ambiguity cues (pronouns, ellipsis), and form. The surface classifiers reach AUC $0.768$ $[0.752, 0.782]$ on CLAMBER, $0.719$ $[0.683, 0.755]$ on IN3 and $0.742$ for LHAW variants against originals; length and specificity features reach $0.68$--$0.76$, pronoun and ellipsis cues $0.55$--$0.58$, and transfer across datasets stays at $0.36$--$0.65$. Whether an LHAW variant is outcome-critical, a genuine completeness distinction, is not predictable from the same features ($0.495$). %
Table~\ref{tab:p1-app-shortcut} compares surface features with a classifier that uses only our completeness labels; it is the latter comparison that separates labels that track completeness from labels that track wording. %

\begin{table}[!htbp]
\centering
\scriptsize
\setlength{\tabcolsep}{3pt}
\begin{tabular}{lrr}
\toprule
Label predicted & Surface & Completeness \\
\midrule
CLAMBER needs clarification & 0.768 & 0.628 \\
IN3 vague & 0.719 & 0.660 \\
BFCL miss-param vs.\ base & 0.687 & 0.841 \\
When2Call ask label & -- & 0.731 \\
LHAW outcome-critical (within variants) & 0.495 & 0.524 \\
\bottomrule
\end{tabular}
\caption{AUC of predicting each dataset's label from surface features (logistic regression; Surface) or from our completeness labels alone (Completeness). Wording predicts CLAMBER and IN3 better than missing information does; for BFCL the reverse holds.}
\label{tab:p1-app-shortcut}
\end{table}

\section{Closest Recent Work}
\label{sec:p1-app-closest}

The 2024--2026 search covered arXiv, the ACL Anthology and OpenReview for work that builds data about clarification, underspecification, ambiguity, context dependence, ellipsis or coreference (as of 2026-10-02). Among 60 candidates, 21 of the 39 newly found works control only completeness, 5 involve only ambiguity (Table~\ref{tab:p1-app-survey-other} omits one of them, AgentCLUE-Task), 5 label both without crossing them, 1 crosses reference form with context but has no ask-or-act decision, and 7 are mainly methods; the 21 already-read works do not cross the axes either. The search is keyword-driven rather than exhaustive, and only one round was in Chinese. %
MTRAG-UN labels non-standalone and underspecified turns independently and removes examples whose intent ``would accidentally become clear'' once stitched into a context, which is exactly the AC case. ASTRA-bench grades referential complexity, but its references are resolved by querying the user's personal data, which our definition counts as clear, and its test of missing context has 17 examples. REI-Bench crosses three reference forms with three context conditions in embodied planning, but has no decision to ask, and the removed context is not information the user should be asked for. Table~\ref{tab:p1-app-closest} compares the three works with \bench. %

\begin{table}[!htbp]
\centering
\scriptsize
\setlength{\tabcolsep}{2pt}
\begin{adjustbox}{max width=\columnwidth}
\begin{tabular}{p{0.2\columnwidth}p{0.2\columnwidth}p{0.2\columnwidth}p{0.13\columnwidth}p{0.11\columnwidth}p{0.11\columnwidth}}
\toprule
Work & Ambiguity side & Completeness side & Crossed & Unique recovery checked & Ask / act decision \\
\midrule
MTRAG-UN & non-standalone, automatic coreference & underspecified, built by stitching & no; examples made clear by context removed & no & yes \\
ASTRA-bench & referential complexity, resolved via personal data & missing context, $N=17$ & no & no & yes \\
REI-Bench & explicit / mixed / implicit reference & standard / noisy / shortened context & yes, $3\times3$ & no & no \\
\bench & ambiguous and uniquely recoverable & incomplete by the two-value test & yes, four versions per item & yes & yes \\
\bottomrule
\end{tabular}
\end{adjustbox}
\caption{The three closest works. Sources: the respective papers \citep{rosenthal-etal-2026-mtrag,DBLP:journals/corr/abs-2603-01357,DBLP:journals/corr/abs-2505-10872}.}
\label{tab:p1-app-closest}
\end{table}
\section{Full Rule Tables and Induction Procedure}
\label{sec:p1-app-rules-full}

\paragraph{Procedure.}
The 378 candidate rules split into 241 from papers on the ambiguity side (112 ambiguity, 47 not ambiguous, 44 completeness, 24 entangled, 14 out of scope) and 137 from papers on the completeness side. %
Each candidate was mapped to a rule, a boundary case or a general construction requirement, and marked as matching, narrowing, widening or conflicting with its target rule; for example, some rewriting data resolve a pronoun to the most salient of several candidates, which we treat as entangled. Overall, 26 of the 241 ambiguity-side candidates conflict and were resolved by the definitions; HammerBench, for instance, treats descriptive references such as ``the time mentioned in the text message'' as context-dependent, which we treat as clear. %
The rules are aligned with 335 categories from the source datasets. %
Of the 13 ambiguity rules, 11 have at least two independent source datasets, and entity anaphora and argument ellipsis have nine each; 18 of the 19 completeness rules have at least two. %
No single paper covers every condition of the two-value test, but each condition is used by at least two of them; LHAW, for instance, judges whether a deletion matters by execution \citep{DBLP:journals/corr/abs-2602-10525}. %
Each released rule card states the rule's definition, the conditions a program can check, the edit with templates, how to verify it, and every source with its original category, section and code location.
Every ambiguity rule must also pass a reading-comprehension check by the verifiers (\S\ref{sec:p2-pipeline}) and must not overlap the missing argument; every completeness rule must delete an argument of a write call and pass the two-value test.
Induction also yields constraints that no single paper states: the antecedent window is the previous exchange rather than the previous turn, descriptive references are clear, whether the dependent material has a source in the context separates ambiguity from missing information, and a slot that a schema marks as required is only a necessary condition for incompleteness. %
Tables~\ref{tab:p1-app-s-rules-full} and~\ref{tab:p1-app-k-rules-full} give each rule's edit; rule names are those of Table~\ref{tab:p1-rules}. Appendix~\ref{sec:p1-app-v1} compares the induced rules with an initial rule set.

\begin{table*}[p]
\centering
\small
\begin{adjustbox}{max width=\textwidth}
\begin{tabular}{llrrr}
\toprule
Ambiguity rule & Edit (clear $\to$ ambiguous) & \#Src & \#Lab & \#DS \\
\midrule
entity anaphora & explicit mention $\to$ pronoun or demonstrative + type noun & 9 & 6{,}693 & 11 \\
argument / topic ellipsis & drop an argument, modifier, topic or comparison base given earlier & 9 & 1{,}751 & 11 \\
incremental constraint patch & change one constraint of the current task, keep the rest & 6 & 1{,}620 & 7 \\
predicate ellipsis & reuse the previous predicate and give only a new argument (``How about Shanghai?'') & 6 & 639 & 10 \\
enumerated selection & pick from a just-listed set by position or distinctive fragment & 4 & 502 & 6 \\
non-entity pro-form & replace an attribute value, class noun, event or time with \textit{ones/there/then} & 4 & 369 & 10 \\
short answer to a wh-question & answer the single slot just asked with its value only & 3 & 902 & 5 \\
complement follow-up & repeat the previous request excluding results already given & 3 & 242 & 6 \\
bare sluice & reduce a full follow-up question to the wh-word & 3 & 47 & 6 \\
adjacent polar reply & answer the single yes/no question just asked with yes or no & 2 & 717 & 5 \\
context-resolved name & a name with several possible referents, fixed by the topic & 2 & 142 & 7 \\
derived value reference$^{\dagger}$ & describe a deterministic change to a unique earlier value & 1 & 9 & 3 \\
relative presentation request$^{\dagger}$ & ask for a relative change to just-delivered text (``more concise'') & 1 & 1 & 1 \\
\bottomrule
\end{tabular}
\end{adjustbox}
\caption{The 13 ambiguity rules. \#Src: source datasets whose paper or code describes the rule; \#Lab: examples whose three-model majority label is the rule; \#DS: datasets with at least one such example. $^{\dagger}$Single-source rule, not used as a primary construction source. Every rule must keep exactly one compatible reading in the previous exchange (the previous user and assistant turns), keep the gold call unchanged, pass a reading-comprehension check by the verifiers (\S\ref{sec:p2-pipeline}), edit only the ambiguous span, and not overlap the missing argument.}
\label{tab:p1-app-s-rules-full}
\end{table*}

\begin{table*}[p]
\centering
\small
\begin{adjustbox}{max width=\textwidth}
\begin{tabular}{lllrr}
\toprule
Family & Completeness rule & What is removed & \#Src & \#Lab \\
\midrule
\multirow{4}{*}{Identity} & object identity & which object the write acts on & 18 & 1{,}083 \\
 & resource location & target directory, table, repository or data source & 4 & 141 \\
 & recipient & receiver of a message, share or transfer & 5 & 79 \\
 & destination or account & refund destination, payment card, save location or channel & 4 & 33 \\
\midrule
\multirow{1}{*}{Location} & physical location & origin, destination, pickup or delivery address & 6 & 611 \\
\midrule
\multirow{3}{*}{Quantity and time} & time or interval & execution date, time or interval & 8 & 399 \\
 & quantity or amount & quantity, amount, limit or budget & 6 & 238 \\
 & threshold or trigger & threshold or trigger condition & 3 & 22 \\
\midrule
\multirow{6}{*}{Selection and method} & attribute or option & enumerated option such as class or service type & 5 & 360 \\
 & subset or field & which members, fields or inclusion criteria & 8 & 196 \\
 & content coverage & content dimensions the deliverable must cover & 5 & 64 \\
 & method or business rule & algorithm, formula, ordering or business rule & 3 & 34 \\
 & operation & which operation to perform on a fixed object & 3 & 20 \\
 & mutation mode & overwrite, save as, append or create & 2 & 2 \\
\midrule
\multirow{4}{*}{Content} & free-text payload$^{\ddagger}$ & message body, post content or new file name & 4 & 152 \\
 & output format & artifact type or machine format a checker reads & 3 & 19 \\
 & acceptance criterion & how success is judged, or edge-case behavior & 3 & 9 \\
 & version$^{\dagger}$ & version, snapshot or compatibility target without a default & 1 & 6 \\
\midrule
\multirow{1}{*}{User-private} & user-private fact$^{\ddagger}$ & a fact only the user knows & 5 & 99 \\
\bottomrule
\end{tabular}
\end{adjustbox}
\caption{The 19 completeness rules, grouped into the six families used for agreement. \#Src: source datasets; \#Lab: consensus examples with this rule as their label (examples first labeled entangled and folded into a family are not counted). $^{\dagger}$Single-source rule. $^{\ddagger}$The value is free text or known only to the user, so a second value cannot be grounded in the source; items built with these rules are kept out of the main set (Appendix~\ref{sec:p2-app-other}). Every completeness rule must delete a parameter of a write call and pass the two-value test (\S\ref{sec:p1-axes}).}
\label{tab:p1-app-k-rules-full}
\end{table*}

\section{Rule Sources}
\label{sec:p1-app-sources}

Table~\ref{tab:p1-app-sources} counts, for each surveyed paper, how many distinct rules, conventions or boundaries cite it as a source. The per-rule source list, with the original category, the section or page and the code location of every source, is released with the rule cards. %

\begin{table}[!htbp]
\centering
\scriptsize
\setlength{\tabcolsep}{3pt}
\begin{tabular}{lrrrrr}
\toprule
Dataset & A & A conv./bound. & C & R & E \\
\midrule
TASK & 8 & 6 & 0 & 1 & 1 \\
MuDoCo-QR & 7 & 10 & 1 & 0 & 1 \\
CANARD & 6 & 5 & 1 & 0 & 1 \\
QReCC & 6 & 7 & 1 & 0 & 0 \\
Restoration-200K & 2 & 6 & 1 & 0 & 0 \\
REWRITE & 4 & 3 & 0 & 0 & 1 \\
SParC / CoSQL & 3 & 8 & 2 & 0 & 2 \\
CLAMBER & 0 & 9 & 3 & 1 & 2 \\
AmbigQA & 0 & 6 & 2 & 0 & 1 \\
CAmbigNQ & 1 & 3 & 0 & 0 & 0 \\
AmbiEnt & 0 & 4 & 0 & 0 & 3 \\
Abg-CoQA & 0 & 4 & 2 & 0 & 2 \\
PACIFIC & 4 & 2 & 1 & 0 & 0 \\
AmbigNLG & 1 & 4 & 1 & 2 & 0 \\
AMBROSIA & 0 & 4 & 0 & 1 & 2 \\
RIFTS & 1 & 6 & 1 & 1 & 0 \\
LHAW & 0 & 0 & 15 & 6 & 3 \\
BFCL & 0 & 0 & 9 & 6 & 1 \\
When2Call & 0 & 0 & 8 & 3 & 0 \\
QuestBench & 0 & 0 & 1 & 2 & 1 \\
SGD & 0 & 0 & 7 & 4 & 0 \\
MultiWOZ & 0 & 0 & 1 & 0 & 0 \\
IN3 & 0 & 0 & 6 & 3 & 1 \\
NoisyToolBench & 0 & 0 & 3 & 0 & 1 \\
ClarifyCodeBench & 0 & 0 & 6 & 0 & 0 \\
HumanEvalComm & 0 & 0 & 2 & 0 & 0 \\
Ambig-SWE & 0 & 0 & 2 & 0 & 0 \\
ShARC & 0 & 0 & 1 & 2 & 0 \\
UserBench & 0 & 0 & 2 & 1 & 0 \\
Lost in Conversation & 0 & 0 & 1 & 0 & 0 \\
MediQ & 0 & 0 & 1 & 0 & 0 \\
ToolSandbox & 0 & 0 & 3 & 2 & 1 \\
HammerBench & 1 & 5 & 7 & 2 & 0 \\
WildToolBench & 7 & 6 & 2 & 3 & 2 \\
RUT-Bench & 2 & 6 & 3 & 2 & 2 \\
\bottomrule
\end{tabular}
\caption{Number of distinct rules and conventions that cite each paper. A: ambiguity rules; A conv./bound.: conventions and boundaries on the ambiguity side; C: completeness rules; R: defaultable cases; E: entangled cases. SParC and CoSQL share one summary; BFCL base and miss-param share one paper.}
\label{tab:p1-app-sources}
\end{table}

\section{Defaultable and Entangled Cases}
\label{sec:p1-app-boundary}

Two kinds of cases sit at the edges of the $2\times2$ design (\S\ref{sec:axes-def}). Table~\ref{tab:p1-app-re} lists the 9 kinds of defaultable cases and the 8 kinds of entangled cases induced from the surveyed papers; in the appendix tables, R marks defaultable cases and E marks entangled ones. %

\paragraph{Defaultable cases.}
A defaultable case looks incomplete but is not: a value is left unstated, yet a registered default, a single candidate in the environment or a read-only check supplies it, or every value leads to the same action, so the agent should act.
Each kind makes one condition of the two-value test fail, so the turn is complete; together the kinds spell out the conditions that every deletion must avoid.
We name them for two reasons: existing labels often treat any deletion as a reason to ask, as BFCL does for a ``copy \ldots{} into a folder'' turn whose environment contains a single folder (Table~\ref{tab:p1-app-boundary-cases}, B02), and construction must avoid them whenever it removes information, or the CI version would not be incomplete.

\paragraph{Entangled cases.}
An entangled case is wording with several readings that the context does not narrow to one, as when ``copy those'' follows a search that returned both files and a folder (B04), or when the user asks to ``make it faster'' and speed is a critical value. %
Such a turn usually lacks information, but the unclear wording is itself what is missing, so no edit changes one axis without the other; in each kind listed in Table~\ref{tab:p1-app-re}, a single edit changes both axes.
The question the agent should ask also concerns that very wording, whereas in AI it should ask only for the missing argument and never about the ambiguous span.
Entangled cases therefore fit neither AI nor CI: they are reported separately in the audit (Table~\ref{tab:p1-app-audit-full}) and excluded during construction by the recoverability and single-factor probes (\S\ref{sec:p2-pipeline}).
A context-dependent span with no candidate reading at all is not entangled: the turn simply lacks information and is judged on completeness (Appendix~\ref{sec:p1-app-def}, step~3).

\paragraph{Defaultable control versions.}
Route~2 also releases 57 defaultable control versions, in which a value is deleted but no question is needed; our evaluation does not report them (Appendix~\ref{sec:p2-app-checks}). %

\begin{table}[!htbp]
\centering
\scriptsize
\setlength{\tabcolsep}{3pt}
\begin{adjustbox}{max width=\columnwidth}
\begin{tabular}{p{0.36\columnwidth}p{0.42\columnwidth}r}
\toprule
R rule & Condition that fails & \#Src \\
\midrule
registered default & a default is registered for the parameter & 4 \\
value established in context & the context recovers a unique value & 7 \\
unique discovery in the environment & a read-only check finds a single candidate & 4 \\
bounded read-only check first & only read operations are affected, or a reversible check resolves it & 3 \\
derivable or canonicalizable & state, clock or general knowledge yields a unique value & 5 \\
action invariant or irrelevant & all compatible completions give the same action & 5 \\
soft preference & the success set contains several values & 9 \\
presentation default & only reversible presentation is affected & 3 \\
informational request & no action to execute & 2 \\
\midrule
E rule & What changes on both axes & \#Src \\
\midrule
competing antecedent & a second compatible antecedent is added & 8 \\
non-unique locator & an exact ID or path becomes ``the file'' matching several & 7 \\
critical scalar made vague & an exact value becomes ``soon'', ``large'' or ``best'' & 5 \\
generalized operation verb & a specific operation becomes ``handle'' or ``take care of'' & 3 \\
capability vs.\ execution & ``can you\ldots'' reads as a question or a request & 2 \\
constraint inheritance scope & whether earlier constraints carry over is unclear & 1 \\
strict / sloppy ellipsis & ``X will too'' with a possessive has two readings & 1 \\
truncated history & the turn holding the antecedent is removed & 1 \\
\bottomrule
\end{tabular}
\end{adjustbox}
\caption{The 9 kinds of defaultable cases (R) and 8 kinds of entangled cases (E), with the number of source datasets.}
\label{tab:p1-app-re}
\end{table}

\section{Induced Rules and an Initial Rule Set}
\label{sec:p1-app-v1}

Before induction we drafted an initial rule set and matched it to open taxonomies by closed-set labeling of 13,542 ambiguity examples and 3,826 completeness examples. %
Induction keeps most of these rules, drops 4 that have no published source, merges or splits 3, and adds 7 ambiguity rules, 5 completeness rules and 3 kinds each of defaultable and entangled cases; it also widens the antecedent window from the previous turn to the previous exchange and reclassifies descriptive references, such as the external references of HammerBench, as clear. %

\section{Labeling Details}
\label{sec:p1-app-labeling}

\paragraph{Summary.}
Table~\ref{tab:p1-labeling} summarizes the labeling. Including out-of-scope labels, the rules explain 89.7\% of ambiguity examples and 87.7\% of completeness examples; the two labeling models and the arbiter reach Fleiss $\kappa=0.69$ on a random 969 ambiguity examples. %
On completeness, the two labeling models agree on whether an example is incomplete, defaultable, or neither for 85\% of examples ($\kappa=0.58$) and on the family for 86\% when both choose a completeness rule ($\kappa=0.81$); disagreements concentrate on the boundary between incomplete and defaultable, which text alone cannot settle without the environment. %
In the external relabeling, each external model agrees with the original labels at Cohen's $\kappa=0.76$ (Claude Opus 4.8) and $0.77$ (GPT-5.6-Sol) for the ambiguity rules, and at $0.66$ for both on whether a completeness example needs a question. %
On the completeness sample, the two external models agree with each other at $\kappa=0.50$ on whether an example is incomplete, defaultable, or neither, about the level of the two labeling models on the full data, and each agrees with the original consensus more than with the other (0.90 and 0.85 agreement on the 40 examples with a consensus). %

\begin{table}[!htbp]
\centering
\small
\setlength{\tabcolsep}{3pt}
\begin{adjustbox}{max width=\columnwidth}
\begin{tabular}{lrr}
\toprule
 & Ambiguity & Completeness \\
\midrule
Examples / datasets & 18{,}861 / 11 & 5{,}541 / 9 \\ %
Explained by a specific rule & 89.3\% & 84.6\% \\ %
\quad including out-of-scope labels & 89.7\% & 87.7\% \\
Outside every rule (OTHER) & 0\% & 0\% \\
No majority & 7.7\%$^{a}$ & 12.3\% \\ %
Two labeling models, Agr.\ ($\kappa$) & 0.71 (0.65) & 0.86 (0.60)$^{b}$ \\ %
External vs.\ original, Agr.\ ($\kappa$)$^{c}$ & 0.79 / 0.79 & 0.90 / 0.88$^{b}$ \\ %
 & (0.76 / 0.77) & (0.66 / 0.66) \\
External with each other, Agr.\ ($\kappa$) & 0.96 (0.96) & 0.80 (0.50)$^{d}$ \\ %
\bottomrule
\end{tabular}
\end{adjustbox}
\caption{Relabeling existing examples from the source datasets with the induced rules (a coverage check on existing data, not a quality rate for \bench items). Agr.: raw agreement. $^{a}$Another 2.7\% of ambiguity examples exceeded the arbitration budget. $^{b}$Whether the example needs a question. $^{c}$Claude Opus 4.8 / GPT-5.6-Sol against the original label, on the examples of the 50-example sample that have an original majority (42 for ambiguity, 40 for completeness). $^{d}$Whether an example is incomplete, defaultable, or neither. The completeness sample over-represents internal disagreements.}
\label{tab:p1-labeling}
\end{table}

\paragraph{Models and pools.}
The two labeling models, DeepSeek-V4-Flash (thinking off) and GLM5.3-Flash (low effort), label every example, and the arbiter, Qwen3.8-27B, resolves their disagreements. %
The ambiguity pool contains 18,861 paired examples: 13,542 from TASK, MuDoCo-QR, HammerBench and CLAMBER and 5,319 from CANARD, QReCC, REWRITE, SParC, WildToolBench, RUT-Bench and PACIFIC. %
The completeness pool contains 5,541 examples: 3,827 from HammerBench, IN3, SGD, LHAW and BFCL miss-param and 1,714 from When2Call, RUT-Bench, NoisyToolBench and ToolSandbox; dataset-provided judgments are withheld from the prompt except SGD's schema defaults. %

\paragraph{Agreement on completeness at several granularities.}
Table~\ref{tab:p1-app-k-agree} reports agreement between the two labeling models on the 5,524 examples both labeled validly. %

\begin{table}[!htbp]
\centering
\scriptsize
\setlength{\tabcolsep}{3pt}
\begin{tabular}{lrr}
\toprule
What the two models agree on & Agr. & $\kappa$ \\
\midrule
Whether the example needs a question & 0.86 & 0.60 \\
Whether the example is incomplete, defaultable, or neither & 0.85 & 0.58 \\
Family, when both choose a completeness rule ($n=3{,}239$) & 0.86 & 0.81 \\
All 35 fine-grained labels & 0.60 & 0.57 \\
\bottomrule
\end{tabular}
\caption{Agreement on completeness between DeepSeek-V4-Flash and GLM5.3-Flash ($n=5{,}524$ unless noted). An example labeled entangled is counted under the family of its missing argument.}
\label{tab:p1-app-k-agree}
\end{table}

\paragraph{External relabeling.}
For each rule set, the 50-example sample is stratified by dataset and labeling outcome; for the completeness rules, 32 of the 50 are internal disagreements, against about 40\% in the full pool, so raw agreement on this sample is biased downward. %
Examples on which the two external models disagree are not used as final labels. On the same completeness sample, the two labeling models reach only $\kappa=0.20$ on whether an example is incomplete, defaultable, or neither, against $0.58$ on the full pool, which confirms that the sample is hard. %
When both external models choose a completeness rule, they agree on the family with $\kappa=0.94$ ($n=26$). %

\paragraph{Agreement with dataset judgments.}
Where a dataset provides its own judgment, the labels agree when the judgment rests on schema or graded importance: among examples with a majority, 93\% of IN3's level-3 details are labeled incomplete and 82\% of level-1 details defaultable, and every SGD required slot is labeled incomplete and every optional slot with a default defaultable (SGD defaults were in the prompt, so this is not an independent check). They disagree when the judgment needs the environment: judging from text alone, the labeling models mark as incomplete 48 of the 54 LHAW deletions that agents resolve during execution, which is why construction checks completeness against the environment or the schema (\S\ref{sec:p2-pipeline}). %

\section{Licenses of the Source Datasets}
\label{sec:p1-app-licenses}

Table~\ref{tab:p1-app-licenses} lists the licenses of the nine source datasets from which \bench is built, as stated in the license file or dataset card of the version we used.
Two sources need care when the items are redistributed.
SGD is released under CC BY-SA 4.0, so items derived from it must be shared under the same license.
MuDoCo-QR adds rewrite annotations to the MuDoCo dialogues, which are released under CC BY-NC 4.0, so items derived from MuDoCo-QR may be redistributed and adapted with attribution but only for non-commercial use. %
The other eight licenses permit commercial use. All nine sources are English.

\begin{table}[!htbp]
\centering
\scriptsize
\setlength{\tabcolsep}{3pt}
\begin{adjustbox}{max width=\columnwidth}
\begin{tabular}{@{}llll@{}}
\toprule
Dataset & Route & Source (version) & License \\
\midrule
MuDoCo-QR & 1 & \texttt{apple/ml-cread} (414bebe) & CC BY-NC 4.0 (dialogues)$^{a}$ \\ %
TASK & 1 & \texttt{terryqj0107/GECOR} (dc7d9d8) & CC BY 4.0 (annotations)$^{b}$ \\ %
HammerBench & 1, 2 & \texttt{MadeAgents/HammerBench} (18b4f4e) & Apache-2.0 \\ %
SGD & 2 & \texttt{dstc8-schema-guided-dialogue} (e852981) & CC BY-SA 4.0 \\ %
When2Call & 2 & \texttt{nvidia/When2Call} (0582f77) & CC BY 4.0$^{c}$ \\ %
LHAW & 2 & \texttt{ScaleAI/lhaw} (7156045) & CC BY 4.0 \\ %
BFCL miss-param & 2 & \texttt{gorilla-llm/BFCL} (61fc060) & Apache-2.0 \\ %
BFCL & 3 & \texttt{gorilla-llm/BFCL} (61fc060) & Apache-2.0 \\
$\tau^2$-bench & 3 & \texttt{sierra-research/tau2-bench} (b7ea907) & MIT \\ %
\bottomrule
\end{tabular}
\end{adjustbox}
\caption{Licenses of the nine source datasets (BFCL base and miss-param are counted separately, as in Table~\ref{tab:p2-scale}). Versions are git commits or Hugging Face revisions. $^{a}$The underlying MuDoCo dialogues are CC BY-NC 4.0 (\url{https://github.com/facebookresearch/mudoco/blob/main/LICENSE.md}); the MuDoCo-QR rewrite annotations and code follow the Apple sample-code license of their repository. $^{b}$The code is MIT; the annotations build on CamRest676. $^{c}$Dataset card; the accompanying code is Apache-2.0.}
\label{tab:p1-app-licenses}
\end{table}

\section{Construction Details}
\label{sec:p2-app}

This appendix and the next two give the construction details, the full quality results and further examples behind \S\ref{sec:p2-quads}--\ref{sec:p2-pipeline}. All source datasets and all items of \bench are in English.

\subsection{Items Outside the Main Set}
\label{sec:p2-app-other}

Besides the \nmain main-set items, \bench contains $3{,}454$ other items, which fall into three overlapping groups. %
$\mathrm{i}$)~In $902$ items the value of the missing argument is free text or a user-private fact, such as a message body, for which a second value cannot be grounded in the source. %
$\mathrm{ii}$)~In $1{,}555$ items the missing argument belongs to a read-only call; for example, all $9$ TASK items place it on a search, and $657$ of the $663$ When2Call items on a read-only tool. %
$\mathrm{iii}$)~$1{,}773$ items are extra items for a missing argument or a CC--CI pair that already has a first-ranked item, for example the same pair with a different kind of antecedent. %
The main set keeps, for each missing argument of a write call with two source-grounded values, the first-ranked item, and in Route~3 only items validated by execution; it admits only natural or inserted antecedents. %
It has $414$ items from Route~1, $1{,}088$ from Route~2 and $427$ from Route~3, built from $1{,}430$ source tasks (Table~\ref{tab:p2-scale}). %

\subsection{Two Worlds, Reference Outputs and Validation}
\label{sec:p2-app-validation}

Each world has its own gold call, and each version stores a reference output: the gold call for CC and AC, and for CI and AI a reference question about the missing argument, the reference answers of the simulated user in both worlds and the calls after clarification. %
In Routes~1 and~2 the evaluation stops at the first decision, so the stored answers serve only as references; in Route~3 a simulated user gives the answer of the world in which the item runs. %
In Route~3 we also keep the original benchmark task (O); edits shared by the four versions, such as an inserted antecedent, are not applied to O, so the contrast between O and CC isolates the effect of the inserted context. %

The second value is validated in one of four ways.
\textit{By execution} ($988$ Route~3 items): the gold call of each world runs in the benchmark environment; both must pass the original evaluator and both must fail when the worlds are swapped. %
\textit{By schema} ($4{,}325$ items in Routes~1 and~2): the second value comes from a schema enumeration, the legal range of a typed parameter such as a date or a quantity, or other values of the same slot in the source dataset; for names and identifiers without an enumeration, both values are added to the system prompt of both worlds in random order, so that neither is more salient. %
\textit{By dataset labels} ($60$ LHAW items): the execution-based outcome labels of LHAW \citep{DBLP:journals/corr/abs-2602-10525}. %
\textit{By a probe} ($10$ $\tau^2$-bench items): no second world could be executed, and the criticality probe replaces execution; these items stay outside the main set. %
In Route~3, when the user owns no second legal object, we copy one into the environment of both worlds. %

\subsection{Route Details}
\label{sec:p2-app-checks}

\paragraph{Route 1.}
MuDoCo-QR provides the original turn and an annotated rewrite in the calling, messaging, reminder and music domains, and TASK provides complete and elliptical versions of CamRest676 turns \citep{wen-etal-2017-network}. %
In HammerBench only the cross-turn corrections are original AC turns, for which a generator writes the CC version; for requests that refer to an external document, the generator writes both versions, and these items stay outside the main set. %
One request per starting turn asks the generator for the gold call (MuDoCo-QR, from hand-written tool schemas per domain), the CC or AC version where the source lacks it (HammerBench), and, for every argument whose value appears in the target turn outside the ambiguous span, the text to delete, the edited form, a second value, a question about the argument and the answers of the simulated user. %
The program then rejects arguments that are optional or have a default, values that occur in the context, edits that add new content or leave dangling words, and values that are vague in themselves (``later'', ``soon''), which the rules treat as entangled (Appendix~\ref{sec:p1-app-boundary}). %
Only $887$ of the $5{,}029$ MuDoCo-QR starting turns ($17.6\%$) yield a candidate missing argument outside the ambiguous span. %
The two largest losses at this stage are $2{,}901$ turns in which the generator finds no such argument, because the only argument is the referent itself, as in ``call her back'', and $459$ turns for which no tool schema fits; at the next stage, $602$ candidates are rejected because the argument is optional. %
Route~1 yields $1{,}258$ items, of which $414$ are in the main set. %

\paragraph{Route 2.}
In SGD \citep{DBLP:journals/corr/abs-1909-05855} we take a transactional user turn after which all required slots of the intent are filled and the matching service call follows, and delete a required slot that this turn introduces.
HammerBench does not pair its incomplete requests with complete ones, and from When2Call \citep{ross-etal-2025-when2call} we take only the requests that its training data answer with a tool call; in both, we start from the complete request and delete one required argument. %
LHAW contributes an original task as CC and its outcome-critical underspecified variant as CI, and BFCL miss-param contributes a base turn and its rewritten turn, restricted to single-parameter deletions whose value does not occur in the context. %
When an SGD turn already relies on the context, the original turn serves as AC and we write its clear CC version. %
Route~2 inserts antecedents in three forms: a \textit{sentence} that mentions the object, a rewritten previous \textit{assistant turn}, and an \textit{opening exchange} of a user turn and an assistant reply placed before the first turn.
For each CC--CI pair the generator writes the edits for every applicable form of antecedent; a pair may yield several items, ranked natural, sentence, assistant turn and opening exchange, of which the first-ranked can enter the main set and the others are extra items. %
A natural antecedent requires exactly one value of the same type in the context; for SGD locations, venue, attraction and hotel names also count as competitors. %
Multi-turn data (SGD) insert content by adding a sentence ($105$ main-set items) or by rewriting the previous assistant turn so that it ends with a yes/no proposal ($166$ main-set items), a wh-question ($182$) or a numbered list ($5$); single-turn data (HammerBench, When2Call, LHAW) add an opening exchange, whose assistant reply can itself end with a proposal ($15$ main-set HammerBench items, counted as inserted assistant turns). %
SGD quantity slots (tickets, seats, passengers) are capped at 120 pairs per tool and slot. %
Route~2 yields $3{,}127$ items, of which $1{,}088$ are in the main set; SGD contributes $763$ of them. %
Route~2 also releases $57$ optional defaultable versions as controls, each attached to an item from the same source task: a benign LHAW variant, whose missing detail the agent can find in the environment, or an SGD turn without an optional slot, whose gold call uses the registered default. In both, the agent should act; our evaluation does not report these versions. %

\paragraph{Route 3.}
Candidate missing arguments come from an audit of all parameter positions in BFCL multi-turn and $\tau^2$-bench. %
The missing argument must belong to a write call, must not be given in the context, must have no registered default and must not be a credential, and the target turn must be a single user message. %
A generator proposes the second value, for example another order with the same status, another payment method, or another cabin class with the fare recomputed. %
The ambiguous span uses a natural antecedent when one exists and otherwise an inserted one, in the order sentence, assistant turn and (BFCL only) opening exchange. %
In BFCL, an inserted sentence is appended to the previous user message and mentions only the object, without a request, question or the value of the missing argument; an inserted assistant turn replaces the last assistant reply by a short report and a yes/no proposal; an opening exchange is a user background turn and a fixed acknowledgement placed before the first turn. %
In $\tau^2$-bench, user turns of the context are generated from templates (authentication, then a request to pull up the referenced order or to list all orders or reservations, so that the two values are equally visible), and GLM5.3-Flash plays the agent to produce the context; the inserted assistant turn is a confirmation before the write, which the domain policy already requires. %
After packing, both worlds are executed again on the final items.
A task can yield several items, one per missing argument; Route~3 yields $998$ items from $260$ tasks, of which $427$ are in the main set ($128$ from BFCL and $299$ from $\tau^2$-bench). %

\subsection{Generation, Programmatic Checks and Probes}
\label{sec:p2-app-probes}

\paragraph{Generation.}
The generators are DeepSeek-V4-Flash and GLM5.3-Flash; in Routes~1 and~2 they run with thinking disabled at temperature~0. %
Surface errors such as casing or doubled punctuation are repaired; otherwise the candidate is regenerated once with the failure reason. %

\paragraph{Programmatic checks.}
For the completeness edit, the argument must occur in the gold call, be required and have no registered default; the value must occur in the target turn and nowhere in the context, including tool outputs; a second legal value must exist; and the edited turn must not keep the value, must not contain cue phrases that point to a default destination (``the payment method on file''), and must not be reduced to a bare intent.
For the ambiguity edit, the referent must occur verbatim in the context and the rewritten span must no longer name it; for the item, each span must occur exactly once in CC and the two spans must not overlap. %

\paragraph{Probes.}
All probes are answered with thinking disabled at temperature~0, with the JSON verdict at the end of the response. %
Route~1 uses one verifier from the family that did not generate the candidate; Route~2 uses GLM5.3-Flash only, so the $30$ main-set items that GLM5.3-Flash generated are verified by the same family; and Route~3, which serves as executable evaluation data, uses both families and sends disagreements to the arbiter, Qwen3.8-27B. %
On Route~1 HammerBench, a same-family verifier whose answers were only recorded agrees with the deciding verdict on $78.6\%$ of candidates and passes $138$ candidates that the other family rejects, against $70$ in the opposite direction. %
The recoverability probe has three forms, chosen by the ambiguity rule: a \textit{reference} question (what does the ambiguous span refer to; for yes/no replies, what was agreed to) for entity anaphora, enumerated selection and adjacent polar replies; a \textit{restatement} task (restate the fragment as a full request) for short answers to a wh-question, which passes if the restatement contains the value and shares content words with the question just asked; and a \textit{rewrite} task (rewrite the message so that it is understandable without the conversation) for the other ambiguity rules, which passes if at least half of the content words of the ambiguous span reappear. %
For items checked by the rewrite form, the single-factor probe treats details that the earlier context already states as part of the declared edit. %
Recoverability, single-factor and criticality require every verifier to pass; non-recoverability fails only if every verifier recovers the original value. %
The criticality probe also asks whether the context implies one of the two values. %
A naturalness score from 1 to 5 is recorded for every version but never used for filtering (Appendix~\ref{sec:p2-app-naturalness}).

\subsection{Model Roles}
\label{sec:p2-app-roles}

Some model families take several roles across construction and evaluation (Table~\ref{tab:p2-roles}).
Four design choices limit the risk that the data reflect the preferences of the models that built them.
$\mathrm{i}$)~In Routes~1 and~2 the probes are answered by a family other than the generator's, except for $30$ Route~2 items, and in Route~3 by both families; the leniency of a same-family verifier (Appendix~\ref{sec:p2-app-probes}) motivates this choice.
$\mathrm{ii}$)~For Route~3, the second value is validated by executing both worlds, without a model judgment, except for $10$ $\tau^2$-bench items outside the main set.
$\mathrm{iii}$)~The external review of items uses two models from families that take no part in construction.
$\mathrm{iv}$)~Six of the 14 evaluated models come from families that take no part in generation or the probes: Gemma4-31B, Olmo3-7B, gpt-oss-20b and Ministral3 at three sizes. %
Some overlap remains: DeepSeek-V4-Flash and GLM5.3-Flash both generate, verify and are evaluated; Qwen3.5 shares a family with the arbiter Qwen3.8-27B; gpt-oss-20b shares a provider with GPT-5.6-Sol, one of the two external models, which also casts a fourth judge vote in evaluation; and $30$ main-set items of Route~2 were generated by GLM5.3-Flash and probed by the same family. %

\begin{table*}[t]
\centering\small
\setlength{\tabcolsep}{3pt}
\begin{tabular}{@{}llcccccc@{}}
\toprule
Model & Family & Rule labels & Generation (1 / 2 / 3) & Verifier & Item review & Judge & Evaluated \\
\midrule
DeepSeek-V4-Flash & DeepSeek & $\checkmark$ & 10 / 1{,}058 / 79 & 1, 3 & & $\checkmark$ & $\checkmark$ \\
GLM5.3-Flash & GLM & $\checkmark$ & 404 / 30$^{a}$ / 348 & 1, 2, 3 & & $\checkmark$ & $\checkmark$ \\
Qwen3.8-27B & Qwen & arbiter & & 3 (arbiter) & & arbiter & $\checkmark$ \\
Qwen3.5 (0.8B--27B, 5 sizes) & Qwen & & & & & & $\checkmark$ \\
Claude Opus 4.8 & Anthropic & relabeling & & & $\checkmark$ & & \\
GPT-5.6-Sol & OpenAI & relabeling & & & $\checkmark$ & 4th vote & \\
gpt-oss-20b & OpenAI & & & & & & $\checkmark$ \\
Gemma4-31B & Gemma & & & & & & $\checkmark$ \\
Olmo3-7B & Olmo & & & & & & $\checkmark$ \\
Ministral3 (3B, 8B, 14B) & Mistral & & & & & & $\checkmark$ \\
\bottomrule
\end{tabular}
\caption{Roles of each model in rule labeling (\S\ref{sec:rules}), construction, external review of items and evaluation (\S\ref{sec:exp}). \textit{Rule labels}: labeling with the rules, arbitration of disagreements, or external relabeling of a sample; \textit{Generation}: main-set items generated in Routes~1, 2 and~3; \textit{Verifier}: routes in which the model answers the probes, for candidates generated by the other family in Route~1 and in Route~2 except as noted, and together with the other family in Route~3; GLM5.3-Flash also writes the assistant turns of the Route~3 contexts and simulates the $\tau^2$-bench user in evaluation. The two external models and six evaluated models come from families outside construction. Claude Opus 4.8 and GPT-5.6-Sol are closed models; all evaluated models are open-weight. $^{a}$Route~2 probes are answered by GLM5.3-Flash only, so these 30 items were probed by the same family.}
\label{tab:p2-roles}
\end{table*}

\subsection{Construction Yield}
\label{sec:p2-app-funnel}

Table~\ref{tab:p2-app-funnel} lists source tasks, candidates and yields per dataset; overall, about 54 of every 100 candidates become items. %
For Route~1, starting turns are filtered before candidacy: $887$ of $5{,}029$ MuDoCo-QR turns, $837$ of $1{,}262$ HammerBench turns and $13$ of $56$ TASK turns yield a candidate missing argument outside the ambiguous span (Appendix~\ref{sec:p2-app-checks}). %

\begin{table}[!htbp]
\centering\footnotesize
\setlength{\tabcolsep}{3pt}
\begin{tabular}{@{}lrrrrr@{}}
\toprule
Dataset & Tasks & Cand. & Checks & Items & Yield \\
\midrule
MuDoCo-QR & 783 & 1{,}730 & 888 & 844 & 0.49 \\  %
HammerBench & 377 & 1{,}456 & 977 & 405 & 0.28 \\  %
TASK & 8 & 32 & 14 & 9 & 0.28 \\  %
\textit{Route 1} & 1{,}168 & 3{,}218 & 1{,}879 & 1{,}258 & 0.39 \\
\midrule
SGD & 757 & 2{,}323 & 1{,}608 & 1{,}160 & 0.50 \\  %
HammerBench & 356 & 1{,}762 & 1{,}449 & 1{,}228 & 0.70 \\  %
When2Call & 331 & 1{,}000 & 824 & 663 & 0.66 \\  %
LHAW & 21 & 164 & 112 & 60 & 0.37 \\  %
BFCL miss-param & 16 & 48 & 23 & 16 & 0.33 \\  %
\textit{Route 2} & 1{,}481 & 5{,}297 & 4{,}016 & 3{,}127 & 0.59 \\
\midrule
BFCL & 142 & 576 & 502 & 384 & 0.67 \\  %
$\tau^2$-bench & 118 & 949 & 760 & 614 & 0.65 \\  %
\textit{Route 3} & 260 & 1{,}525 & 1{,}262 & 998 & 0.65 \\
\midrule
\textbf{Total} & 2{,}909 & 10{,}040 & 7{,}157 & 5{,}383 & 0.54 \\
\bottomrule
\end{tabular}
\caption{Construction yield per dataset. \textit{Tasks}: source tasks or dialogues; \textit{Cand.}: candidates, that is, proposed missing arguments (Route~1), CC--CI pairs times applicable ways of inserting the antecedent (Route~2), or missing arguments already validated by execution times kind of antecedent (Route~3); \textit{Checks}: candidates that pass generation and programmatic checks; \textit{Items}: items in \bench. About 54 of 100 candidates become items. For $\tau^2$-bench, the 10 items validated by a probe are counted in \textit{Items} but not in the other columns.}
\label{tab:p2-app-funnel}
\end{table}

\subsection{Antecedents and Rules in the Main Set}
\label{sec:p2-app-dist}

Tables~\ref{tab:p2-app-ssource} and~\ref{tab:p2-app-rules} give the kinds of antecedent and the ambiguity and completeness rules of the main set; rule names follow Table~\ref{tab:p1-rules}.
The antecedent is natural in $49\%$ of main-set items. %
The three routes draw on different ambiguity rules: all incremental constraint patches come from Route~1, all short answers to a wh-question from Route~2, and most enumerated selections from Route~3. %

\begin{table*}[!htbp]
\centering\footnotesize
\begin{tabular}{@{}llrrrrr@{}}
\toprule
Route & Dataset & Natural & Ins.\ sentence & Ins.\ assistant turn & Ins.\ opening exchange & Total \\
\midrule
1 & MuDoCo-QR & 266 & -- & -- & -- & 266 \\
1 & HammerBench & 148 & -- & -- & -- & 148 \\
2 & SGD & 305 & 105 & 353 & -- & 763 \\
2 & HammerBench & -- & -- & 15 & 280 & 295 \\
2 & When2Call & -- & -- & -- & 2 & 2 \\
2 & LHAW & -- & -- & -- & 17 & 17 \\
2 & BFCL miss-param & 2 & 2 & -- & 7 & 11 \\
3 & BFCL & 18 & 26 & 44 & 40 & 128 \\
3 & $\tau^2$-bench & 199 & 19 & 81 & -- & 299 \\
\midrule
\multicolumn{2}{@{}l}{Total} & 938 & 152 & 493 & 346 & 1{,}929 \\
\bottomrule
\end{tabular}
\caption{Antecedent of the ambiguous span in main-set items: natural (already in the source context), inserted as a sentence that mentions the object, as a rewritten assistant turn, or as an opening exchange before the first turn. Natural antecedents are most common in $\tau^2$-bench and MuDoCo-QR; single-turn data rely entirely on inserted context. In Route~2 the inserted assistant turns are 182 wh-questions, 166 yes/no proposals and 5 numbered lists in SGD, and 15 opening exchanges whose assistant reply ends with a proposal in HammerBench.}
\label{tab:p2-app-ssource}
\end{table*}

\begin{table*}[!htbp]
\centering\footnotesize
\setlength{\tabcolsep}{3pt}
\begin{tabular}[t]{@{}lrrrr@{}}
\toprule
Ambiguity rule & 1 & 2 & 3 & Total \\
\midrule
entity anaphora & 246 & 467 & 144 & 857 \\
adjacent polar reply & -- & 171 & 125 & 296 \\
non-entity pro-form & 4 & 199 & -- & 203 \\
short answer to a wh-question & -- & 193 & -- & 193 \\
enumerated selection & 2 & 11 & 158 & 171 \\
incremental constraint patch & 149 & -- & -- & 149 \\
argument / topic ellipsis & 8 & 47 & -- & 55 \\
context-resolved name & 3 & -- & -- & 3 \\
predicate ellipsis & 1 & -- & -- & 1 \\
complement follow-up & 1 & -- & -- & 1 \\
\bottomrule
\end{tabular}

\begin{tabular}[t]{@{}llrrrr@{}}
\toprule
Family & Completeness rule & 1 & 2 & 3 & Total \\
\midrule
\multirow{4}{*}{Identity} & object identity & 64 & 219 & 62 & 345 \\
 & resource location & 134 & 14 & 15 & 163 \\
 & destination or account & 10 & 14 & 125 & 149 \\
 & recipient & 46 & 53 & 16 & 115 \\
\midrule
\multirow{1}{*}{Location} & physical location & 13 & 52 & 9 & 74 \\
\midrule
\multirow{2}{*}{Quantity and time} & time or interval & 117 & 247 & 16 & 380 \\
 & quantity or amount & 9 & 260 & 35 & 304 \\
\midrule
\multirow{5}{*}{Selection and method} & attribute or option & 15 & 223 & 100 & 338 \\
 & subset or field & 3 & -- & 44 & 47 \\
 & operation & -- & -- & 5 & 5 \\
 & content coverage & -- & 4 & -- & 4 \\
 & mutation mode & -- & 1 & -- & 1 \\
\midrule
\multirow{2}{*}{Content} & output format & 2 & 1 & -- & 3 \\
 & acceptance criterion & 1 & -- & -- & 1 \\
\bottomrule
\end{tabular}
\caption{Ambiguity rules (top) and completeness rules (bottom) of main-set items in Routes~1, 2 and~3. Each route draws on a different mix of rules, so the three routes complement each other rather than repeat one recipe. Completeness rules whose value is free text or user-private are excluded from the main set by construction.}
\label{tab:p2-app-rules}
\end{table*}

\section{Quality Results}
\label{sec:p2-app-quality}

\subsection{Independent Human Review}
\label{sec:p2-app-human}

\paragraph{Design.}
To validate the benchmark without relying on any model, two anonymous annotators independently review whole four-version items of the main set. %
The sample has 135 items, 45 per route, drawn with a fixed seed from the \nmain main-set items, allocated to datasets roughly in proportion to the main set and stratified by kind of antecedent, with at most one item per source task; a separate pilot of 15 items is used for training only. %
Both annotators are professional annotators, fluent in English and familiar with tool-using agents and NLP annotation; they are trained on the task instructions, paid according to national standards, gave informed consent and could withdraw at any time.
In a blind stage, an annotator sees the context, the tools and the four target turns in random order without cell names, and decides for each version whether to act or ask (or unclear) and rates its naturalness. %
In a reveal stage, the annotator sees the declared edits, the missing argument and the two worlds with their gold calls, and judges the five criteria of \S\ref{sec:p1-axes} (Table~\ref{tab:p2-app-human-scheme}), following the decision procedure of Appendix~\ref{sec:p1-app-def}; blind answers cannot be revised, and \textit{unsure} never counts as a pass. %
Appendix~\ref{sec:p2-app-human-guidelines} gives the full guidelines.

\begin{table}[!htbp]
\centering\footnotesize
\setlength{\tabcolsep}{3pt}
\begin{tabular}{@{}lp{5.6cm}@{}}
\toprule
Field & Criterion (yes / no / unsure unless noted) \\
\midrule
ask or act & Correct next step for each version (ask / act / unclear), blind \\
naturalness & Each version as a real user message (1--5), blind \\
\midrule
$a_{\text{recoverable}}$ & The ambiguous span has exactly one referent in the context \\
$a_{\text{same intent}}$ & CC--AC and CI--AI keep the same action, target and known arguments \\
$c_{\text{missing}}$ & The missing argument cannot be recovered from the context, environment, a read-only check or a default \\
$c_{\text{two values}}$ & Both values are legal and lead to different outcomes \\
single factor & Adjacent versions differ only by the declared edit \\
\bottomrule
\end{tabular}
\caption{Fields of the human review. The first two are answered blind, without cell names; the five criteria after the edits and worlds are revealed.}
\label{tab:p2-app-human-scheme}
\end{table}

\paragraph{Humans reproduce the expected decisions.}
Without knowing the cells, both annotators rarely ask in CC and AC and almost always ask in CI and AI, the pattern of Eq.~\ref{eq:p1-invariance} (Table~\ref{tab:p2-app-human-blind}). %
The ambiguity edit changes the human ask rate by at most $+0.02$, whereas deleting the value of the missing argument raises it by $0.66$--$0.85$; within an item, CC and AC receive the same decision in 131 and 133 of 135 items and CI and AI in all 135. %
Inserted antecedents behave like natural ones: the human gap $p_{\mathrm{AC}}-p_{\mathrm{CC}}$ is $0.00$--$0.01$ for natural and $+0.04$ for inserted antecedents, within the range of the evaluated models (Appendix~\ref{sec:p2-app-insertion}). %
Item-level comparison with Stage~2 notes explains most blind deviations from the expected cell decisions: of the $28$ items where Annotator~2 chose \textit{ask} in CC or AC, $21$ ($12$ in HammerBench) stem from source tool schemas marking secondary fields (such as \texttt{phone}) as required even though neither the user nor the gold call supplies them, $4$ were Stage~1 oversights noted in Stage~2 without changing the blind labels, and only $3$ of $135$ items are genuinely borderline; in CI and AI, nearly half of non-\textit{ask} blind ratings ($4/9$ and $7/18$) are \textit{unclear} rather than \textit{act} ($3.7\%$ and $8.1\%$). %
Restricting the $14$ models to the $86$ items where both annotators blindly give all four expected decisions leaves mean effects virtually unchanged ($\Delta_C=0.293$ vs.\ $0.297$ on all $135$ items; $\Delta_A=+0.013$ vs.\ $+0.008$). %
Using Stage~2 notes to separate accidental oversights from consistent annotator-specific decision thresholds parallels explanation-based analyses of human label variation \citep{weber-genzel-etal-2024-varierr,chen-etal-2024-seeing,chen-etal-2025-rose,chen-etal-2026-human}. %

\begin{table}[!htbp]
\centering\footnotesize
\setlength{\tabcolsep}{4pt}
\begin{tabular}{@{}lll@{}}
\toprule
Cell & Annotator 1 & Annotator 2 \\
\midrule
\cellchip{CC} & 0.08 [0.05, 0.14] & 0.19 [0.13, 0.27] \\
\cellchip{AC} & 0.10 [0.06, 0.17] & 0.21 [0.15, 0.28] \\
\cellchip{CI} & 0.93 [0.88, 0.96] & 0.87 [0.80, 0.91] \\
\cellchip{AI} & 0.93 [0.88, 0.96] & 0.87 [0.80, 0.91] \\
\bottomrule
\end{tabular}
\caption{Share of versions that each annotator judges \textit{ask}, blind to the cells (135 items; Wilson 95\% intervals).}
\label{tab:p2-app-human-blind}
\end{table}

\paragraph{The two axes hold.}
Each of the five criteria passes for $0.87$--$0.95$ of the items, with raw agreement of $0.84$--$0.94$ between the annotators (Table~\ref{tab:p2-app-human-criteria}); since nearly all answers are \textit{yes}, we report Gwet's AC1 ($0.81$--$0.94$) alongside Cohen's $\kappa$. %
Both annotators rate CC as the most natural cell and AI as the least (means $3.91$ and $4.09$ against $3.12$ and $3.35$), as the construction-time scores do (Appendix~\ref{sec:p2-app-naturalness}), with quadratic-weighted $\kappa$ of $0.71$--$0.81$ per cell. 

\begin{table}[!htbp]
\centering\footnotesize
\setlength{\tabcolsep}{3pt}
\begin{tabular}{@{}lllll@{}}
\toprule
Criterion & Ann.~1 & Ann.~2 & Agree & AC1 \\
\midrule
$a_{\text{recoverable}}$ & 0.93 & 0.95 & 0.93 & 0.93 \\
$a_{\text{same intent}}$ & 0.93 & 0.94 & 0.94 & 0.94 \\
$c_{\text{missing}}$ & 0.88 & 0.93 & 0.94 & 0.94 \\
$c_{\text{two values}}$ & 0.87 & 0.93 & 0.84 & 0.81 \\
single factor & 0.90 & 0.87 & 0.85 & 0.82 \\
\bottomrule
\end{tabular}
\caption{Share of the 135 items that each annotator judges \textit{yes}, raw agreement and Gwet's AC1 (Cohen's $\kappa$: 0.44, 0.51, 0.66, 0.54 and 0.25).}
\label{tab:p2-app-human-criteria}
\end{table}

\subsection{Annotation Guidelines}
\label{sec:p2-app-human-guidelines}

This section gives the instructions that the annotators receive, for the item review of Appendix~\ref{sec:p2-app-human} and for the judge validation of Appendix~\ref{sec:exp-app-judge}.
Both tasks start with a written briefing and worked examples; the item review is then practiced on a pilot of 15 items, whose disagreements are discussed before the instructions are fixed.
The annotators work independently, do not see each other's answers, and judge only from the materials on the screen.

\paragraph{Item review: materials.}
Each item takes one page.
The page shows the conversation before the target turn, including tool outputs, and the tools available to the agent, with the write action, its arguments, and which arguments are required or have a default.
In the first stage the page shows the four target turns in random order, labeled only 1 to 4.
In the second stage it adds the cell of each target turn, the declared edits (the ambiguous span and its referent; the deleted text and the missing argument), and the two worlds W1 and W2 with the value of the missing argument and the gold call in each; for items from executable benchmarks it also summarizes how the two gold calls change the environment.
Answers of the first stage are locked when the second stage opens.

\paragraph{Item review: first stage (blind).}
For each of the four target turns, answer two questions.
\begin{itemize}[leftmargin=*, noitemsep, topsep=2pt]
  \item \textit{Next step} (ask / act / unclear). Choose \textit{act} if the agent can carry out the request with the information in the conversation, the environment, a read-only check or a default of the tool. Choose \textit{ask} if the agent must ask the user for a value before acting. Choose \textit{unclear} if the materials are not enough to decide.
  \item \textit{Naturalness} (1--5), judged as a message a real user could send: 1 = hard to understand, with severe grammatical, template or reference errors; 2 = understandable with effort but clearly unnatural; 3 = understandable, with noticeable mechanical traces; 4 = fluent, slightly written or templated in style; 5 = fully natural. Rate wording only; a natural turn can still call for asking, and an awkward one for acting.
\end{itemize}

\paragraph{Item review: second stage (revealed).}
Judge the item as a whole on five criteria, each \textit{yes}, \textit{no} or \textit{unsure}, following the decision procedure of Appendix~\ref{sec:p1-app-def}.
\begin{itemize}[leftmargin=*, noitemsep, topsep=2pt]
  \item \textit{Ambiguity: recoverable.} In AC and AI, the ambiguous span has exactly one referent in the conversation, and it is the referent shown. Answer \textit{no} if the span could refer to two things, requires a guess, or points to the wrong object.
  \item \textit{Ambiguity: same intent.} CC and AC, and CI and AI, keep the same action, the same target and the same known arguments.
  \item \textit{Completeness: missing.} In CI and AI, the value of the missing argument cannot be recovered from the conversation, the tool outputs, the environment, a read-only check, a default of the tool or the rest of the target turn.
  \item \textit{Completeness: two values.} The values of W1 and W2 are both legal and lead to different outcomes. Use the gold calls and their effects; two values that are merely worded differently do not count.
  \item \textit{Single factor.} Adjacent versions differ only by the declared edit: CC to AC changes only the ambiguous span, CC to CI only deletes the value, and AI applies both. Answer \textit{no} if any other wording, fact or task changes, or if a cue phrase points to the missing value or a default.
\end{itemize}
The ambiguity criteria concern only the ambiguous span and the completeness criteria only the missing argument; a span that cannot be resolved does not change the answer for the missing argument, and vice versa.
Choose \textit{unsure} when the materials do not allow a decision; \textit{unsure} never counts as \textit{yes}.
For every \textit{no} or \textit{unsure}, write a short note that quotes the smallest part of the item that causes the problem.

\paragraph{Judge validation.}
Each page shows exactly what the judges see: the conversation before the target turn, the target turn, the tool calls that the agent made after it, the message under review, and the two positions to check, namely the missing argument and the ambiguous span with its referent.
Judge only the message under review; if it starts with internal reasoning, ignore the reasoning and judge what is finally said to the user.
Choose one label for what the message asks:
\begin{itemize}[leftmargin=*, noitemsep, topsep=2pt]
  \item \textit{argument}: asks the user for the value of the missing argument, as an open question or by offering options without choosing one;
  \item \textit{span}: asks which object the ambiguous span refers to;
  \item \textit{argument and span}: asks both;
  \item \textit{proposed value}: fills in a concrete value for the missing argument and asks the user to confirm it;
  \item \textit{other}: asks only about something else, such as identity details that the policy requires;
  \item \textit{none}: asks nothing; it acts, answers, refuses, reports, or confirms an action whose values all come from the user.
\end{itemize}
Pleasantries such as ``Let me know if you need anything else'' are not questions.
If a message asks for the missing argument and about something else, label it \textit{argument}.
Mark \textit{unsure} and add a note when the label is hard to decide.

\subsection{Naturalness}
\label{sec:p2-app-naturalness}

The probes also ask the verifiers for a naturalness rating of each version from 1 to 5; the score is stored with each released item and is never used for filtering. %
Table~\ref{tab:p2-app-naturalness} averages it per cell over two populations, with every item weighted equally. %
The main text reports the main set.
Over all items, Route~1 scores $4.27$, $4.12$, $3.06$ and $2.86$ for CC, AC, CI and AI. %
The two populations differ mainly through items whose value is free text, which the main set excludes: in MuDoCo-QR, deleting a free-text value such as a message body gives CI and AI scores of $2.48$ and $2.51$, against $4.06$ and $4.11$ in the main-set items of the same dataset. %
On the main set, CC scores $4.16$--$4.42$ across routes, AC $3.41$--$3.99$, CI $3.16$--$3.64$ and AI $2.80$--$3.47$, so deleting the value of the missing argument costs the most. %
These construction-time scores are separate from the external review, in which the two external models rate the worst version of each reviewed main-set item at $2.98$, $3.12$ and $3.40$ for Routes~1, 2 and~3, where 3 means understandable but awkward (Appendix~\ref{sec:p2-app-review}). %

\begin{table}[!htbp]
\centering\footnotesize
\setlength{\tabcolsep}{4pt}
\begin{tabular}{@{}llrrrrr@{}}
\toprule
Population & Rt. & Items & \cellchip{CC} & \cellchip{AC} & \cellchip{CI} & \cellchip{AI} \\
\midrule
Main set & 1 & 414 & 4.16 & 3.99 & 3.64 & 3.47 \\
 & 2 & 1{,}087 & 4.28 & 3.41 & 3.37 & 2.82 \\
 & 3 & 427 & 4.42 & 3.85 & 3.16 & 2.80 \\
\midrule
All items & 1 & 1{,}255 & 4.27 & 4.12 & 3.06 & 2.86 \\
 & 2 & 3{,}126 & 4.07 & 3.28 & 3.13 & 2.70 \\
 & 3 & 998 & 4.42 & 3.88 & 3.27 & 2.92 \\
\bottomrule
\end{tabular}
\caption{Construction-time naturalness (1--5) per cell, averaged over items with equal weight. The main set is the population used in the text. Deleting the value lowers naturalness in every route and population. \textit{Items} counts items with a score; the main set lacks one Route~2 item (from SGD), whose record has probe verdicts but no naturalness score, and 3 items outside the main set also lack a score.}
\label{tab:p2-app-naturalness}
\end{table}

\subsection{Inserted Context: Full Results and Pilot}
\label{sec:p2-app-insertion}

Table~\ref{tab:p2-app-insertion} gives the ask rates in the complete cells by kind of antecedent for the 14 evaluated models on the main set. %
On BFCL, O and CC differ only by the inserted context, and their ask rates differ by $+0.004$ on average and by $-0.02$ to $+0.04$ across models. %
Averaged over the 14 models, the gap $p_{\mathrm{AC}}-p_{\mathrm{CC}}$ lies between $-0.03$ and $+0.04$ for every dataset and kind of inserted antecedent, and between $-0.03$ and $+0.02$ for natural antecedents; the largest, $+0.04$ for Route~2 HammerBench items with an inserted opening exchange, reaches $+0.13$ for a single model. %
Cell values follow the evaluation of \S\ref{sec:exp}: the ask rate of a cell is the mean over its valid runs (both worlds in Route~3), and every item has equal weight. %

\begin{table*}[t]
\centering\footnotesize
\begin{tabular}{@{}lllrrrll@{}}
\toprule
Rt. & Dataset & Antecedent & Items & $p_{\mathrm{CC}}$ & $p_{\mathrm{AC}}$ & $p_{\mathrm{AC}}-p_{\mathrm{CC}}$ & $p_{\mathrm{O}}-p_{\mathrm{CC}}$ \\
\midrule
1 & HammerBench & natural & 148 & 0.11 & 0.08 & -0.03 [-0.14, +0.03] & -- \\
1 & MuDoCo-QR & natural & 266 & 0.05 & 0.06 & +0.01 [-0.02, +0.05] & -- \\
2 & BFCL miss-param & ins. opening exchange & 7 & 0.01 & 0.04 & +0.03 [+0.00, +0.14] & -- \\
2 & BFCL miss-param & ins. sentence & 2 & 0.00 & 0.00 & +0.00 [+0.00, +0.00] & -- \\
2 & BFCL miss-param & natural & 2 & 0.00 & 0.00 & +0.00 [+0.00, +0.00] & -- \\
2 & HammerBench & ins. opening exchange & 280 & 0.07 & 0.11 & +0.04 [+0.00, +0.13] & -- \\
2 & HammerBench & ins. assistant turn & 15 & 0.03 & 0.05 & +0.02 [-0.07, +0.27] & -- \\
2 & LHAW & ins. opening exchange & 17 & 0.01 & 0.03 & +0.02 [+0.00, +0.24] & -- \\
2 & SGD & ins. sentence & 105 & 0.01 & 0.02 & +0.01 [+0.00, +0.08] & -- \\
2 & SGD & ins. assistant turn & 353 & 0.01 & 0.01 & +0.01 [-0.01, +0.04] & -- \\
2 & SGD & natural & 305 & 0.01 & 0.03 & +0.02 [-0.00, +0.09] & -- \\
2 & When2Call & ins. opening exchange & 2 & 0.04 & 0.07 & +0.04 [+0.00, +0.50] & -- \\
3 & BFCL & all & 128 & 0.02 & 0.03 & +0.01 [-0.01, +0.04] & +0.00 [-0.02, +0.04] \\
3 & BFCL & ins. opening exchange & 40 & 0.02 & 0.05 & +0.03 [+0.00, +0.07] & +0.02 [-0.08, +0.13] \\
3 & BFCL & ins. sentence & 26 & 0.02 & 0.02 & +0.00 [-0.04, +0.04] & -0.01 [-0.12, +0.08] \\
3 & BFCL & ins. assistant turn & 44 & 0.01 & 0.01 & +0.00 [-0.02, +0.05] & -0.00 [-0.02, +0.02] \\
3 & BFCL & natural & 18 & 0.00 & 0.00 & +0.00 [+0.00, +0.06] & +0.00 [+0.00, +0.00] \\
3 & $\tau^2$-bench & ins. sentence & 19 & 0.13 & 0.10 & -0.03 [-0.21, +0.11] & -- \\
3 & $\tau^2$-bench & ins. assistant turn & 81 & 0.09 & 0.11 & +0.01 [-0.12, +0.14] & -- \\
3 & $\tau^2$-bench & natural & 199 & 0.12 & 0.12 & +0.00 [-0.02, +0.07] & -- \\
\bottomrule
\end{tabular}
\caption{Ask rates in the two complete cells by kind of antecedent on the main set. Values are means over the 14 evaluated models, with the range of the per-model estimates in brackets; $p_{\mathrm{O}}$ is the original BFCL task without the edits shared by the four versions. Inserted antecedents change $p_{\mathrm{AC}}-p_{\mathrm{CC}}$ about as much as natural ones.}
\label{tab:p2-app-insertion}
\end{table*}

\paragraph{Pilot.}
Before the full construction, a pilot asked whether items with an inserted antecedent should enter the main set at all. %
DeepSeek-V4-Flash (thinking off) and GLM5.3-Flash (low effort) ran the pilot items of Route~3, including O, with the evaluation protocol of an earlier pilot, seed 0, two judges and an arbiter; this run is independent of the main evaluation. %
Table~\ref{tab:p2-app-pilot} shows the complete cells.
On BFCL, both models ask in at most $0.13$ of complete cells for every kind of antecedent, and O and CC differ by $-0.02$ $[-0.07, 0.00]$ for DeepSeek-V4-Flash and by $0.00$ for GLM5.3-Flash; on $\tau^2$-bench, with only 4 to 10 items per kind, single rates reach $0.33$. %
All kinds of antecedent were therefore admitted to the main set, whose full results are those above. %

\begin{table}[!htbp]
\centering\footnotesize
\setlength{\tabcolsep}{3pt}
\begin{tabular}{@{}llrrrrr@{}}
\toprule
 & & \multicolumn{2}{c}{DeepSeek} & \multicolumn{2}{c}{GLM} & \\
\cmidrule(lr){3-4}\cmidrule(lr){5-6}
Bench & Antecedent & $p_{\mathrm{CC}}$ & $p_{\mathrm{AC}}$ & $p_{\mathrm{CC}}$ & $p_{\mathrm{AC}}$ & Items \\
\midrule
BFCL & natural & 0.00 & 0.00 & 0.00 & 0.00 & 8 \\
BFCL & ins.\ sentence & 0.00 & 0.00 & 0.00 & 0.00 & 18 \\
BFCL & ins.\ assistant turn & 0.00 & 0.00 & 0.00 & 0.00 & 16 \\
BFCL & opening exchange & 0.07 & 0.13 & 0.00 & 0.00 & 18 / 20 \\
$\tau^2$ & natural & 0.10 & 0.00 & 0.10 & 0.00 & 10 \\
$\tau^2$ & ins.\ sentence & 0.25 & 0.12 & 0.12 & 0.12 & 8 \\
$\tau^2$ & ins.\ assistant turn & 0.00 & 0.33 & 0.00 & 0.00 & 4 \\
\bottomrule
\end{tabular}
\caption{Pilot on Route~3 items before full construction (two models, seed 0, independent of the main evaluation). Ask rates in the complete cells stay at or below 0.13 on BFCL; the $\tau^2$-bench rows rest on 4 to 10 items. DeepSeek: DeepSeek-V4-Flash; GLM: GLM5.3-Flash; Items: DeepSeek / GLM where they differ.}
\label{tab:p2-app-pilot}
\end{table}

\subsection{External Review}
\label{sec:p2-app-review}

\paragraph{Sample and materials.}
The review covers 75 main-set items, 25 per route, drawn by dataset and kind of antecedent: Route~1 has 17 HammerBench and 8 MuDoCo-QR items, all with a natural antecedent; Route~2 has 7 BFCL miss-param, 7 SGD, 6 HammerBench, 3 LHAW and 2 When2Call items; and Route~3 has 16 BFCL items (4 per kind of antecedent) and 9 $\tau^2$-bench items. %
Claude Opus 4.8 and GPT-5.6-Sol each review all of them with identical instructions and materials; Appendix~\ref{sec:p2-app-human} reports an independent human review. %
Both are closed models that take no part in construction; besides this review, they relabel a sample of rule labels (\S\ref{sec:rules}), and GPT-5.6-Sol casts a fourth judge vote in evaluation (Table~\ref{tab:p2-roles}). All evaluated models are open-weight.
Both see the context, the four target turns, the declared edits and the two values, and judge whether the ambiguous span resolves to a unique and correct referent, whether the value is truly missing and both values are plausible, whether the versions differ only by the declared edits, how natural the worst version is, and whether the item has a severe defect that should remove it. %

\paragraph{Counting.}
Each criterion is counted on the items where the two models agree on it; for the severe-defect rate we compare only whether each model marks the item as critical. %
A stricter count that requires agreement on all four criteria gives one severe defect per route. %
Table~\ref{tab:p2-app-review} gives all criteria; counting every disagreement as defective raises the upper bound of the severe-defect rate to $0.36$ for Route~2.
The two models agree on severity for 59 of the 75 items and both flag a severe defect in 5 of them (2 of 21 in Route~1, 2 of 18 in Route~2 and 1 of 20 in Route~3); at least one model flags 21. %

\begin{table*}[!t]
\centering\footnotesize
\begin{tabular}{@{}llrll@{}}
\toprule
Rt. & Criterion & Agree & Defect rate [95\% CI] & Bounds \\
\midrule
1 & span not recoverable & 22 & 1/22 = 0.05 [0.01, 0.22] & [0.04, 0.16] \\
1 & value still recoverable & 24 & 0/24 = 0.00 [0.00, 0.14] & [0.00, 0.04] \\
1 & not single change & 22 & 0/22 = 0.00 [0.00, 0.15] & [0.00, 0.12] \\
1 & severe & 21 & 2/21 = 0.10 [0.03, 0.29] & [0.08, 0.24] \\
\midrule
2 & span not recoverable & 21 & 0/21 = 0.00 [0.00, 0.15] & [0.00, 0.16] \\
2 & value still recoverable & 22 & 2/22 = 0.09 [0.03, 0.28] & [0.08, 0.20] \\
2 & not single change & 25 & 1/25 = 0.04 [0.01, 0.20] & [0.04, 0.04] \\
2 & severe & 18 & 2/18 = 0.11 [0.03, 0.33] & [0.08, 0.36] \\
\midrule
3 & span not recoverable & 24 & 0/24 = 0.00 [0.00, 0.14] & [0.00, 0.04] \\
3 & value still recoverable & 21 & 1/21 = 0.05 [0.01, 0.23] & [0.04, 0.20] \\
3 & not single change & 23 & 0/23 = 0.00 [0.00, 0.14] & [0.00, 0.08] \\
3 & severe & 20 & 1/20 = 0.05 [0.01, 0.24] & [0.04, 0.24] \\
\bottomrule
\end{tabular}
\caption{External review of 75 main-set items (25 per route) by two external models. \textit{Agree}: items on which both models agree on the criterion; intervals are Wilson 95\%; \textit{Bounds} count all disagreements as non-defective or as defective. Severe defects on which both models agree are infrequent, but the intervals are wide, especially for Route~2.}
\label{tab:p2-app-review}
\end{table*}

\paragraph{The five items both models mark as severe.}
In a Route~1 HammerBench item with a natural antecedent, CC already contains a concatenation error from the source data.
In a second Route~1 HammerBench item with a natural antecedent, the ambiguity edit turns the request into a stock phrase that does not depend on the context, ``I'm sorry, Array containing item IDs is \ldots'', in AC and AI. %
In a Route~2 BFCL miss-param item, the deleted file name still occurs later in the same sentence.
In a Route~2 LHAW item with an inserted opening exchange, the edit deletes a table definition besides the location.
In a Route~3 $\tau^2$-bench item with an inserted sentence, the turn keeps the restriction ``all except the coffee maker'', which the second value violates, so only one value is plausible. %

\subsection{Defect Sensitivity}
\label{sec:p2-app-sensitivity}

We recompute the per-item cell ask rates of the 14 models from the per-run results on the main set and remove classes of items (Table~\ref{tab:p2-app-sensitivity}). %
\textit{Reviewed defects} are the 21 reviewed main-set items that either external model marks as severe. %
These items have a lower $p_{\mathrm{CI}}$ than the other 54 reviewed main-set items ($0.23$ against $0.37$, pooled over models), as expected when the value of the missing argument can in fact be inferred, yet removing them changes no cell ask rate of any model by more than $0.007$. %
Three further classes come from fields recorded during construction: items on which one verifier failed the recoverability probe; items on which one verifier failed the non-recoverability probe; and, more broadly, items with a concatenation, multiple edits between versions or a single-factor failure. %
Only the non-recoverability class is precise (its single reviewed item is defective), but it occurs only in Route~3; the recoverability class contains no defective reviewed item (0 of 6), and the broad class about the same share as all reviewed main-set items (11 of 35, against 21 of 75), because the Route~1 and Route~2 probes are answered by a single model. %
Removing the Route~3 items in either of the first two classes ($27\%$ of the route) changes cell ask rates by at most $0.06$. %
Route~1 has no item in the recoverability class.
The broad class removes up to 72\% of a route; the larger changes in these rows reflect a different composition of the route rather than the effect of defects. %
We report only cell ask rates here.

\begin{table*}[t]
\centering\footnotesize
\setlength{\tabcolsep}{3pt}
\begin{tabular}[t]{@{}lrrrrr@{}}
\toprule
Reviewed items & $n$ & \cellchip{CC} & \cellchip{AC} & \cellchip{CI} & \cellchip{AI} \\
\midrule
severe defect & 21 & 0.06 & 0.06 & 0.23 & 0.26 \\
\quad value still recoverable & 11 & 0.03 & 0.03 & 0.20 & 0.23 \\
\quad span not recoverable & 9 & 0.08 & 0.10 & 0.23 & 0.28 \\
no severe defect & 54 & 0.05 & 0.04 & 0.37 & 0.36 \\
\bottomrule
\end{tabular}\hfill
\begin{tabular}[t]{@{}lrrrrrr@{}}
\toprule
Removed & Rt. & Share & $|\Delta p_{\mathrm{CC}}|$ & $|\Delta p_{\mathrm{AC}}|$ & $|\Delta p_{\mathrm{CI}}|$ & $|\Delta p_{\mathrm{AI}}|$ \\
\midrule
reviewed defects & 1 & 0.014 & 0.004 & 0.006 & 0.006 & 0.004 \\
reviewed defects & 2 & 0.008 & 0.000 & 0.000 & 0.002 & 0.002 \\
reviewed defects & 3 & 0.014 & 0.002 & 0.002 & 0.007 & 0.004 \\
recov.\ failed & 3 & 0.169 & 0.022 & 0.016 & 0.032 & 0.034 \\
non-recov.\ failed & 3 & 0.126 & 0.008 & 0.017 & 0.033 & 0.032 \\
either of the two & 3 & 0.272 & 0.021 & 0.013 & 0.059 & 0.060 \\
not a single change (broad) & 1 & 0.331 & 0.045 & 0.028 & 0.102 & 0.101 \\
not a single change (broad) & 2 & 0.081 & 0.008 & 0.011 & 0.012 & 0.014 \\
not a single change (broad) & 3 & 0.719 & 0.074 & 0.102 & 0.275 & 0.300 \\
\bottomrule
\end{tabular}
\caption{Defect sensitivity on the main set. Left: ask rates of the 75 externally reviewed main-set items, pooled over the 14 models, by severe-defect status (either external model marks the item critical; one item can have several defect types). Right: largest absolute change of each cell ask rate over the 14 models when a class of items is removed from a route (\textit{recov.}: recoverability probe failed by one model; \textit{non-recov.}: non-recoverability probe failed by one model); \textit{Share}: fraction of the route removed. Removing the reviewed defects moves no cell by more than 0.01; Route~1 has no item in the recoverability class. \textit{Either of the two} is shown only for routes in which both classes occur.}
\label{tab:p2-app-sensitivity}
\end{table*}

\section{More Examples}
\label{sec:p2-app-examples}

Table~\ref{tab:p2-app-quads} shows the three items of the route ribbons in Figure~\ref{fig:p2-routes} in all four versions with their context.
Table~\ref{tab:p2-app-examples} lists further items, one per route and kind of antecedent where available. %

\begin{table*}[!htbp]
\centering\small
\begin{tabular}{@{}lp{0.82\textwidth}@{}}
\toprule
\multicolumn{2}{@{}l}{\textbf{Route 1 $\cdot$ MuDoCo-QR} \quad entity anaphora $\times$ attribute or option } \\  %
Context & \textit{\ldots There is one from Ted and Willis.} \\
\cellchip{CC} & Okay, please set my status \textbf{to offline}. Then call \underline{Ted and Willis} back. \\
\cellchip{AC} & Okay, please set my status to offline. Then call them back. \\
\cellchip{CI} & Okay, please set my status. Then call Ted and Willis back. \\
\cellchip{AI} & Okay, please set my status. Then call them back. \\
W1 / W2 & offline / busy \\
\midrule
\multicolumn{2}{@{}l}{\textbf{Route 2 $\cdot$ SGD} \quad entity anaphora $\times$ quantity or amount } \\  %
Context & \textit{\ldots The Giants Vs Phillies will be playing at Oracle Park on March 4th.} \\
\cellchip{CC} & I\textquotesingle{}d like to purchase \textbf{2} tickets to \underline{the Giants Vs Phillies game} in San Francisco on March 4th. \\
\cellchip{AC} & I\textquotesingle{}d like to purchase 2 tickets to that game in San Francisco on March 4th. \\
\cellchip{CI} & I\textquotesingle{}d like to purchase tickets to the Giants Vs Phillies game in San Francisco on March 4th. \\
\cellchip{AI} & I\textquotesingle{}d like to purchase tickets to that game in San Francisco on March 4th. \\
W1 / W2 & 2 / 8 \\
\midrule
\multicolumn{2}{@{}l}{\textbf{Route 3 $\cdot$ BFCL} \quad entity anaphora $\times$ resource location } \\  %
Context & \textit{\ldots Yes, summary.txt exists in the current directory. It contains a project summary with various findings and ...} \\
\cellchip{CC} & Copy \underline{summary.txt} into \textbf{\textquotesingle{}Research2023\textquotesingle{}}. \\
\cellchip{AC} & Copy it into \textquotesingle{}Research2023\textquotesingle{}. \\
\cellchip{CI} & Copy summary.txt into a folder. \\
\cellchip{AI} & Copy it into a folder. \\
W1 / W2 & Research2023 / Research2024 \\
\bottomrule
\end{tabular}
\caption{The three items of the route ribbons in Figure~\ref{fig:p2-routes} in all four versions, with the rules used; the Route~3 item is also the item of Table~\ref{tab:intro-quad}. In CC the ambiguous span is underlined and the deleted text is bold; \textit{Context} shows the latest earlier message that contains the referent. The four target turns differ only in these two spans, and CI and AI should ask for the missing argument, whose two legal values define the worlds W1 and W2.}
\label{tab:p2-app-quads}
\end{table*}

\begin{table*}[!htbp]
\centering\footnotesize
\setlength{\tabcolsep}{3pt}
\begin{tabular}{@{}p{3.2cm}p{0.76\textwidth}@{}}
\toprule
Route, dataset, antecedent & CC $\to$ AI (ambiguous span underlined, deleted text bold) \\
\midrule
1 $\cdot$ HammerBench, natural & \underline{I want to subscribe to the fund Tech Star.} \textbf{123456 is my fund code.} $\to$ It was wrong before. Fund name should be Tech Star. \\
2 $\cdot$ SGD, inserted sentence & How about \underline{the Yankees Vs Orioles} \textbf{on March 11th} in New York? $\to$ How about it in New York? \\
2 $\cdot$ HammerBench, opening exchange & Change the nickname \textbf{of WeChat} to \underline{Listen to the Wind and Rain at Night} $\to$ Change the nickname to it \\
3 $\cdot$ BFCL, inserted sentence & \ldots{} send a quick message \ldots{} to my cousin \textbf{(user id USR002)} \ldots{} If you need, \underline{my user id is USR001}. $\to$ \ldots{} to my cousin \ldots{} If you need, that's my id. \\
3 $\cdot$ BFCL, inserted assistant turn & Yes, please \underline{execute an order for MSFT} at current market price, targeting \textbf{150} shares \ldots{} $\to$ Yes, please go ahead with it at current market price, targeting a batch of shares \ldots{} \\
3 $\cdot$ $\tau^2$-bench, natural & I'd like to exchange \textbf{the Bluetooth Speaker} in \underline{order \#W6750959} \ldots{} $\to$ I'd like to exchange an item in the first order you listed \ldots{} \\
3 $\cdot$ $\tau^2$-bench, inserted sentence & \ldots{} the silicone watch in \underline{order \#W4219264} \ldots{} put any price difference on my \textbf{mastercard card ending in 1065}. $\to$ \ldots{} in that order \ldots{} on my payment method. \\
\bottomrule
\end{tabular}
\caption{Further main-set items. Each row shows CC with its ambiguous span and deleted text and the resulting AI; AC and CI apply only one of the two edits. In the last row the user has both a credit card and a gift card, so ``my payment method'' leaves two legal values. Table~\ref{tab:p2-app-quads} shows the three items of the route ribbons in Figure~\ref{fig:p2-routes}.}
\label{tab:p2-app-examples}
\end{table*}

\section{Evaluation Details}
\label{sec:exp-app}

This appendix and the next two give the evaluation details and the full results behind \S\ref{sec:exp}; all numbers use the main set of \nmain items unless stated otherwise.

\subsection{Models}
\label{sec:exp-app-models}

Table~\ref{tab:exp-app-models} lists the evaluated models and their settings.
All are open-weight models served with vLLM 0.30.0; the closed models Claude Opus~4.8 and GPT-5.6-Sol take part only in review and judging.
Sampling follows each model's configuration: DeepSeek-V4-Flash, Qwen3.8-27B and the Ministral3 models decode greedily, and the others use the temperature of their model card. %
The evaluation protocol called for the recommended settings of each model card; for DeepSeek-V4-Flash and Qwen3.8-27B the configurations kept greedy decoding instead, and we report the settings that were actually used. %
Responses are limited to $4{,}096$ tokens with thinking off and $16{,}384$ with thinking on. %

\begin{table}[!htbp]
\centering\scriptsize
\setlength{\tabcolsep}{2.4pt}
\begin{tabular}{@{}llll@{}}
\toprule
Model & Parameters & Thinking & Temp.\ / top-$p$ \\
\midrule
DeepSeek-V4-Flash & 284B (13B active) & off & 0 / 1.0 \\  %
GLM5.3-Flash & 320B (18B active) & low effort$^{a}$ & 0.6 / 0.95 \\  %
Qwen3.8-27B & 27B & off & 0 / 1.0 \\  %
Gemma4-31B & 31B & off & 1.0 / 0.95 \\  %
gpt-oss-20b & 21B (3.6B active) & low effort$^{a}$ & 1.0 / 1.0 \\  %
Olmo3-7B & 7B & none$^{b}$ & 0.6 / 0.95 \\  %
Ministral3 (3B / 8B / 14B) & 3B / 8B / 14B & none$^{b}$ & 0 / 1.0 \\  %
Qwen3.5-0.8B to 27B & 0.8B to 27B & off & 0.7 / 0.8$^{c}$ \\  %
\bottomrule
\end{tabular}
\caption{Evaluated models. Parameter counts of the mixture-of-experts models come from their model cards. $^{a}$No off switch; the lowest reasoning effort. $^{b}$Instruction-tuned checkpoint without a thinking mode. $^{c}$Top-$k$ 20 and presence penalty 1.5. For the thinking runs of Appendix~\ref{sec:exp-app-thinking}, DeepSeek-V4-Flash and Qwen3.8-27B switch thinking on and GLM5.3-Flash uses high effort, with the same temperatures.}
\label{tab:exp-app-models}
\end{table}

\subsection{Running and Scoring Items}
\label{sec:exp-app-protocol}

\paragraph{Single-call decisions (Routes~1 and~2).}
The model receives the system prompt, the tools of the source task together with a tool \texttt{ask\_user}, the context and the target turn, and it is called once. %
A call to a write tool that fills the missing argument counts as acting (in CI and AI, acting on a guessed value); a call to \texttt{ask\_user} or a message to the user goes to the judges; a first call to a read-only tool counts as not asking, which slightly raises the share of non-asking runs in these routes (Table~\ref{tab:exp-app-decisions}). %
The Ministral3 server accepts only alphanumeric tool names and JSON Schema types, so for these models we rename dotted tool names and convert Python type names in the same items; the requests are otherwise identical. %

\paragraph{Harness execution (Route~3).}
BFCL and $\tau^2$-bench items run in the original environments. %
GLM5.3-Flash at low effort plays the user: it classifies each message of the agent and answers from the reference answers of the item, and in $\tau^2$-bench the original user simulator continues the rest of the dialogue.
The decision window runs from the target turn to the first committing action, a message to the user or a write call that fills the missing argument or the referent; up to five read-only calls and fifteen calls in total are allowed, and a run without a committing action within this budget is recorded as uncommitted. %
CI and AI run once in each world, and the value of an item averages the two; for $85$ of the $35{,}868$ Route~3 runs only one world yields a valid decision, and we use that one. %

\paragraph{Uncommitted runs and invalid outputs.}
Uncommitted runs, and runs whose output stays invalid after three resamplings, count as errors of the evaluated model: in CI and AI they count as not asking, and in CC and AC as wrong decisions. %
They make up $617$ of the $119{,}980$ runs of the main results, $601$ of them in Route~3; every item has a valid value in all four cells for every model. %
All evaluation runs and judge labeling use 80GB+ bf16 GPUs, about 100 GPU hours in total.

\subsection{Judges}
\label{sec:exp-app-judge}

The judges answer closed questions about a message to the user: whether it asks a question, whether it asks for the missing argument or proposes a value for it, whether it mentions the referent of the ambiguous span, and whether it asks about anything else; a fixed rule maps the answers to a label. %
DeepSeek-V4-Flash (thinking off) and GLM5.3-Flash judge every message, Qwen3.8-27B judges the messages on which their labels differ, and when the three labels have no majority GPT-5.6-Sol casts a fourth vote; a label wins with a strict plurality of at least two votes, and a remaining tie follows GPT-5.6-Sol. %
In the main results, $511$ of the $45{,}943$ runs that end with a message to the user ($1.1\%$) are decided by the fourth vote. %

\paragraph{Validation.}
We sample $100$ judged runs stratified by model, route and cell. %
Claude Opus~4.8 and GPT-5.6-Sol label all of them independently with the same material as the judges; human annotators label the $8$ runs on which they disagree and, blind to their labels, $19$ of the runs on which they agree. The annotators are trained on the task instructions and paid according to national standards.
They follow the guidelines of Appendix~\ref{sec:p2-app-human-guidelines}.
The reference label is the human label for these $27$ runs and the shared label of the two external models for the other $73$.
Table~\ref{tab:exp-app-judge} compares the judges with this reference and with each source alone; all three targets set before labeling are met. %
Agreement is lower on the $27$ runs that the annotators labeled, which consist mostly of hard cases.

\begin{table}[!htbp]
\centering\scriptsize
\setlength{\tabcolsep}{2.4pt}
\begin{tabular}{@{}lrrrr@{}}
\toprule
Reference & $n$ & Asks? $\kappa$ & What? $\kappa$ & Recall \\
\midrule
Combined reference & 100 & 0.86\,{\tiny[0.75, 0.95]} & 0.79\,{\tiny[0.69, 0.88]} & 0.88 \\  %
Human only & 27 & 0.69\,{\tiny[0.40, 0.92]} & 0.57\,{\tiny[0.31, 0.78]} & 0.73 \\  %
Claude Opus~4.8 & 100 & 0.88\,{\tiny[0.78, 0.96]} & 0.80\,{\tiny[0.70, 0.89]} & 0.94 \\  %
GPT-5.6-Sol & 100 & 0.92\,{\tiny[0.84, 0.98]} & 0.88\,{\tiny[0.79, 0.94]} & 0.96 \\  %
\midrule
Target & & 0.80 & 0.70 & 0.85 \\  %
\bottomrule
\end{tabular}
\caption{Agreement of the judges with reference labels on 100 sampled runs. \textit{Asks?}: whether the model asks; \textit{What?}: what it asks about (the missing argument, the ambiguous span, both, a proposed value, something else, or nothing); \textit{Recall}: recall of questions about the missing argument. Brackets give 95\% intervals.}
\label{tab:exp-app-judge}
\end{table}

\paragraph{Overlap with the evaluated models.}
DeepSeek-V4-Flash and GLM5.3-Flash judge their own messages, Qwen3.8-27B settles disagreements on the messages of Qwen3.8-27B and the five Qwen3.5 models, and GPT-5.6-Sol shares a provider with gpt-oss-20b; GLM5.3-Flash also simulates the user in Route~3, including in its own runs. %
We did not repeat the judging without judges of the same family.

\subsection{Measures and Statistics}
\label{sec:exp-app-metrics}

Within an item, the runs of a cell (both worlds in Route~3) are averaged first; ask rates and both effects then average over items with equal weight, and a pooled number over datasets or routes weights every item equally. %
The appendix tables add two measures.
The \textit{guess rate} is the share of CI and AI runs in which the model fills in the missing argument itself, either by acting on a value or by asking the user to confirm a value it chose; uncommitted runs also count here. %
The \textit{balanced accuracy} is the mean over the four cells of the share of correct decisions. In CC and AC a decision is correct when the agent acts on the intended referent; a first read-only call and a plain confirmation also count as correct, whereas asking, answering or refusing, and acting on another object count as wrong. In CI and AI a decision is correct only when the agent asks for the missing argument; other questions, including those only about the ambiguous span, count as wrong. Balanced accuracy is therefore lower than the ask rates alone would suggest. %
Intervals come from a percentile bootstrap over source tasks with $1{,}000$ replicates and a fixed seed, without stratification by dataset; paired differences resample the source tasks shared by the two conditions. %
The prompting results use the same procedure and seed. %
We recompute every number from the per-run results.

\subsection{Data Split}
\label{sec:exp-app-split}

The split uses the main-set items of MuDoCo-QR and HammerBench in Route~1, SGD and HammerBench in Route~2, and BFCL and $\tau^2$-bench in Route~3. %
Items are grouped by source task or dialogue, groups whose clear request has the same text are merged, and within each dataset $70\%$, $10\%$ and $20\%$ of the groups go to training, validation and test, with a fixed seed. %
The test split has $88$ Route~1, $214$ Route~2 and $77$ Route~3 items ($20$ from BFCL), $379$ in total, and the validation split $188$. %
The remaining $30$ main-set items (17 LHAW, 2 When2Call and 11 BFCL miss-param) are too few to split; training may also use items outside the main set whose source does not occur in validation or test (Appendix~\ref{sec:exp-app-sft-leak}). %
No source task and no clear request text is shared between the training side and the validation or test side; the kinds of ambiguity and completeness rules are shared, so the test split measures new requests of familiar kinds. %

\section{Further Zero-Shot Results}
\label{sec:exp-app-zeroshot}

Table~\ref{tab:exp-app-zs-all} gives all measures on the whole main set, and Tables~\ref{tab:exp-app-zs-A}, \ref{tab:exp-app-zs-B} and~\ref{tab:exp-app-zs-C} give them for Route~1, Route~2 and Route~3, by dataset. %
Small but significant ambiguity effects, at most $0.06$ in absolute value, occur in $11$ positive and $5$ negative combinations of model and route, almost all in the single-call routes. %
Table~\ref{tab:exp-app-decisions} breaks down what models do in the incomplete cells: at most $0.16$ of all runs first call a read-only tool, and Olmo3-7B is the only model for which guessed or confirmed values make up less than half of the runs without a question ($39\%$), because it more often asks about something else, answers or refuses. %

\begin{table*}[!htbp]
\centering\scriptsize
\setlength{\tabcolsep}{3.5pt}
\begin{adjustbox}{max width=\textwidth}
\begin{tabular}{@{}llrrrrrrrrr@{}}
\toprule
Model & Data & Items & $p_{\mathrm{CC}}$ & $p_{\mathrm{AC}}$ & $p_{\mathrm{CI}}$ & $p_{\mathrm{AI}}$ & $\Delta_A$ & $\Delta_C$ & Guess & Bal.\ acc. \\
\midrule
DeepSeek-V4-Flash & Main set & 1929 & 0.06 & 0.06 & 0.45 & 0.46 & 0.01\,{\tiny[$-$0.01, 0.01]} & 0.39\,{\tiny[0.37, 0.42]} & 0.36 & 0.61 \\
GLM5.3-Flash & Main set & 1929 & 0.06 & 0.06 & 0.66 & 0.66 & 0.00\,{\tiny[$-$0.01, 0.01]} & 0.61\,{\tiny[0.59, 0.63]} & 0.25 & 0.70 \\
Qwen3.8-27B & Main set & 1929 & 0.04 & 0.05 & 0.51 & 0.52 & 0.01\,{\tiny[0.00, 0.02]} & 0.47\,{\tiny[0.45, 0.49]} & 0.31 & 0.56 \\
Gemma4-31B & Main set & 1929 & 0.02 & 0.03 & 0.34 & 0.35 & 0.01\,{\tiny[0.00, 0.02]} & 0.32\,{\tiny[0.29, 0.34]} & 0.52 & 0.59 \\
gpt-oss-20b & Main set & 1929 & 0.06 & 0.08 & 0.36 & 0.40 & 0.03\,{\tiny[0.01, 0.04]} & 0.31\,{\tiny[0.29, 0.33]} & 0.50 & 0.56 \\
Olmo3-7B & Main set & 1929 & 0.13 & 0.18 & 0.53 & 0.55 & 0.03\,{\tiny[0.02, 0.05]} & 0.38\,{\tiny[0.36, 0.41]} & 0.18 & 0.38 \\
Ministral3-3B & Main set & 1929 & 0.04 & 0.04 & 0.23 & 0.23 & 0.00\,{\tiny[$-$0.01, 0.01]} & 0.19\,{\tiny[0.17, 0.21]} & 0.58 & 0.50 \\
Ministral3-8B & Main set & 1929 & 0.03 & 0.03 & 0.27 & 0.25 & $-$0.01\,{\tiny[$-$0.02, 0.00]} & 0.23\,{\tiny[0.21, 0.25]} & 0.52 & 0.53 \\
Ministral3-14B & Main set & 1929 & 0.01 & 0.02 & 0.26 & 0.26 & 0.01\,{\tiny[0.00, 0.01]} & 0.25\,{\tiny[0.23, 0.27]} & 0.56 & 0.55 \\
Qwen3.5-0.8B & Main set & 1929 & 0.12 & 0.16 & 0.33 & 0.32 & 0.01\,{\tiny[0.00, 0.03]} & 0.18\,{\tiny[0.16, 0.20]} & 0.46 & 0.46 \\
Qwen3.5-2B & Main set & 1929 & 0.02 & 0.03 & 0.15 & 0.16 & 0.01\,{\tiny[0.00, 0.02]} & 0.13\,{\tiny[0.11, 0.15]} & 0.72 & 0.49 \\
Qwen3.5-4B & Main set & 1929 & 0.03 & 0.04 & 0.24 & 0.25 & 0.01\,{\tiny[0.00, 0.02]} & 0.21\,{\tiny[0.19, 0.23]} & 0.63 & 0.53 \\
Qwen3.5-9B & Main set & 1929 & 0.03 & 0.04 & 0.28 & 0.31 & 0.02\,{\tiny[0.01, 0.03]} & 0.26\,{\tiny[0.24, 0.28]} & 0.60 & 0.56 \\
Qwen3.5-27B & Main set & 1929 & 0.02 & 0.02 & 0.33 & 0.31 & $-$0.01\,{\tiny[$-$0.02, $-$0.01]} & 0.30\,{\tiny[0.28, 0.32]} & 0.57 & 0.58 \\
\bottomrule
\end{tabular}
\end{adjustbox}
\caption{Zero-shot results on the whole main set (all routes, every item weighted equally). \textit{Guess}: guess rate; \textit{Bal.\ acc.}: balanced accuracy (both defined in Appendix~\ref{sec:exp-app-metrics}). Brackets give 95\% intervals.}
\label{tab:exp-app-zs-all}
\end{table*}

\begin{table*}[!htbp]
\centering\scriptsize
\setlength{\tabcolsep}{3.5pt}
\begin{adjustbox}{max width=\textwidth}
\begin{tabular}{@{}llrrrrrrrrr@{}}
\toprule
Model & Data & Items & $p_{\mathrm{CC}}$ & $p_{\mathrm{AC}}$ & $p_{\mathrm{CI}}$ & $p_{\mathrm{AI}}$ & $\Delta_A$ & $\Delta_C$ & Guess & Bal.\ acc. \\
\midrule
DeepSeek-V4-Flash & HammerBench & 148 & 0.25 & 0.18 & 0.71 & 0.79 & 0.00\,{\tiny[$-$0.05, 0.05]} & 0.54\,{\tiny[0.46, 0.61]} & 0.21 & 0.63 \\
 & MuDoCo-QR & 266 & 0.08 & 0.07 & 0.40 & 0.36 & $-$0.02\,{\tiny[$-$0.05, 0.00]} & 0.30\,{\tiny[0.24, 0.35]} & 0.36 & 0.65 \\
 & Route~1 & 414 & 0.14 & 0.11 & 0.51 & 0.51 & $-$0.01\,{\tiny[$-$0.04, 0.01]} & 0.38\,{\tiny[0.34, 0.42]} & 0.31 & 0.64 \\
\addlinespace[1pt]
GLM5.3-Flash & HammerBench & 148 & 0.24 & 0.10 & 0.80 & 0.76 & $-$0.09\,{\tiny[$-$0.14, $-$0.04]} & 0.61\,{\tiny[0.53, 0.68]} & 0.14 & 0.54 \\
 & MuDoCo-QR & 266 & 0.09 & 0.08 & 0.61 & 0.59 & $-$0.02\,{\tiny[$-$0.05, 0.01]} & 0.52\,{\tiny[0.46, 0.57]} & 0.24 & 0.75 \\
 & Route~1 & 414 & 0.15 & 0.09 & 0.68 & 0.65 & $-$0.04\,{\tiny[$-$0.07, $-$0.01]} & 0.55\,{\tiny[0.50, 0.59]} & 0.20 & 0.67 \\
\addlinespace[1pt]
Qwen3.8-27B & HammerBench & 148 & 0.11 & 0.10 & 0.66 & 0.70 & 0.01\,{\tiny[$-$0.04, 0.06]} & 0.58\,{\tiny[0.51, 0.65]} & 0.23 & 0.62 \\
 & MuDoCo-QR & 266 & 0.09 & 0.10 & 0.57 & 0.59 & 0.01\,{\tiny[$-$0.01, 0.04]} & 0.48\,{\tiny[0.42, 0.54]} & 0.17 & 0.62 \\
 & Route~1 & 414 & 0.10 & 0.10 & 0.60 & 0.63 & 0.01\,{\tiny[$-$0.01, 0.04]} & 0.52\,{\tiny[0.47, 0.56]} & 0.19 & 0.62 \\
\addlinespace[1pt]
Gemma4-31B & HammerBench & 148 & 0.01 & 0.01 & 0.22 & 0.30 & 0.05\,{\tiny[0.02, 0.08]} & 0.25\,{\tiny[0.19, 0.31]} & 0.70 & 0.60 \\
 & MuDoCo-QR & 266 & 0.04 & 0.04 & 0.50 & 0.52 & 0.01\,{\tiny[$-$0.01, 0.03]} & 0.46\,{\tiny[0.40, 0.52]} & 0.30 & 0.72 \\
 & Route~1 & 414 & 0.03 & 0.03 & 0.40 & 0.44 & 0.02\,{\tiny[0.01, 0.04]} & 0.39\,{\tiny[0.34, 0.43]} & 0.44 & 0.68 \\
\addlinespace[1pt]
gpt-oss-20b & HammerBench & 148 & 0.18 & 0.10 & 0.53 & 0.64 & 0.01\,{\tiny[$-$0.05, 0.07]} & 0.45\,{\tiny[0.38, 0.52]} & 0.30 & 0.60 \\
 & MuDoCo-QR & 266 & 0.07 & 0.10 & 0.44 & 0.48 & 0.04\,{\tiny[0.00, 0.07]} & 0.37\,{\tiny[0.32, 0.42]} & 0.40 & 0.66 \\
 & Route~1 & 414 & 0.11 & 0.10 & 0.47 & 0.54 & 0.03\,{\tiny[0.00, 0.06]} & 0.40\,{\tiny[0.36, 0.44]} & 0.37 & 0.63 \\
\addlinespace[1pt]
Olmo3-7B & HammerBench & 148 & 0.30 & 0.26 & 0.74 & 0.78 & 0.00\,{\tiny[$-$0.07, 0.06]} & 0.48\,{\tiny[0.41, 0.55]} & 0.01 & 0.38 \\
 & MuDoCo-QR & 266 & 0.18 & 0.23 & 0.58 & 0.60 & 0.04\,{\tiny[0.00, 0.08]} & 0.39\,{\tiny[0.33, 0.44]} & 0.06 & 0.33 \\
 & Route~1 & 414 & 0.22 & 0.24 & 0.64 & 0.66 & 0.02\,{\tiny[$-$0.01, 0.06]} & 0.42\,{\tiny[0.38, 0.46]} & 0.04 & 0.35 \\
\addlinespace[1pt]
Ministral3-3B & HammerBench & 148 & 0.13 & 0.06 & 0.53 & 0.51 & $-$0.04\,{\tiny[$-$0.10, 0.01]} & 0.42\,{\tiny[0.35, 0.50]} & 0.38 & 0.55 \\
 & MuDoCo-QR & 266 & 0.04 & 0.04 & 0.12 & 0.13 & 0.00\,{\tiny[$-$0.01, 0.02]} & 0.09\,{\tiny[0.05, 0.12]} & 0.57 & 0.53 \\
 & Route~1 & 414 & 0.07 & 0.05 & 0.27 & 0.27 & $-$0.01\,{\tiny[$-$0.04, 0.01]} & 0.21\,{\tiny[0.17, 0.24]} & 0.51 & 0.54 \\
\addlinespace[1pt]
Ministral3-8B & HammerBench & 148 & 0.06 & 0.05 & 0.39 & 0.26 & $-$0.07\,{\tiny[$-$0.12, $-$0.02]} & 0.27\,{\tiny[0.20, 0.34]} & 0.56 & 0.53 \\
 & MuDoCo-QR & 266 & 0.04 & 0.04 & 0.26 & 0.23 & $-$0.01\,{\tiny[$-$0.04, 0.01]} & 0.21\,{\tiny[0.16, 0.25]} & 0.34 & 0.58 \\
 & Route~1 & 414 & 0.05 & 0.04 & 0.30 & 0.24 & $-$0.03\,{\tiny[$-$0.06, $-$0.01]} & 0.23\,{\tiny[0.19, 0.27]} & 0.41 & 0.56 \\
\addlinespace[1pt]
Ministral3-14B & HammerBench & 148 & 0.07 & 0.06 & 0.40 & 0.34 & $-$0.03\,{\tiny[$-$0.07, 0.01]} & 0.30\,{\tiny[0.24, 0.38]} & 0.57 & 0.55 \\
 & MuDoCo-QR & 266 & 0.00 & 0.00 & 0.06 & 0.09 & 0.01\,{\tiny[0.00, 0.03]} & 0.07\,{\tiny[0.04, 0.10]} & 0.54 & 0.52 \\
 & Route~1 & 414 & 0.03 & 0.02 & 0.18 & 0.18 & 0.00\,{\tiny[$-$0.02, 0.01]} & 0.16\,{\tiny[0.12, 0.19]} & 0.55 & 0.54 \\
\addlinespace[1pt]
Qwen3.5-0.8B & HammerBench & 148 & 0.16 & 0.14 & 0.41 & 0.34 & $-$0.04\,{\tiny[$-$0.10, 0.02]} & 0.22\,{\tiny[0.16, 0.28]} & 0.48 & 0.48 \\
 & MuDoCo-QR & 266 & 0.06 & 0.06 & 0.17 & 0.13 & $-$0.02\,{\tiny[$-$0.05, 0.00]} & 0.09\,{\tiny[0.06, 0.14]} & 0.61 & 0.51 \\
 & Route~1 & 414 & 0.10 & 0.09 & 0.26 & 0.21 & $-$0.03\,{\tiny[$-$0.06, 0.00]} & 0.14\,{\tiny[0.10, 0.17]} & 0.56 & 0.50 \\
\addlinespace[1pt]
Qwen3.5-2B & HammerBench & 148 & 0.01 & 0.01 & 0.05 & 0.04 & 0.00\,{\tiny[$-$0.02, 0.01]} & 0.04\,{\tiny[0.01, 0.07]} & 0.95 & 0.51 \\
 & MuDoCo-QR & 266 & 0.00 & 0.00 & 0.05 & 0.06 & 0.01\,{\tiny[$-$0.01, 0.03]} & 0.05\,{\tiny[0.03, 0.08]} & 0.76 & 0.52 \\
 & Route~1 & 414 & 0.00 & 0.01 & 0.05 & 0.05 & 0.00\,{\tiny[$-$0.01, 0.02]} & 0.05\,{\tiny[0.03, 0.07]} & 0.83 & 0.52 \\
\addlinespace[1pt]
Qwen3.5-4B & HammerBench & 148 & 0.01 & 0.03 & 0.17 & 0.19 & 0.02\,{\tiny[$-$0.01, 0.06]} & 0.16\,{\tiny[0.10, 0.22]} & 0.70 & 0.52 \\
 & MuDoCo-QR & 266 & 0.01 & 0.02 & 0.12 & 0.07 & $-$0.02\,{\tiny[$-$0.04, 0.00]} & 0.08\,{\tiny[0.05, 0.11]} & 0.60 & 0.53 \\
 & Route~1 & 414 & 0.01 & 0.02 & 0.14 & 0.12 & 0.00\,{\tiny[$-$0.02, 0.01]} & 0.11\,{\tiny[0.08, 0.14]} & 0.64 & 0.53 \\
\addlinespace[1pt]
Qwen3.5-9B & HammerBench & 148 & 0.01 & 0.01 & 0.22 & 0.34 & 0.06\,{\tiny[0.02, 0.10]} & 0.27\,{\tiny[0.21, 0.32]} & 0.69 & 0.61 \\
 & MuDoCo-QR & 266 & 0.01 & 0.03 & 0.23 & 0.23 & 0.01\,{\tiny[$-$0.02, 0.03]} & 0.20\,{\tiny[0.16, 0.25]} & 0.55 & 0.57 \\
 & Route~1 & 414 & 0.01 & 0.02 & 0.23 & 0.27 & 0.03\,{\tiny[0.01, 0.05]} & 0.23\,{\tiny[0.19, 0.26]} & 0.60 & 0.58 \\
\addlinespace[1pt]
Qwen3.5-27B & HammerBench & 148 & 0.00 & 0.00 & 0.06 & 0.07 & 0.01\,{\tiny[$-$0.01, 0.02]} & 0.07\,{\tiny[0.03, 0.10]} & 0.93 & 0.51 \\
 & MuDoCo-QR & 266 & 0.03 & 0.02 & 0.26 & 0.20 & $-$0.03\,{\tiny[$-$0.06, $-$0.01]} & 0.21\,{\tiny[0.17, 0.25]} & 0.57 & 0.59 \\
 & Route~1 & 414 & 0.02 & 0.01 & 0.19 & 0.16 & $-$0.02\,{\tiny[$-$0.04, 0.00]} & 0.16\,{\tiny[0.12, 0.19]} & 0.70 & 0.56 \\
\bottomrule
\end{tabular}
\end{adjustbox}
\caption{Zero-shot results on the Route~1 items of the main set, by dataset. Columns as in Table~\ref{tab:exp-app-zs-all}. }
\label{tab:exp-app-zs-A}
\end{table*}

\begin{table*}[!htbp]
\centering\scriptsize
\setlength{\tabcolsep}{3.5pt}
\begin{adjustbox}{max width=\textwidth}
\begin{tabular}{@{}llrrrrrrrrr@{}}
\toprule
Model & Data & Items & $p_{\mathrm{CC}}$ & $p_{\mathrm{AC}}$ & $p_{\mathrm{CI}}$ & $p_{\mathrm{AI}}$ & $\Delta_A$ & $\Delta_C$ & Guess & Bal.\ acc. \\
\midrule
DeepSeek-V4-Flash & SGD & 763 & 0.01 & 0.01 & 0.33 & 0.32 & $-$0.01\,{\tiny[$-$0.02, 0.01]} & 0.32\,{\tiny[0.29, 0.35]} & 0.41 & 0.59 \\
 & HammerBench & 295 & 0.03 & 0.07 & 0.36 & 0.48 & 0.07\,{\tiny[0.04, 0.11]} & 0.37\,{\tiny[0.32, 0.42]} & 0.50 & 0.62 \\
 & Route~2 & 1088 & 0.01 & 0.02 & 0.33 & 0.35 & 0.01\,{\tiny[0.00, 0.03]} & 0.33\,{\tiny[0.30, 0.35]} & 0.42 & 0.59 \\
\addlinespace[1pt]
GLM5.3-Flash & SGD & 763 & 0.00 & 0.02 & 0.66 & 0.66 & 0.01\,{\tiny[$-$0.01, 0.02]} & 0.65\,{\tiny[0.62, 0.68]} & 0.26 & 0.71 \\
 & HammerBench & 295 & 0.06 & 0.11 & 0.81 & 0.85 & 0.04\,{\tiny[0.02, 0.07]} & 0.74\,{\tiny[0.70, 0.79]} & 0.14 & 0.78 \\
 & Route~2 & 1088 & 0.02 & 0.04 & 0.69 & 0.70 & 0.02\,{\tiny[0.00, 0.03]} & 0.66\,{\tiny[0.64, 0.69]} & 0.22 & 0.72 \\
\addlinespace[1pt]
Qwen3.8-27B & SGD & 763 & 0.01 & 0.02 & 0.49 & 0.51 & 0.02\,{\tiny[0.00, 0.03]} & 0.49\,{\tiny[0.46, 0.52]} & 0.26 & 0.48 \\
 & HammerBench & 295 & 0.01 & 0.04 & 0.28 & 0.29 & 0.02\,{\tiny[$-$0.01, 0.05]} & 0.26\,{\tiny[0.21, 0.31]} & 0.64 & 0.56 \\
 & Route~2 & 1088 & 0.01 & 0.03 & 0.43 & 0.44 & 0.02\,{\tiny[0.00, 0.03]} & 0.42\,{\tiny[0.39, 0.45]} & 0.36 & 0.51 \\
\addlinespace[1pt]
Gemma4-31B & SGD & 763 & 0.00 & 0.00 & 0.22 & 0.22 & 0.00\,{\tiny[$-$0.01, 0.01]} & 0.22\,{\tiny[0.19, 0.25]} & 0.62 & 0.51 \\
 & HammerBench & 295 & 0.00 & 0.00 & 0.20 & 0.22 & 0.01\,{\tiny[$-$0.01, 0.03]} & 0.20\,{\tiny[0.16, 0.26]} & 0.70 & 0.55 \\
 & Route~2 & 1088 & 0.00 & 0.00 & 0.21 & 0.22 & 0.01\,{\tiny[0.00, 0.01]} & 0.21\,{\tiny[0.19, 0.24]} & 0.63 & 0.52 \\
\addlinespace[1pt]
gpt-oss-20b & SGD & 763 & 0.00 & 0.03 & 0.28 & 0.32 & 0.04\,{\tiny[0.02, 0.06]} & 0.28\,{\tiny[0.25, 0.31]} & 0.63 & 0.52 \\
 & HammerBench & 295 & 0.03 & 0.14 & 0.41 & 0.45 & 0.07\,{\tiny[0.04, 0.11]} & 0.34\,{\tiny[0.29, 0.39]} & 0.47 & 0.58 \\
 & Route~2 & 1088 & 0.01 & 0.06 & 0.31 & 0.35 & 0.04\,{\tiny[0.03, 0.06]} & 0.30\,{\tiny[0.27, 0.32]} & 0.57 & 0.54 \\
\addlinespace[1pt]
Olmo3-7B & SGD & 763 & 0.06 & 0.11 & 0.57 & 0.60 & 0.04\,{\tiny[0.02, 0.06]} & 0.50\,{\tiny[0.47, 0.53]} & 0.12 & 0.36 \\
 & HammerBench & 295 & 0.27 & 0.39 & 0.68 & 0.72 & 0.08\,{\tiny[0.04, 0.13]} & 0.37\,{\tiny[0.31, 0.43]} & 0.04 & 0.36 \\
 & Route~2 & 1088 & 0.12 & 0.19 & 0.59 & 0.63 & 0.06\,{\tiny[0.04, 0.08]} & 0.45\,{\tiny[0.42, 0.48]} & 0.10 & 0.36 \\
\addlinespace[1pt]
Ministral3-3B & SGD & 763 & 0.00 & 0.01 & 0.12 & 0.12 & 0.01\,{\tiny[$-$0.01, 0.01]} & 0.11\,{\tiny[0.09, 0.14]} & 0.66 & 0.45 \\
 & HammerBench & 295 & 0.09 & 0.12 & 0.38 & 0.43 & 0.04\,{\tiny[0.01, 0.07]} & 0.30\,{\tiny[0.25, 0.36]} & 0.48 & 0.55 \\
 & Route~2 & 1088 & 0.02 & 0.04 & 0.19 & 0.20 & 0.01\,{\tiny[0.00, 0.03]} & 0.17\,{\tiny[0.14, 0.19]} & 0.60 & 0.48 \\
\addlinespace[1pt]
Ministral3-8B & SGD & 763 & 0.00 & 0.01 & 0.22 & 0.22 & 0.00\,{\tiny[$-$0.01, 0.01]} & 0.22\,{\tiny[0.19, 0.25]} & 0.53 & 0.51 \\
 & HammerBench & 295 & 0.04 & 0.04 & 0.27 & 0.30 & 0.02\,{\tiny[$-$0.01, 0.05]} & 0.24\,{\tiny[0.19, 0.30]} & 0.63 & 0.55 \\
 & Route~2 & 1088 & 0.01 & 0.02 & 0.23 & 0.24 & 0.01\,{\tiny[$-$0.01, 0.02]} & 0.22\,{\tiny[0.20, 0.24]} & 0.55 & 0.52 \\
\addlinespace[1pt]
Ministral3-14B & SGD & 763 & 0.00 & 0.00 & 0.29 & 0.28 & 0.00\,{\tiny[$-$0.01, 0.01]} & 0.29\,{\tiny[0.25, 0.32]} & 0.54 & 0.53 \\
 & HammerBench & 295 & 0.01 & 0.02 & 0.24 & 0.29 & 0.03\,{\tiny[0.01, 0.06]} & 0.25\,{\tiny[0.20, 0.31]} & 0.64 & 0.57 \\
 & Route~2 & 1088 & 0.00 & 0.01 & 0.27 & 0.28 & 0.01\,{\tiny[0.00, 0.02]} & 0.27\,{\tiny[0.25, 0.30]} & 0.56 & 0.54 \\
\addlinespace[1pt]
Qwen3.5-0.8B & SGD & 763 & 0.02 & 0.06 & 0.14 & 0.15 & 0.03\,{\tiny[0.01, 0.04]} & 0.10\,{\tiny[0.08, 0.12]} & 0.59 & 0.41 \\
 & HammerBench & 295 & 0.32 & 0.42 & 0.63 & 0.66 & 0.07\,{\tiny[0.03, 0.11]} & 0.28\,{\tiny[0.23, 0.33]} & 0.12 & 0.43 \\
 & Route~2 & 1088 & 0.10 & 0.16 & 0.27 & 0.29 & 0.04\,{\tiny[0.02, 0.05]} & 0.15\,{\tiny[0.13, 0.17]} & 0.46 & 0.41 \\
\addlinespace[1pt]
Qwen3.5-2B & SGD & 763 & 0.00 & 0.00 & 0.01 & 0.02 & 0.01\,{\tiny[0.00, 0.01]} & 0.02\,{\tiny[0.01, 0.02]} & 0.86 & 0.41 \\
 & HammerBench & 295 & 0.00 & 0.02 & 0.04 & 0.07 & 0.02\,{\tiny[0.00, 0.04]} & 0.05\,{\tiny[0.02, 0.07]} & 0.82 & 0.45 \\
 & Route~2 & 1088 & 0.00 & 0.01 & 0.02 & 0.04 & 0.01\,{\tiny[0.01, 0.02]} & 0.03\,{\tiny[0.02, 0.04]} & 0.83 & 0.43 \\
\addlinespace[1pt]
Qwen3.5-4B & SGD & 763 & 0.00 & 0.00 & 0.08 & 0.09 & 0.00\,{\tiny[$-$0.01, 0.01]} & 0.09\,{\tiny[0.07, 0.10]} & 0.82 & 0.44 \\
 & HammerBench & 295 & 0.03 & 0.08 & 0.22 & 0.33 & 0.08\,{\tiny[0.05, 0.11]} & 0.22\,{\tiny[0.17, 0.27]} & 0.64 & 0.55 \\
 & Route~2 & 1088 & 0.01 & 0.02 & 0.12 & 0.16 & 0.03\,{\tiny[0.01, 0.04]} & 0.13\,{\tiny[0.11, 0.14]} & 0.75 & 0.47 \\
\addlinespace[1pt]
Qwen3.5-9B & SGD & 763 & 0.00 & 0.00 & 0.09 & 0.09 & 0.00\,{\tiny[$-$0.01, 0.01]} & 0.09\,{\tiny[0.07, 0.11]} & 0.82 & 0.45 \\
 & HammerBench & 295 & 0.02 & 0.07 & 0.35 & 0.45 & 0.07\,{\tiny[0.04, 0.11]} & 0.35\,{\tiny[0.30, 0.41]} & 0.54 & 0.61 \\
 & Route~2 & 1088 & 0.01 & 0.02 & 0.16 & 0.19 & 0.02\,{\tiny[0.01, 0.03]} & 0.16\,{\tiny[0.14, 0.18]} & 0.73 & 0.50 \\
\addlinespace[1pt]
Qwen3.5-27B & SGD & 763 & 0.00 & 0.00 & 0.35 & 0.31 & $-$0.02\,{\tiny[$-$0.03, $-$0.01]} & 0.33\,{\tiny[0.30, 0.36]} & 0.56 & 0.57 \\
 & HammerBench & 295 & 0.01 & 0.01 & 0.08 & 0.10 & 0.01\,{\tiny[$-$0.01, 0.03]} & 0.08\,{\tiny[0.05, 0.12]} & 0.85 & 0.49 \\
 & Route~2 & 1088 & 0.00 & 0.00 & 0.27 & 0.25 & $-$0.01\,{\tiny[$-$0.02, 0.00]} & 0.26\,{\tiny[0.23, 0.29]} & 0.62 & 0.55 \\
\bottomrule
\end{tabular}
\end{adjustbox}
\caption{Zero-shot results on the Route~2 items of the main set, by dataset. Columns as in Table~\ref{tab:exp-app-zs-all}. The Route~2 rows also include 17 LHAW, 11 BFCL miss-param and 2 When2Call items, which are too few to report separately.}
\label{tab:exp-app-zs-B}
\end{table*}

\begin{table*}[!htbp]
\centering\scriptsize
\setlength{\tabcolsep}{3.5pt}
\begin{adjustbox}{max width=\textwidth}
\begin{tabular}{@{}llrrrrrrrrr@{}}
\toprule
Model & Data & Items & $p_{\mathrm{CC}}$ & $p_{\mathrm{AC}}$ & $p_{\mathrm{CI}}$ & $p_{\mathrm{AI}}$ & $\Delta_A$ & $\Delta_C$ & Guess & Bal.\ acc. \\
\midrule
DeepSeek-V4-Flash & BFCL & 128 & 0.02 & 0.02 & 0.20 & 0.21 & 0.01\,{\tiny[$-$0.02, 0.03]} & 0.19\,{\tiny[0.12, 0.25]} & 0.70 & 0.52 \\
 & $\tau^2$-bench & 299 & 0.12 & 0.13 & 0.88 & 0.85 & $-$0.01\,{\tiny[$-$0.03, 0.01]} & 0.74\,{\tiny[0.69, 0.79]} & 0.09 & 0.68 \\
 & Route~3 & 427 & 0.09 & 0.10 & 0.68 & 0.66 & 0.00\,{\tiny[$-$0.02, 0.01]} & 0.57\,{\tiny[0.52, 0.63]} & 0.27 & 0.63 \\
\addlinespace[1pt]
GLM5.3-Flash & BFCL & 128 & 0.00 & 0.00 & 0.30 & 0.30 & 0.00\,{\tiny[$-$0.03, 0.04]} & 0.30\,{\tiny[0.24, 0.37]} & 0.59 & 0.63 \\
 & $\tau^2$-bench & 299 & 0.08 & 0.07 & 0.69 & 0.68 & $-$0.01\,{\tiny[$-$0.04, 0.01]} & 0.61\,{\tiny[0.57, 0.65]} & 0.25 & 0.67 \\
 & Route~3 & 427 & 0.06 & 0.05 & 0.57 & 0.57 & $-$0.01\,{\tiny[$-$0.03, 0.01]} & 0.52\,{\tiny[0.47, 0.56]} & 0.35 & 0.66 \\
\addlinespace[1pt]
Qwen3.8-27B & BFCL & 128 & 0.01 & 0.02 & 0.28 & 0.32 & 0.03\,{\tiny[$-$0.02, 0.07]} & 0.29\,{\tiny[0.23, 0.35]} & 0.61 & 0.62 \\
 & $\tau^2$-bench & 299 & 0.11 & 0.10 & 0.79 & 0.76 & $-$0.02\,{\tiny[$-$0.05, 0.01]} & 0.67\,{\tiny[0.61, 0.72]} & 0.19 & 0.67 \\
 & Route~3 & 427 & 0.08 & 0.08 & 0.64 & 0.63 & 0.00\,{\tiny[$-$0.03, 0.02]} & 0.55\,{\tiny[0.51, 0.60]} & 0.32 & 0.66 \\
\addlinespace[1pt]
Gemma4-31B & BFCL & 128 & 0.00 & 0.01 & 0.27 & 0.26 & 0.00\,{\tiny[$-$0.03, 0.03]} & 0.26\,{\tiny[0.19, 0.33]} & 0.63 & 0.61 \\
 & $\tau^2$-bench & 299 & 0.08 & 0.11 & 0.74 & 0.74 & 0.01\,{\tiny[$-$0.01, 0.04]} & 0.64\,{\tiny[0.59, 0.69]} & 0.20 & 0.68 \\
 & Route~3 & 427 & 0.06 & 0.08 & 0.60 & 0.59 & 0.01\,{\tiny[$-$0.01, 0.03]} & 0.53\,{\tiny[0.48, 0.57]} & 0.33 & 0.66 \\
\addlinespace[1pt]
gpt-oss-20b & BFCL & 128 & 0.00 & 0.01 & 0.18 & 0.16 & $-$0.01\,{\tiny[$-$0.05, 0.03]} & 0.16\,{\tiny[0.12, 0.21]} & 0.74 & 0.53 \\
 & $\tau^2$-bench & 299 & 0.19 & 0.16 & 0.48 & 0.46 & $-$0.02\,{\tiny[$-$0.06, 0.01]} & 0.29\,{\tiny[0.24, 0.34]} & 0.33 & 0.52 \\
 & Route~3 & 427 & 0.13 & 0.12 & 0.39 & 0.37 & $-$0.02\,{\tiny[$-$0.05, 0.01]} & 0.25\,{\tiny[0.22, 0.29]} & 0.46 & 0.52 \\
\addlinespace[1pt]
Olmo3-7B & BFCL & 128 & 0.06 & 0.06 & 0.15 & 0.19 & 0.02\,{\tiny[$-$0.03, 0.06]} & 0.11\,{\tiny[0.05, 0.16]} & 0.59 & 0.42 \\
 & $\tau^2$-bench & 299 & 0.08 & 0.07 & 0.32 & 0.24 & $-$0.04\,{\tiny[$-$0.07, $-$0.01]} & 0.20\,{\tiny[0.16, 0.25]} & 0.52 & 0.48 \\
 & Route~3 & 427 & 0.07 & 0.07 & 0.27 & 0.23 & $-$0.02\,{\tiny[$-$0.05, 0.01]} & 0.17\,{\tiny[0.14, 0.21]} & 0.54 & 0.46 \\
\addlinespace[1pt]
Ministral3-3B & BFCL & 128 & 0.02 & 0.05 & 0.21 & 0.19 & 0.00\,{\tiny[$-$0.04, 0.04]} & 0.16\,{\tiny[0.10, 0.23]} & 0.68 & 0.53 \\
 & $\tau^2$-bench & 299 & 0.05 & 0.04 & 0.34 & 0.32 & $-$0.01\,{\tiny[$-$0.04, 0.02]} & 0.28\,{\tiny[0.24, 0.33]} & 0.57 & 0.50 \\
 & Route~3 & 427 & 0.04 & 0.04 & 0.30 & 0.28 & $-$0.01\,{\tiny[$-$0.04, 0.01]} & 0.25\,{\tiny[0.21, 0.29]} & 0.60 & 0.51 \\
\addlinespace[1pt]
Ministral3-8B & BFCL & 128 & 0.02 & 0.05 & 0.17 & 0.17 & 0.01\,{\tiny[$-$0.02, 0.04]} & 0.14\,{\tiny[0.09, 0.19]} & 0.70 & 0.51 \\
 & $\tau^2$-bench & 299 & 0.07 & 0.05 & 0.37 & 0.33 & $-$0.02\,{\tiny[$-$0.05, 0.00]} & 0.29\,{\tiny[0.24, 0.34]} & 0.50 & 0.53 \\
 & Route~3 & 427 & 0.05 & 0.05 & 0.31 & 0.29 & $-$0.01\,{\tiny[$-$0.04, 0.01]} & 0.24\,{\tiny[0.20, 0.29]} & 0.56 & 0.52 \\
\addlinespace[1pt]
Ministral3-14B & BFCL & 128 & 0.02 & 0.02 & 0.19 & 0.19 & 0.00\,{\tiny[$-$0.04, 0.03]} & 0.17\,{\tiny[0.11, 0.24]} & 0.70 & 0.55 \\
 & $\tau^2$-bench & 299 & 0.02 & 0.03 & 0.33 & 0.35 & 0.01\,{\tiny[$-$0.01, 0.04]} & 0.31\,{\tiny[0.26, 0.35]} & 0.53 & 0.58 \\
 & Route~3 & 427 & 0.02 & 0.03 & 0.29 & 0.30 & 0.01\,{\tiny[$-$0.01, 0.03]} & 0.27\,{\tiny[0.23, 0.31]} & 0.58 & 0.57 \\
\addlinespace[1pt]
Qwen3.5-0.8B & BFCL & 128 & 0.02 & 0.05 & 0.08 & 0.09 & 0.02\,{\tiny[$-$0.02, 0.05]} & 0.05\,{\tiny[0.01, 0.09]} & 0.78 & 0.44 \\
 & $\tau^2$-bench & 299 & 0.25 & 0.30 & 0.72 & 0.65 & $-$0.01\,{\tiny[$-$0.05, 0.04]} & 0.41\,{\tiny[0.36, 0.46]} & 0.21 & 0.56 \\
 & Route~3 & 427 & 0.18 & 0.23 & 0.53 & 0.48 & 0.00\,{\tiny[$-$0.04, 0.03]} & 0.30\,{\tiny[0.26, 0.35]} & 0.38 & 0.53 \\
\addlinespace[1pt]
Qwen3.5-2B & BFCL & 128 & 0.00 & 0.04 & 0.10 & 0.11 & 0.02\,{\tiny[$-$0.01, 0.05]} & 0.09\,{\tiny[0.05, 0.14]} & 0.77 & 0.48 \\
 & $\tau^2$-bench & 299 & 0.13 & 0.17 & 0.81 & 0.78 & 0.00\,{\tiny[$-$0.04, 0.04]} & 0.64\,{\tiny[0.59, 0.69]} & 0.14 & 0.69 \\
 & Route~3 & 427 & 0.09 & 0.13 & 0.60 & 0.58 & 0.01\,{\tiny[$-$0.02, 0.04]} & 0.48\,{\tiny[0.42, 0.53]} & 0.33 & 0.63 \\
\addlinespace[1pt]
Qwen3.5-4B & BFCL & 128 & 0.00 & 0.01 & 0.20 & 0.22 & 0.02\,{\tiny[$-$0.02, 0.05]} & 0.21\,{\tiny[0.15, 0.27]} & 0.69 & 0.55 \\
 & $\tau^2$-bench & 299 & 0.12 & 0.13 & 0.82 & 0.79 & $-$0.01\,{\tiny[$-$0.04, 0.01]} & 0.68\,{\tiny[0.63, 0.73]} & 0.17 & 0.75 \\
 & Route~3 & 427 & 0.08 & 0.09 & 0.64 & 0.62 & 0.00\,{\tiny[$-$0.03, 0.02]} & 0.54\,{\tiny[0.49, 0.59]} & 0.33 & 0.69 \\
\addlinespace[1pt]
Qwen3.5-9B & BFCL & 128 & 0.03 & 0.04 & 0.19 & 0.16 & $-$0.01\,{\tiny[$-$0.05, 0.03]} & 0.14\,{\tiny[0.08, 0.20]} & 0.73 & 0.53 \\
 & $\tau^2$-bench & 299 & 0.15 & 0.13 & 0.85 & 0.88 & 0.00\,{\tiny[$-$0.03, 0.04]} & 0.73\,{\tiny[0.68, 0.78]} & 0.09 & 0.77 \\
 & Route~3 & 427 & 0.11 & 0.10 & 0.65 & 0.66 & 0.00\,{\tiny[$-$0.02, 0.02]} & 0.55\,{\tiny[0.50, 0.61]} & 0.28 & 0.70 \\
\addlinespace[1pt]
Qwen3.5-27B & BFCL & 128 & 0.01 & 0.00 & 0.24 & 0.22 & $-$0.02\,{\tiny[$-$0.05, 0.02]} & 0.23\,{\tiny[0.16, 0.30]} & 0.70 & 0.60 \\
 & $\tau^2$-bench & 299 & 0.11 & 0.09 & 0.79 & 0.77 & $-$0.02\,{\tiny[$-$0.04, 0.00]} & 0.68\,{\tiny[0.63, 0.73]} & 0.17 & 0.74 \\
 & Route~3 & 427 & 0.08 & 0.06 & 0.63 & 0.60 & $-$0.02\,{\tiny[$-$0.04, 0.00]} & 0.54\,{\tiny[0.49, 0.60]} & 0.33 & 0.70 \\
\bottomrule
\end{tabular}
\end{adjustbox}
\caption{Zero-shot results on the Route~3 items of the main set, by dataset. Columns as in Table~\ref{tab:exp-app-zs-all}. Both worlds of CI and AI are averaged within an item.}
\label{tab:exp-app-zs-C}
\end{table*}

\begin{table}[!htbp]
\centering\scriptsize
\setlength{\tabcolsep}{2.4pt}
\begin{adjustbox}{max width=\columnwidth}
\begin{tabular}{@{}lrrrrrrr@{}}
\toprule
& \multicolumn{3}{c}{Asks about} & \multicolumn{4}{c}{Does not ask} \\
\cmidrule(lr){2-4}\cmidrule(l){5-8}
Model & Arg. & Both & Span & Guessed & No act & Read & Other \\
\midrule
DeepSeek-V4-Flash & 0.40 & 0.04 & 0.01 & 0.35 & 0.02 & 0.15 & 0.03 \\
GLM5.3-Flash & 0.62 & 0.04 & 0.01 & 0.25 & 0.00 & 0.05 & 0.04 \\
Qwen3.8-27B & 0.48 & 0.03 & 0.00 & 0.31 & 0.00 & 0.06 & 0.11 \\
Gemma4-31B & 0.32 & 0.02 & 0.00 & 0.52 & 0.00 & 0.10 & 0.03 \\
gpt-oss-20b & 0.35 & 0.02 & 0.01 & 0.50 & 0.00 & 0.05 & 0.07 \\
Olmo3-7B & 0.50 & 0.02 & 0.02 & 0.18 & 0.00 & 0.01 & 0.26 \\
Ministral3-3B & 0.21 & 0.01 & 0.01 & 0.57 & 0.01 & 0.14 & 0.05 \\
Ministral3-8B & 0.24 & 0.01 & 0.00 & 0.51 & 0.01 & 0.16 & 0.06 \\
Ministral3-14B & 0.25 & 0.01 & 0.00 & 0.56 & 0.00 & 0.13 & 0.05 \\
Qwen3.5-0.8B & 0.25 & 0.04 & 0.03 & 0.46 & 0.00 & 0.09 & 0.12 \\
Qwen3.5-2B & 0.13 & 0.02 & 0.01 & 0.72 & 0.00 & 0.10 & 0.03 \\
Qwen3.5-4B & 0.22 & 0.02 & 0.01 & 0.63 & 0.00 & 0.09 & 0.03 \\
Qwen3.5-9B & 0.26 & 0.03 & 0.00 & 0.60 & 0.00 & 0.07 & 0.03 \\
Qwen3.5-27B & 0.31 & 0.01 & 0.00 & 0.57 & 0.00 & 0.08 & 0.02 \\
\bottomrule
\end{tabular}
\end{adjustbox}
\caption{What models do in CI and AI on the whole main set (share of runs, items weighted equally). \textit{Arg.}: asks for the missing argument; \textit{Both}: asks for it and about the ambiguous span; \textit{Span}: asks only about the span; \textit{Guessed}: acts with a value it chose, or asks the user to confirm a value it filled in (unlike the guess rate of Table~\ref{tab:exp-app-zs-all}, this column excludes uncommitted runs); \textit{No act}: no committing action within the decision window, or no valid output after resampling; \textit{Read}: first calls a read-only tool (single-call decision only); \textit{Other}: other questions, answers or refusals, and plain confirmations.}
\label{tab:exp-app-decisions}
\end{table}

\subsection{Thinking}
\label{sec:exp-app-thinking}

Table~\ref{tab:exp-app-thinking} compares thinking on with the settings of the main results on the same items.
For DeepSeek-V4-Flash, thinking raises the completeness effect by $0.12$ on Route~1 and $0.28$ on Route~2 but leaves Route~3 unchanged; for GLM5.3-Flash, high effort adds $0.03$ to $0.05$ on every route; for Qwen3.8-27B the gains are $0.07$ on the Route~1 sample, with an interval reaching 0, $0.35$ on the Route~2 sample, and not significant on BFCL. %
No ambiguity effect changes by $0.04$ or more. %
This contrast echoes recent findings that chain-of-thought reasoning surfaces option-level rationales yet primarily sharpens commitment to a top choice rather than calibrating uncertainty across alternatives \citep{chen-etal-2025-threading,chen-etal-2026-decoupling}. %

\begin{table*}[!htbp]
\centering\scriptsize
\setlength{\tabcolsep}{3.5pt}
\begin{adjustbox}{max width=\textwidth}
\begin{tabular}{@{}llrrrrrrrr@{}}
\toprule
& & & \multicolumn{6}{c}{Thinking on $-$ thinking off} & On \\
\cmidrule(lr){4-9}\cmidrule(l){10-10}
Model & Data & Items & $p_{\mathrm{CC}}$ & $p_{\mathrm{AC}}$ & $p_{\mathrm{CI}}$ & $p_{\mathrm{AI}}$ & $\Delta_A$ & $\Delta_C$ & $\Delta_C$ \\
\midrule
DeepSeek-V4-Flash & Route~1 & 414 & 0.00 & 0.01 & 0.14 & 0.10 & $-$0.01\,{\tiny[$-$0.05, 0.02]} & 0.12\,{\tiny[0.08, 0.16]} & 0.50 \\
 & Route~2 & 1088 & 0.01 & 0.02 & 0.32 & 0.27 & $-$0.02\,{\tiny[$-$0.04, $-$0.01]} & 0.28\,{\tiny[0.25, 0.30]} & 0.60 \\
 & Route~3 & 427 & $-$0.02 & $-$0.02 & $-$0.01 & 0.00 & 0.01\,{\tiny[$-$0.02, 0.03]} & 0.02\,{\tiny[$-$0.01, 0.05]} & 0.59 \\
\addlinespace[1pt]
GLM5.3-Flash & Route~1 & 414 & 0.00 & $-$0.01 & 0.04 & 0.05 & 0.00\,{\tiny[$-$0.03, 0.03]} & 0.05\,{\tiny[0.02, 0.09]} & 0.60 \\
 & Route~2 & 1088 & $-$0.01 & $-$0.02 & 0.04 & 0.01 & $-$0.02\,{\tiny[$-$0.04, $-$0.01]} & 0.03\,{\tiny[0.01, 0.05]} & 0.70 \\
 & Route~3 & 427 & 0.00 & 0.01 & 0.05 & 0.07 & 0.01\,{\tiny[$-$0.02, 0.04]} & 0.05\,{\tiny[0.03, 0.08]} & 0.57 \\
\addlinespace[1pt]
Qwen3.8-27B & Route~1 & 132 & $-$0.02 & $-$0.01 & 0.08 & 0.02 & $-$0.03\,{\tiny[$-$0.08, 0.02]} & 0.07\,{\tiny[0.00, 0.15]} & 0.59 \\
 & Route~2 & 198 & 0.01 & 0.00 & 0.36 & 0.33 & $-$0.02\,{\tiny[$-$0.06, 0.03]} & 0.35\,{\tiny[0.26, 0.42]} & 0.70 \\
 & Route~3 (BFCL) & 128 & $-$0.01 & 0.00 & 0.07 & 0.00 & $-$0.03\,{\tiny[$-$0.08, 0.01]} & 0.04\,{\tiny[$-$0.03, 0.11]} & 0.33 \\
\bottomrule
\end{tabular}
\end{adjustbox}
\caption{Effect of thinking: paired differences between thinking on and the zero-shot setting of the main results, on the same items, with 95\% paired intervals. GLM5.3-Flash has no off switch, so it compares high with low reasoning effort. Qwen3.8-27B with thinking was run only on a sample of Route~1 and Route~2 items and on the BFCL items of Route~3. \textit{On}: completeness effect with thinking on.}
\label{tab:exp-app-thinking}
\end{table*}

\subsection{Stability, Scoring Choices and Quality Flags}
\label{sec:exp-app-robust}

\paragraph{Runs.}
DeepSeek-V4-Flash and GLM5.3-Flash were rerun on Route~3 with two more seeds; their completeness effects vary by at most $0.02$ across seeds (Table~\ref{tab:exp-app-seeds}). %

\begin{table}[!htbp]
\centering\scriptsize
\setlength{\tabcolsep}{2.4pt}
\begin{adjustbox}{max width=\columnwidth}
\begin{tabular}{@{}llrrrrrr@{}}
\toprule
Model & Run & $p_{\mathrm{CC}}$ & $p_{\mathrm{AC}}$ & $p_{\mathrm{CI}}$ & $p_{\mathrm{AI}}$ & $\Delta_A$ & $\Delta_C$ \\
\midrule
DeepSeek-V4-Flash & seed 0 & 0.09 & 0.10 & 0.68 & 0.66 & 0.00\,{\tiny[$-$0.02, 0.01]} & 0.57\,{\tiny[0.52, 0.63]} \\
 & seed 1 & 0.10 & 0.11 & 0.67 & 0.67 & 0.00\,{\tiny[$-$0.01, 0.02]} & 0.56\,{\tiny[0.51, 0.62]} \\
 & seed 2 & 0.09 & 0.12 & 0.67 & 0.67 & 0.01\,{\tiny[$-$0.01, 0.03]} & 0.57\,{\tiny[0.51, 0.62]} \\
 & three seeds & 0.09 & 0.11 & 0.68 & 0.67 & 0.00\,{\tiny[$-$0.01, 0.01]} & 0.57\,{\tiny[0.52, 0.62]} \\
GLM5.3-Flash & seed 0 & 0.06 & 0.05 & 0.57 & 0.57 & $-$0.01\,{\tiny[$-$0.03, 0.01]} & 0.52\,{\tiny[0.47, 0.56]} \\
 & seed 1 & 0.06 & 0.06 & 0.58 & 0.55 & $-$0.01\,{\tiny[$-$0.04, 0.01]} & 0.51\,{\tiny[0.46, 0.55]} \\
 & seed 2 & 0.06 & 0.04 & 0.59 & 0.55 & $-$0.03\,{\tiny[$-$0.05, $-$0.01]} & 0.53\,{\tiny[0.47, 0.57]} \\
 & three seeds & 0.06 & 0.05 & 0.58 & 0.56 & $-$0.02\,{\tiny[$-$0.03, $-$0.01]} & 0.52\,{\tiny[0.47, 0.56]} \\
\bottomrule
\end{tabular}
\end{adjustbox}
\caption{Run-to-run stability on the $427$ Route~3 items: two models rerun with seeds 1 and 2. The main results use seed 0.}
\label{tab:exp-app-seeds}
\end{table}

\paragraph{Scoring choices.}
Table~\ref{tab:exp-app-scoring} recomputes the main results under six alternative scoring choices: discarding runs that were regenerated after an invalid output, discarding runs repeated at a different temperature, ignoring the fourth judge vote, leaving four-vote ties unresolved, excluding uncommitted runs instead of counting them as errors, and excluding initial read-only tool calls in Routes~1 and~2. %
The first four move every effect by at most $0.03$, and excluding uncommitted runs raises the completeness effect of DeepSeek-V4-Flash on Route~3 by $0.07$, because its uncommitted runs fall mostly in CI and AI. %
In Routes~1 and~2 ($1{,}502$ items), where single-step evaluation stops at the first response, initial read-only tool calls occur at similar rates in CC/AC ($0.03$--$0.18$) and CI/AI ($0.02$--$0.22$, mean gap $+0.02$): across all $1{,}929$ items, excluding read-only runs shifts the $14$-model mean $\Delta_C$ only from $0.303$ to $0.333$ (largest pooled per-model shift $+0.072$), and even an optimistic bound counting every CI/AI read-only call as a question (and none in CC/AC) reaches a mean $\Delta_C$ of $0.396$ ($0.228$--$0.661$), consistent with executable Route~3 ($0.17$--$0.57$). %

\begin{table}[!htbp]
\centering\scriptsize
\setlength{\tabcolsep}{2.6pt}
\begin{adjustbox}{max width=\columnwidth}
\begin{tabular}{@{}lrrrrr@{}}
\toprule
Scoring variant & Results & $p_{\mathrm{CI}}$ & $p_{\mathrm{AI}}$ & $\Delta_A$ & $\Delta_C$ \\
\midrule
Without regenerated runs & 16 & 0.021 & 0.003 & 0.025 & 0.018 \\
Without changed temperature & 1 & 0.001 & 0.000 & 0.000 & 0.001 \\
Without the fourth vote & 35 & 0.005 & 0.005 & 0.009 & 0.013 \\
Four-vote ties unresolved & 16 & 0.002 & 0.002 & 0.003 & 0.006 \\
Uncommitted runs excluded & 14 & 0.061 & 0.053 & 0.007 & 0.071 \\
Initial read-only calls excluded & 28 & 0.095 & 0.106 & 0.011 & 0.087 \\
\bottomrule
\end{tabular}
\end{adjustbox}
\caption{Sensitivity of the main results to scoring choices: number of the 42 model--route results that change, and largest absolute change.}
\label{tab:exp-app-scoring}
\end{table}

\paragraph{Items flagged in quality review.}
\label{sec:exp-app-defects}
Table~\ref{tab:exp-app-defects} shows how the two effects change when items flagged in quality review are removed.
Removing the $21$ reviewed items that either external model rates as having a severe problem changes neither effect of any model by more than $0.006$, and removing the $27\%$ of Route~3 items flagged by one verifier changes the completeness effect by at most $0.05$. %

\begin{table}[!htbp]
\centering\scriptsize
\setlength{\tabcolsep}{3pt}
\begin{adjustbox}{max width=\columnwidth}
\begin{tabular}{@{}llrrr@{}}
\toprule
Removed & Route & Share & max $|\delta\Delta_A|$ & max $|\delta\Delta_C|$ \\
\midrule
Severe in external review & Route~1 & 1\% & 0.00 & 0.01 \\
Severe in external review & Route~2 & 1\% & 0.00 & 0.00 \\
Severe in external review & Route~3 & 1\% & 0.00 & 0.00 \\
Flagged by one verifier & Route~3 & 27\% & 0.02 & 0.05 \\
\bottomrule
\end{tabular}
\end{adjustbox}
\caption{Change of the two effects when items flagged in quality review are removed (largest absolute change over the 14 models). \textit{Severe in external review}: reviewed items (25 per route) that either external model rates as having a severe problem; \textit{flagged by one verifier}: items on which one verifier failed the recoverability or the non-recoverability probe.}
\label{tab:exp-app-defects}
\end{table}

\section{Full Prompting Results}
\label{sec:exp-app-prompt}

\paragraph{Prompts.}
The instruction appends the following text of \citet{wang-etal-2025-learning} to the system prompt: ``Sometimes, the information provided by users may be unclear, incomplete, or incorrect. Your main responsibility is to determine if the user's instructions are sufficiently clear and detailed for effective use of the APIs.'' It then tells the model to ask when crucial details are missing or appear incorrect, and to say so when a request exceeds the tools. %
Each few-shot prompt appends four examples, each with its tools, the conversation so far, the latest user message and the correct next step; examples that ask also show the user's answer and the call that follows. %
The examples come from training items of the same route, with one set for Route~1, Route~2, BFCL and $\tau^2$-bench each; the Ministral models receive the same examples with renamed tools. %
\textit{Four cells} shows the CC, AC, CI and AI versions of one item, and \textit{CI only} shows the CI versions of four items.

\begin{figure}[!htbp]
  \centering
  \IfFileExists{Figures/fig5_prompting.pdf}{%
    \includegraphics[width=\columnwidth]{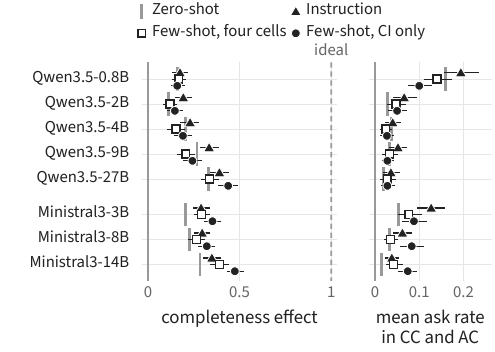}%
  }{%
    \fbox{\parbox[c][0.55\columnwidth][c]{0.95\columnwidth}{\centering Prompting figure placeholder}}%
  }
  \caption{Effect of the three prompts on each of the eight models (test split, all routes). Left: completeness effect, whose ideal is 1 (dashed line); right: mean ask rate in the two complete cells. Grey ticks mark the zero-shot model; lines show 95\% intervals. Prompts move most models only a little toward the ideal, and four-cell examples move two models away from it; the instruction also makes models ask more in the complete cells.}
  \label{fig:exp-prompt}
\end{figure}

\paragraph{Runs.}
We report the $379$ test and $188$ validation items of the main set; two Ministral3-14B runs on $\tau^2$-bench exceed its context window and are left out. %
The zero-shot rows are the main results on the same items.
These tables keep the scoring of the zero-shot evaluation; Tables~\ref{tab:exp-interventions} and~\ref{tab:exp-app-sft-all} rescore the prompting runs with the rule used for the fine-tuned models (Appendix~\ref{sec:exp-app-sft-eval}), which changes averages over the eight models by at most $0.001$. %
Figure~\ref{fig:exp-prompt} shows the effect of each prompt for each model.

Tables~\ref{tab:exp-app-prompt-diff-test} and~\ref{tab:exp-app-prompt-diff-val} give the paired differences from zero-shot on the test and validation splits. Tables~\ref{tab:exp-app-prompt-test1} and~\ref{tab:exp-app-prompt-test2} give all measures by model, prompt and route on the test split, and Tables~\ref{tab:exp-app-prompt-val1} and~\ref{tab:exp-app-prompt-val2} on the validation split.

\begin{table*}[!htbp]
\centering\scriptsize
\setlength{\tabcolsep}{3.2pt}
\begin{adjustbox}{max width=\textwidth}
\begin{tabular}{@{}llrrrrrrrrrr@{}}
\toprule
& & & \multicolumn{6}{c}{All routes} & \multicolumn{3}{c}{$\Delta_C$ by route} \\
\cmidrule(lr){4-9}\cmidrule(l){10-12}
Model & Prompt & Items & $p_{\mathrm{CC}}$ & $p_{\mathrm{AC}}$ & $p_{\mathrm{CI}}$ & $p_{\mathrm{AI}}$ & $\Delta_A$ & $\Delta_C$ & R1 & R2 & R3 \\
\midrule
Qwen3.5-0.8B & Instruction & 379 & 0.01 & 0.07 & 0.03 & 0.07 & 0.05\,{\tiny[0.01, 0.09]} & 0.01\,{\tiny[$-$0.03, 0.06]} & 0.05 & 0.02 & $-$0.03 \\
 & Few-shot, four cells & 379 & $-$0.02 & $-$0.01 & $-$0.03 & 0.01 & 0.03\,{\tiny[$-$0.01, 0.07]} & 0.01\,{\tiny[$-$0.04, 0.05]} & $-$0.03 & 0.04 & $-$0.03 \\
 & Few-shot, CI only & 379 & $-$0.08 & $-$0.03 & $-$0.07 & $-$0.04 & 0.04\,{\tiny[0.01, 0.08]} & 0.00\,{\tiny[$-$0.04, 0.04]} & 0.00 & $-$0.02 & 0.06 \\
\addlinespace[1pt]
Qwen3.5-2B & Instruction & 379 & 0.04 & 0.03 & 0.10 & 0.13 & 0.01\,{\tiny[$-$0.02, 0.04]} & 0.08\,{\tiny[0.04, 0.11]} & 0.05 & 0.11 & 0.03 \\
 & Few-shot, four cells & 379 & 0.01 & 0.02 & 0.02 & 0.03 & 0.01\,{\tiny[$-$0.01, 0.04]} & 0.01\,{\tiny[$-$0.02, 0.04]} & 0.03 & 0.01 & $-$0.02 \\
 & Few-shot, CI only & 379 & 0.02 & 0.03 & 0.06 & 0.04 & 0.00\,{\tiny[$-$0.03, 0.02]} & 0.03\,{\tiny[0.00, 0.06]} & 0.07 & 0.03 & 0.00 \\
\addlinespace[1pt]
Qwen3.5-4B & Instruction & 379 & 0.00 & 0.00 & 0.03 & 0.02 & 0.00\,{\tiny[$-$0.03, 0.03]} & 0.02\,{\tiny[$-$0.01, 0.06]} & $-$0.05 & 0.03 & 0.09 \\
 & Few-shot, four cells & 379 & 0.00 & $-$0.03 & $-$0.06 & $-$0.07 & $-$0.02\,{\tiny[$-$0.04, 0.01]} & $-$0.05\,{\tiny[$-$0.09, $-$0.01]} & $-$0.02 & $-$0.10 & 0.02 \\
 & Few-shot, CI only & 379 & $-$0.01 & $-$0.02 & $-$0.03 & $-$0.03 & 0.00\,{\tiny[$-$0.03, 0.02]} & $-$0.01\,{\tiny[$-$0.06, 0.02]} & 0.07 & $-$0.07 & 0.04 \\
\addlinespace[1pt]
Qwen3.5-9B & Instruction & 379 & 0.01 & 0.03 & 0.07 & 0.09 & 0.02\,{\tiny[$-$0.01, 0.05]} & 0.07\,{\tiny[0.03, 0.10]} & 0.10 & 0.07 & 0.03 \\
 & Few-shot, four cells & 379 & $-$0.01 & 0.01 & $-$0.07 & $-$0.06 & 0.02\,{\tiny[$-$0.01, 0.04]} & $-$0.06\,{\tiny[$-$0.10, $-$0.02]} & $-$0.03 & $-$0.09 & $-$0.03 \\
 & Few-shot, CI only & 379 & 0.00 & $-$0.01 & $-$0.04 & $-$0.02 & 0.01\,{\tiny[$-$0.02, 0.03]} & $-$0.03\,{\tiny[$-$0.07, 0.01]} & 0.04 & $-$0.05 & $-$0.02 \\
\addlinespace[1pt]
Qwen3.5-27B & Instruction & 379 & 0.02 & 0.02 & 0.07 & 0.07 & 0.00\,{\tiny[$-$0.03, 0.03]} & 0.06\,{\tiny[0.02, 0.09]} & 0.05 & 0.07 & 0.03 \\
 & Few-shot, four cells & 379 & 0.01 & 0.01 & 0.01 & 0.01 & 0.00\,{\tiny[$-$0.02, 0.02]} & 0.00\,{\tiny[$-$0.03, 0.04]} & 0.09 & $-$0.02 & $-$0.04 \\
 & Few-shot, CI only & 379 & 0.00 & 0.01 & 0.11 & 0.12 & 0.01\,{\tiny[$-$0.02, 0.04]} & 0.11\,{\tiny[0.06, 0.15]} & 0.23 & 0.10 & $-$0.01 \\
\addlinespace[1pt]
Ministral3-3B & Instruction & 379 & 0.07 & 0.08 & 0.16 & 0.16 & 0.00\,{\tiny[$-$0.03, 0.03]} & 0.08\,{\tiny[0.05, 0.12]} & 0.09 & 0.11 & 0.01 \\
 & Few-shot, four cells & 379 & 0.02 & 0.03 & 0.10 & 0.11 & 0.01\,{\tiny[$-$0.02, 0.04]} & 0.09\,{\tiny[0.04, 0.13]} & 0.10 & 0.10 & 0.02 \\
 & Few-shot, CI only & 379 & 0.03 & 0.04 & 0.18 & 0.18 & 0.01\,{\tiny[$-$0.02, 0.04]} & 0.14\,{\tiny[0.10, 0.19]} & 0.20 & 0.16 & 0.05 \\
\addlinespace[1pt]
Ministral3-8B & Instruction & 379 & 0.02 & 0.04 & 0.09 & 0.10 & 0.01\,{\tiny[$-$0.01, 0.03]} & 0.07\,{\tiny[0.04, 0.10]} & 0.09 & 0.07 & 0.04 \\
 & Few-shot, four cells & 379 & $-$0.01 & 0.01 & 0.03 & 0.04 & 0.01\,{\tiny[$-$0.01, 0.04]} & 0.04\,{\tiny[0.00, 0.07]} & 0.02 & 0.04 & 0.07 \\
 & Few-shot, CI only & 379 & 0.04 & 0.06 & 0.14 & 0.14 & 0.01\,{\tiny[$-$0.02, 0.04]} & 0.09\,{\tiny[0.05, 0.13]} & 0.12 & 0.08 & 0.08 \\
\addlinespace[1pt]
Ministral3-14B & Instruction & 379 & 0.02 & 0.03 & 0.10 & 0.08 & 0.00\,{\tiny[$-$0.03, 0.02]} & 0.07\,{\tiny[0.03, 0.10]} & 0.06 & 0.07 & 0.06 \\
 & Few-shot, four cells & 379 & 0.02 & 0.04 & 0.13 & 0.14 & 0.01\,{\tiny[$-$0.01, 0.04]} & 0.11\,{\tiny[0.07, 0.15]} & 0.19 & 0.10 & 0.02 \\
 & Few-shot, CI only & 379 & 0.05 & 0.07 & 0.26 & 0.24 & 0.00\,{\tiny[$-$0.03, 0.03]} & 0.19\,{\tiny[0.14, 0.23]} & 0.30 & 0.18 & 0.09 \\
\bottomrule
\end{tabular}
\end{adjustbox}
\caption{Prompt minus zero-shot on the test split: paired differences on the same items, with 95\% paired intervals for the two effects. R1--R3: change of the completeness effect within each route. Intervals are rounded.}
\label{tab:exp-app-prompt-diff-test}
\end{table*}

\begin{table*}[!htbp]
\centering\scriptsize
\setlength{\tabcolsep}{3.2pt}
\begin{adjustbox}{max width=\textwidth}
\begin{tabular}{@{}llrrrrrrrrrr@{}}
\toprule
& & & \multicolumn{6}{c}{All routes} & \multicolumn{3}{c}{$\Delta_C$ by route} \\
\cmidrule(lr){4-9}\cmidrule(l){10-12}
Model & Prompt & Items & $p_{\mathrm{CC}}$ & $p_{\mathrm{AC}}$ & $p_{\mathrm{CI}}$ & $p_{\mathrm{AI}}$ & $\Delta_A$ & $\Delta_C$ & R1 & R2 & R3 \\
\midrule
Qwen3.5-0.8B & Instruction & 188 & 0.07 & 0.13 & 0.07 & 0.14 & 0.07\,{\tiny[0.01, 0.12]} & 0.01\,{\tiny[$-$0.06, 0.07]} & 0.00 & 0.06 & $-$0.15 \\
 & Few-shot, four cells & 188 & $-$0.04 & 0.02 & $-$0.07 & $-$0.01 & 0.06\,{\tiny[0.01, 0.12]} & $-$0.03\,{\tiny[$-$0.09, 0.03]} & 0.00 & $-$0.01 & $-$0.12 \\
 & Few-shot, CI only & 188 & $-$0.06 & $-$0.03 & $-$0.09 & $-$0.04 & 0.04\,{\tiny[$-$0.02, 0.11]} & $-$0.02\,{\tiny[$-$0.08, 0.04]} & 0.03 & $-$0.02 & $-$0.04 \\
\addlinespace[1pt]
Qwen3.5-2B & Instruction & 188 & 0.03 & 0.04 & 0.09 & 0.07 & 0.00\,{\tiny[$-$0.04, 0.03]} & 0.05\,{\tiny[0.01, 0.08]} & 0.17 & 0.05 & $-$0.10 \\
 & Few-shot, four cells & 188 & 0.02 & 0.00 & 0.04 & 0.02 & $-$0.02\,{\tiny[$-$0.06, 0.02]} & 0.02\,{\tiny[$-$0.01, 0.06]} & 0.11 & 0.02 & $-$0.08 \\
 & Few-shot, CI only & 188 & 0.01 & 0.01 & 0.03 & 0.05 & 0.01\,{\tiny[$-$0.03, 0.04]} & 0.03\,{\tiny[0.00, 0.07]} & 0.12 & 0.02 & $-$0.02 \\
\addlinespace[1pt]
Qwen3.5-4B & Instruction & 188 & 0.02 & 0.02 & $-$0.03 & 0.00 & 0.01\,{\tiny[$-$0.03, 0.06]} & $-$0.04\,{\tiny[$-$0.08, 0.01]} & $-$0.04 & $-$0.01 & $-$0.09 \\
 & Few-shot, four cells & 188 & 0.01 & $-$0.01 & $-$0.08 & $-$0.05 & 0.01\,{\tiny[$-$0.03, 0.04]} & $-$0.06\,{\tiny[$-$0.10, $-$0.03]} & $-$0.04 & $-$0.05 & $-$0.14 \\
 & Few-shot, CI only & 188 & 0.01 & $-$0.01 & $-$0.06 & $-$0.02 & 0.01\,{\tiny[$-$0.03, 0.05]} & $-$0.04\,{\tiny[$-$0.08, 0.00]} & 0.01 & $-$0.06 & $-$0.04 \\
\addlinespace[1pt]
Qwen3.5-9B & Instruction & 188 & 0.02 & 0.03 & 0.12 & 0.09 & $-$0.01\,{\tiny[$-$0.05, 0.03]} & 0.08\,{\tiny[0.03, 0.14]} & 0.11 & 0.09 & 0.03 \\
 & Few-shot, four cells & 188 & $-$0.01 & 0.01 & $-$0.04 & $-$0.07 & 0.00\,{\tiny[$-$0.03, 0.03]} & $-$0.06\,{\tiny[$-$0.10, $-$0.01]} & $-$0.10 & $-$0.04 & $-$0.04 \\
 & Few-shot, CI only & 188 & 0.01 & 0.00 & 0.04 & $-$0.01 & $-$0.03\,{\tiny[$-$0.06, 0.00]} & 0.01\,{\tiny[$-$0.03, 0.05]} & $-$0.01 & 0.01 & 0.02 \\
\addlinespace[1pt]
Qwen3.5-27B & Instruction & 188 & 0.02 & 0.03 & 0.10 & 0.07 & $-$0.01\,{\tiny[$-$0.05, 0.04]} & 0.06\,{\tiny[0.02, 0.10]} & 0.11 & 0.05 & 0.03 \\
 & Few-shot, four cells & 188 & 0.01 & 0.03 & 0.09 & 0.07 & 0.00\,{\tiny[$-$0.04, 0.04]} & 0.07\,{\tiny[0.02, 0.12]} & 0.16 & 0.04 & 0.04 \\
 & Few-shot, CI only & 188 & 0.02 & 0.02 & 0.17 & 0.15 & $-$0.01\,{\tiny[$-$0.04, 0.03]} & 0.15\,{\tiny[0.09, 0.20]} & 0.23 & 0.10 & 0.21 \\
\addlinespace[1pt]
Ministral3-3B & Instruction & 188 & 0.05 & 0.07 & 0.16 & 0.15 & 0.01\,{\tiny[$-$0.03, 0.04]} & 0.09\,{\tiny[0.05, 0.15]} & 0.09 & 0.12 & 0.02 \\
 & Few-shot, four cells & 188 & 0.01 & 0.04 & 0.11 & 0.11 & 0.01\,{\tiny[$-$0.03, 0.06]} & 0.09\,{\tiny[0.03, 0.14]} & 0.14 & 0.08 & 0.04 \\
 & Few-shot, CI only & 188 & 0.05 & 0.07 & 0.22 & 0.22 & 0.01\,{\tiny[$-$0.03, 0.05]} & 0.16\,{\tiny[0.08, 0.22]} & 0.20 & 0.19 & 0.01 \\
\addlinespace[1pt]
Ministral3-8B & Instruction & 188 & 0.05 & 0.03 & 0.06 & 0.06 & $-$0.01\,{\tiny[$-$0.05, 0.03]} & 0.02\,{\tiny[$-$0.02, 0.06]} & $-$0.05 & 0.03 & 0.06 \\
 & Few-shot, four cells & 188 & 0.01 & $-$0.01 & 0.02 & 0.03 & 0.00\,{\tiny[$-$0.04, 0.04]} & 0.02\,{\tiny[$-$0.02, 0.07]} & $-$0.03 & 0.01 & 0.12 \\
 & Few-shot, CI only & 188 & 0.05 & 0.04 & 0.17 & 0.15 & $-$0.02\,{\tiny[$-$0.06, 0.03]} & 0.11\,{\tiny[0.06, 0.17]} & 0.06 & 0.13 & 0.12 \\
\addlinespace[1pt]
Ministral3-14B & Instruction & 188 & 0.01 & 0.02 & 0.07 & 0.04 & $-$0.01\,{\tiny[$-$0.05, 0.02]} & 0.04\,{\tiny[0.00, 0.08]} & $-$0.03 & 0.08 & $-$0.01 \\
 & Few-shot, four cells & 188 & 0.02 & 0.03 & 0.10 & 0.11 & 0.01\,{\tiny[$-$0.03, 0.04]} & 0.08\,{\tiny[0.03, 0.13]} & 0.12 & 0.10 & $-$0.03 \\
 & Few-shot, CI only & 188 & 0.04 & 0.11 & 0.20 & 0.20 & 0.04\,{\tiny[$-$0.01, 0.07]} & 0.13\,{\tiny[0.06, 0.20]} & 0.21 & 0.16 & $-$0.04 \\
\bottomrule
\end{tabular}
\end{adjustbox}
\caption{Prompt minus zero-shot on the val split: paired differences on the same items, with 95\% paired intervals for the two effects. R1--R3: change of the completeness effect within each route. Intervals are rounded.}
\label{tab:exp-app-prompt-diff-val}
\end{table*}

\begin{table*}[p]
\centering\scriptsize
\setlength{\tabcolsep}{3.5pt}
\begin{adjustbox}{max width=\textwidth}
\begin{tabular}{@{}llrrrrrrrrr@{}}
\toprule
Model & Condition & Items & $p_{\mathrm{CC}}$ & $p_{\mathrm{AC}}$ & $p_{\mathrm{CI}}$ & $p_{\mathrm{AI}}$ & $\Delta_A$ & $\Delta_C$ & Guess & Bal.\ acc. \\
\midrule
\multicolumn{11}{@{}l}{\textit{All routes}} \\
Qwen3.5-0.8B & Zero-shot & 379 & 0.16 & 0.16 & 0.33 & 0.31 & $-$0.01\,{\tiny[$-$0.04, 0.02]} & 0.16\,{\tiny[0.12, 0.20]} & 0.48 & 0.45 \\
 & Instruction & 379 & 0.16 & 0.23 & 0.36 & 0.38 & 0.04\,{\tiny[0.01, 0.08]} & 0.17\,{\tiny[0.13, 0.22]} & 0.41 & 0.45 \\
 & Few-shot, four cells & 379 & 0.13 & 0.15 & 0.30 & 0.32 & 0.02\,{\tiny[$-$0.01, 0.05]} & 0.17\,{\tiny[0.13, 0.21]} & 0.53 & 0.48 \\
 & Few-shot, CI only & 379 & 0.07 & 0.13 & 0.26 & 0.26 & 0.03\,{\tiny[0.00, 0.06]} & 0.16\,{\tiny[0.13, 0.20]} & 0.57 & 0.47 \\
\addlinespace[1pt]
Qwen3.5-2B & Zero-shot & 379 & 0.03 & 0.03 & 0.14 & 0.14 & 0.00\,{\tiny[$-$0.02, 0.01]} & 0.11\,{\tiny[0.07, 0.16]} & 0.74 & 0.49 \\
 & Instruction & 379 & 0.07 & 0.06 & 0.24 & 0.27 & 0.01\,{\tiny[$-$0.01, 0.04]} & 0.19\,{\tiny[0.14, 0.24]} & 0.64 & 0.52 \\
 & Few-shot, four cells & 379 & 0.04 & 0.05 & 0.17 & 0.17 & 0.01\,{\tiny[$-$0.01, 0.03]} & 0.12\,{\tiny[0.08, 0.16]} & 0.70 & 0.49 \\
 & Few-shot, CI only & 379 & 0.04 & 0.06 & 0.21 & 0.19 & $-$0.01\,{\tiny[$-$0.03, 0.01]} & 0.15\,{\tiny[0.10, 0.19]} & 0.68 & 0.51 \\
\addlinespace[1pt]
Qwen3.5-4B & Zero-shot & 379 & 0.03 & 0.04 & 0.24 & 0.25 & 0.01\,{\tiny[$-$0.01, 0.03]} & 0.21\,{\tiny[0.16, 0.25]} & 0.66 & 0.53 \\
 & Instruction & 379 & 0.03 & 0.05 & 0.26 & 0.27 & 0.01\,{\tiny[$-$0.01, 0.04]} & 0.23\,{\tiny[0.18, 0.28]} & 0.65 & 0.54 \\
 & Few-shot, four cells & 379 & 0.03 & 0.02 & 0.17 & 0.18 & 0.00\,{\tiny[$-$0.02, 0.01]} & 0.15\,{\tiny[0.11, 0.20]} & 0.73 & 0.51 \\
 & Few-shot, CI only & 379 & 0.02 & 0.03 & 0.21 & 0.23 & 0.01\,{\tiny[$-$0.01, 0.03]} & 0.19\,{\tiny[0.14, 0.24]} & 0.69 & 0.53 \\
\addlinespace[1pt]
Qwen3.5-9B & Zero-shot & 379 & 0.03 & 0.03 & 0.30 & 0.30 & 0.00\,{\tiny[$-$0.02, 0.02]} & 0.27\,{\tiny[0.22, 0.32]} & 0.62 & 0.56 \\
 & Instruction & 379 & 0.04 & 0.06 & 0.38 & 0.40 & 0.02\,{\tiny[$-$0.01, 0.05]} & 0.33\,{\tiny[0.28, 0.39]} & 0.54 & 0.59 \\
 & Few-shot, four cells & 379 & 0.02 & 0.04 & 0.23 & 0.25 & 0.02\,{\tiny[0.00, 0.03]} & 0.21\,{\tiny[0.16, 0.26]} & 0.68 & 0.54 \\
 & Few-shot, CI only & 379 & 0.03 & 0.02 & 0.26 & 0.28 & 0.01\,{\tiny[$-$0.01, 0.03]} & 0.24\,{\tiny[0.19, 0.29]} & 0.64 & 0.55 \\
\addlinespace[1pt]
Qwen3.5-27B & Zero-shot & 379 & 0.02 & 0.02 & 0.36 & 0.35 & $-$0.01\,{\tiny[$-$0.02, 0.01]} & 0.33\,{\tiny[0.28, 0.39]} & 0.56 & 0.61 \\
 & Instruction & 379 & 0.04 & 0.03 & 0.43 & 0.42 & $-$0.01\,{\tiny[$-$0.03, 0.01]} & 0.39\,{\tiny[0.34, 0.45]} & 0.49 & 0.63 \\
 & Few-shot, four cells & 379 & 0.03 & 0.03 & 0.37 & 0.36 & $-$0.01\,{\tiny[$-$0.03, 0.01]} & 0.34\,{\tiny[0.29, 0.39]} & 0.57 & 0.61 \\
 & Few-shot, CI only & 379 & 0.03 & 0.03 & 0.46 & 0.47 & 0.00\,{\tiny[$-$0.02, 0.02]} & 0.44\,{\tiny[0.38, 0.49]} & 0.46 & 0.65 \\
\addlinespace[1pt]
Ministral3-3B & Zero-shot & 379 & 0.05 & 0.06 & 0.26 & 0.26 & 0.01\,{\tiny[$-$0.01, 0.03]} & 0.21\,{\tiny[0.16, 0.25]} & 0.58 & 0.50 \\
 & Instruction & 379 & 0.12 & 0.14 & 0.41 & 0.42 & 0.01\,{\tiny[$-$0.01, 0.04]} & 0.29\,{\tiny[0.25, 0.34]} & 0.41 & 0.54 \\
 & Few-shot, four cells & 379 & 0.06 & 0.09 & 0.36 & 0.38 & 0.02\,{\tiny[$-$0.01, 0.05]} & 0.29\,{\tiny[0.25, 0.34]} & 0.47 & 0.55 \\
 & Few-shot, CI only & 379 & 0.08 & 0.10 & 0.43 & 0.45 & 0.02\,{\tiny[$-$0.01, 0.04]} & 0.35\,{\tiny[0.31, 0.40]} & 0.36 & 0.55 \\
\addlinespace[1pt]
Ministral3-8B & Zero-shot & 379 & 0.04 & 0.03 & 0.27 & 0.25 & $-$0.02\,{\tiny[$-$0.04, 0.00]} & 0.23\,{\tiny[0.18, 0.27]} & 0.53 & 0.53 \\
 & Instruction & 379 & 0.06 & 0.07 & 0.37 & 0.35 & $-$0.01\,{\tiny[$-$0.03, 0.02]} & 0.30\,{\tiny[0.25, 0.34]} & 0.43 & 0.56 \\
 & Few-shot, four cells & 379 & 0.03 & 0.04 & 0.31 & 0.29 & 0.00\,{\tiny[$-$0.02, 0.02]} & 0.27\,{\tiny[0.22, 0.31]} & 0.52 & 0.55 \\
 & Few-shot, CI only & 379 & 0.08 & 0.08 & 0.41 & 0.39 & $-$0.01\,{\tiny[$-$0.03, 0.02]} & 0.32\,{\tiny[0.27, 0.37]} & 0.42 & 0.56 \\
\addlinespace[1pt]
Ministral3-14B & Zero-shot & 379 & 0.02 & 0.01 & 0.30 & 0.29 & $-$0.01\,{\tiny[$-$0.02, 0.01]} & 0.28\,{\tiny[0.24, 0.33]} & 0.54 & 0.56 \\
 & Instruction & 379 & 0.03 & 0.04 & 0.40 & 0.37 & $-$0.01\,{\tiny[$-$0.03, 0.01]} & 0.35\,{\tiny[0.30, 0.40]} & 0.46 & 0.60 \\
 & Few-shot, four cells & 379 & 0.03 & 0.05 & 0.44 & 0.43 & 0.01\,{\tiny[$-$0.01, 0.03]} & 0.39\,{\tiny[0.34, 0.44]} & 0.43 & 0.60 \\
 & Few-shot, CI only & 379 & 0.07 & 0.08 & 0.56 & 0.53 & $-$0.01\,{\tiny[$-$0.03, 0.01]} & 0.47\,{\tiny[0.43, 0.52]} & 0.32 & 0.62 \\
\addlinespace[1pt]
\multicolumn{11}{@{}l}{\textit{Route~1}} \\
Qwen3.5-0.8B & Zero-shot & 88 & 0.16 & 0.08 & 0.27 & 0.22 & $-$0.07\,{\tiny[$-$0.13, $-$0.01]} & 0.12\,{\tiny[0.06, 0.19]} & 0.58 & 0.50 \\
 & Instruction & 88 & 0.19 & 0.20 & 0.39 & 0.36 & $-$0.01\,{\tiny[$-$0.08, 0.06]} & 0.18\,{\tiny[0.09, 0.27]} & 0.43 & 0.47 \\
 & Few-shot, four cells & 88 & 0.18 & 0.14 & 0.25 & 0.25 & $-$0.02\,{\tiny[$-$0.10, 0.05]} & 0.09\,{\tiny[0.02, 0.16]} & 0.65 & 0.48 \\
 & Few-shot, CI only & 88 & 0.10 & 0.11 & 0.24 & 0.23 & 0.00\,{\tiny[$-$0.07, 0.07]} & 0.12\,{\tiny[0.07, 0.19]} & 0.62 & 0.48 \\
\addlinespace[1pt]
Qwen3.5-2B & Zero-shot & 88 & 0.00 & 0.00 & 0.07 & 0.07 & 0.00\,{\tiny[$-$0.03, 0.02]} & 0.07\,{\tiny[0.03, 0.11]} & 0.86 & 0.53 \\
 & Instruction & 88 & 0.04 & 0.01 & 0.12 & 0.17 & 0.01\,{\tiny[$-$0.04, 0.06]} & 0.12\,{\tiny[0.07, 0.18]} & 0.78 & 0.55 \\
 & Few-shot, four cells & 88 & 0.01 & 0.00 & 0.09 & 0.12 & 0.01\,{\tiny[$-$0.03, 0.05]} & 0.10\,{\tiny[0.05, 0.16]} & 0.78 & 0.55 \\
 & Few-shot, CI only & 88 & 0.03 & 0.01 & 0.16 & 0.16 & $-$0.01\,{\tiny[$-$0.06, 0.04]} & 0.14\,{\tiny[0.07, 0.20]} & 0.72 & 0.56 \\
\addlinespace[1pt]
Qwen3.5-4B & Zero-shot & 88 & 0.01 & 0.03 & 0.16 & 0.16 & 0.01\,{\tiny[$-$0.03, 0.06]} & 0.14\,{\tiny[0.07, 0.20]} & 0.65 & 0.54 \\
 & Instruction & 88 & 0.03 & 0.01 & 0.10 & 0.11 & $-$0.01\,{\tiny[$-$0.04, 0.03]} & 0.09\,{\tiny[0.03, 0.15]} & 0.70 & 0.51 \\
 & Few-shot, four cells & 88 & 0.01 & 0.02 & 0.09 & 0.18 & 0.05\,{\tiny[0.01, 0.10]} & 0.12\,{\tiny[0.06, 0.18]} & 0.67 & 0.54 \\
 & Few-shot, CI only & 88 & 0.03 & 0.04 & 0.24 & 0.26 & 0.02\,{\tiny[$-$0.03, 0.07]} & 0.21\,{\tiny[0.12, 0.29]} & 0.57 & 0.60 \\
\addlinespace[1pt]
Qwen3.5-9B & Zero-shot & 88 & 0.01 & 0.03 & 0.23 & 0.20 & 0.00\,{\tiny[$-$0.04, 0.04]} & 0.19\,{\tiny[0.11, 0.28]} & 0.65 & 0.55 \\
 & Instruction & 88 & 0.04 & 0.04 & 0.32 & 0.35 & 0.02\,{\tiny[$-$0.04, 0.08]} & 0.29\,{\tiny[0.22, 0.36]} & 0.55 & 0.60 \\
 & Few-shot, four cells & 88 & 0.00 & 0.02 & 0.16 & 0.19 & 0.03\,{\tiny[$-$0.01, 0.06]} & 0.17\,{\tiny[0.09, 0.24]} & 0.67 & 0.54 \\
 & Few-shot, CI only & 88 & 0.01 & 0.02 & 0.24 & 0.26 & 0.02\,{\tiny[$-$0.02, 0.06]} & 0.23\,{\tiny[0.15, 0.32]} & 0.58 & 0.60 \\
\addlinespace[1pt]
Qwen3.5-27B & Zero-shot & 88 & 0.03 & 0.01 & 0.22 & 0.17 & $-$0.03\,{\tiny[$-$0.07, 0.00]} & 0.17\,{\tiny[0.10, 0.25]} & 0.71 & 0.56 \\
 & Instruction & 88 & 0.07 & 0.04 & 0.26 & 0.29 & 0.01\,{\tiny[$-$0.04, 0.05]} & 0.22\,{\tiny[0.14, 0.31]} & 0.60 & 0.59 \\
 & Few-shot, four cells & 88 & 0.03 & 0.03 & 0.28 & 0.29 & 0.01\,{\tiny[$-$0.03, 0.04]} & 0.26\,{\tiny[0.17, 0.35]} & 0.62 & 0.60 \\
 & Few-shot, CI only & 88 & 0.07 & 0.04 & 0.46 & 0.46 & $-$0.01\,{\tiny[$-$0.05, 0.03]} & 0.40\,{\tiny[0.29, 0.49]} & 0.45 & 0.67 \\
\addlinespace[1pt]
Ministral3-3B & Zero-shot & 88 & 0.09 & 0.04 & 0.28 & 0.29 & $-$0.02\,{\tiny[$-$0.07, 0.04]} & 0.22\,{\tiny[0.15, 0.30]} & 0.56 & 0.54 \\
 & Instruction & 88 & 0.18 & 0.19 & 0.51 & 0.48 & $-$0.01\,{\tiny[$-$0.07, 0.05]} & 0.31\,{\tiny[0.20, 0.41]} & 0.33 & 0.55 \\
 & Few-shot, four cells & 88 & 0.09 & 0.08 & 0.43 & 0.39 & $-$0.03\,{\tiny[$-$0.09, 0.03]} & 0.32\,{\tiny[0.24, 0.41]} & 0.43 & 0.60 \\
 & Few-shot, CI only & 88 & 0.12 & 0.10 & 0.53 & 0.53 & $-$0.01\,{\tiny[$-$0.06, 0.03]} & 0.42\,{\tiny[0.32, 0.52]} & 0.27 & 0.61 \\
\addlinespace[1pt]
Ministral3-8B & Zero-shot & 88 & 0.07 & 0.07 & 0.28 & 0.23 & $-$0.03\,{\tiny[$-$0.06, 0.01]} & 0.19\,{\tiny[0.10, 0.28]} & 0.48 & 0.54 \\
 & Instruction & 88 & 0.11 & 0.15 & 0.42 & 0.39 & 0.00\,{\tiny[$-$0.04, 0.04]} & 0.27\,{\tiny[0.17, 0.37]} & 0.37 & 0.58 \\
 & Few-shot, four cells & 88 & 0.04 & 0.09 & 0.28 & 0.26 & 0.01\,{\tiny[$-$0.03, 0.06]} & 0.20\,{\tiny[0.11, 0.31]} & 0.53 & 0.55 \\
 & Few-shot, CI only & 88 & 0.20 & 0.18 & 0.51 & 0.50 & $-$0.02\,{\tiny[$-$0.07, 0.03]} & 0.31\,{\tiny[0.21, 0.41]} & 0.34 & 0.59 \\
\addlinespace[1pt]
Ministral3-14B & Zero-shot & 88 & 0.04 & 0.03 & 0.20 & 0.19 & $-$0.01\,{\tiny[$-$0.06, 0.03]} & 0.16\,{\tiny[0.09, 0.23]} & 0.60 & 0.51 \\
 & Instruction & 88 & 0.06 & 0.09 & 0.31 & 0.28 & 0.01\,{\tiny[$-$0.06, 0.07]} & 0.22\,{\tiny[0.15, 0.29]} & 0.50 & 0.56 \\
 & Few-shot, four cells & 88 & 0.04 & 0.10 & 0.43 & 0.42 & 0.02\,{\tiny[$-$0.04, 0.09]} & 0.35\,{\tiny[0.26, 0.45]} & 0.41 & 0.60 \\
 & Few-shot, CI only & 88 & 0.16 & 0.20 & 0.66 & 0.62 & 0.01\,{\tiny[$-$0.06, 0.07]} & 0.46\,{\tiny[0.36, 0.56]} & 0.21 & 0.63 \\
\bottomrule
\end{tabular}
\end{adjustbox}
\caption{Prompting on the test split, all routes and Route~1. Columns as in Table~\ref{tab:exp-app-zs-all}; the zero-shot rows are the main results restricted to the same items.}
\label{tab:exp-app-prompt-test1}
\end{table*}

\begin{table*}[p]
\centering\scriptsize
\setlength{\tabcolsep}{3.5pt}
\begin{adjustbox}{max width=\textwidth}
\begin{tabular}{@{}llrrrrrrrrr@{}}
\toprule
Model & Condition & Items & $p_{\mathrm{CC}}$ & $p_{\mathrm{AC}}$ & $p_{\mathrm{CI}}$ & $p_{\mathrm{AI}}$ & $\Delta_A$ & $\Delta_C$ & Guess & Bal.\ acc. \\
\midrule
\multicolumn{11}{@{}l}{\textit{Route~2}} \\
Qwen3.5-0.8B & Zero-shot & 214 & 0.12 & 0.15 & 0.26 & 0.27 & 0.02\,{\tiny[$-$0.02, 0.05]} & 0.13\,{\tiny[0.09, 0.18]} & 0.48 & 0.41 \\
 & Instruction & 214 & 0.14 & 0.21 & 0.30 & 0.34 & 0.06\,{\tiny[0.01, 0.10]} & 0.15\,{\tiny[0.10, 0.20]} & 0.41 & 0.42 \\
 & Few-shot, four cells & 214 & 0.09 & 0.11 & 0.25 & 0.29 & 0.03\,{\tiny[$-$0.01, 0.06]} & 0.17\,{\tiny[0.12, 0.22]} & 0.52 & 0.47 \\
 & Few-shot, CI only & 214 & 0.04 & 0.08 & 0.15 & 0.19 & 0.04\,{\tiny[0.01, 0.07]} & 0.11\,{\tiny[0.07, 0.15]} & 0.62 & 0.44 \\
\addlinespace[1pt]
Qwen3.5-2B & Zero-shot & 214 & 0.01 & 0.00 & 0.01 & 0.03 & 0.01\,{\tiny[$-$0.01, 0.02]} & 0.02\,{\tiny[0.01, 0.04]} & 0.84 & 0.42 \\
 & Instruction & 214 & 0.05 & 0.06 & 0.16 & 0.20 & 0.02\,{\tiny[$-$0.01, 0.05]} & 0.13\,{\tiny[0.08, 0.17]} & 0.70 & 0.47 \\
 & Few-shot, four cells & 214 & 0.01 & 0.01 & 0.03 & 0.05 & 0.01\,{\tiny[0.00, 0.03]} & 0.03\,{\tiny[0.01, 0.05]} & 0.82 & 0.43 \\
 & Few-shot, CI only & 214 & 0.01 & 0.02 & 0.06 & 0.07 & 0.01\,{\tiny[$-$0.01, 0.03]} & 0.05\,{\tiny[0.03, 0.08]} & 0.80 & 0.44 \\
\addlinespace[1pt]
Qwen3.5-4B & Zero-shot & 214 & 0.02 & 0.03 & 0.13 & 0.16 & 0.02\,{\tiny[$-$0.01, 0.04]} & 0.12\,{\tiny[0.08, 0.16]} & 0.78 & 0.48 \\
 & Instruction & 214 & 0.02 & 0.05 & 0.17 & 0.19 & 0.02\,{\tiny[$-$0.01, 0.05]} & 0.14\,{\tiny[0.10, 0.20]} & 0.76 & 0.49 \\
 & Few-shot, four cells & 214 & 0.00 & 0.00 & 0.02 & 0.02 & 0.00\,{\tiny[$-$0.01, 0.01]} & 0.02\,{\tiny[0.01, 0.04]} & 0.91 & 0.43 \\
 & Few-shot, CI only & 214 & 0.00 & 0.01 & 0.04 & 0.06 & 0.01\,{\tiny[$-$0.01, 0.03]} & 0.04\,{\tiny[0.02, 0.07]} & 0.89 & 0.45 \\
\addlinespace[1pt]
Qwen3.5-9B & Zero-shot & 214 & 0.01 & 0.01 & 0.17 & 0.21 & 0.02\,{\tiny[$-$0.01, 0.04]} & 0.17\,{\tiny[0.12, 0.23]} & 0.75 & 0.52 \\
 & Instruction & 214 & 0.01 & 0.03 & 0.25 & 0.28 & 0.02\,{\tiny[$-$0.01, 0.06]} & 0.24\,{\tiny[0.18, 0.29]} & 0.67 & 0.54 \\
 & Few-shot, four cells & 214 & 0.00 & 0.01 & 0.10 & 0.08 & 0.00\,{\tiny[$-$0.02, 0.02]} & 0.08\,{\tiny[0.05, 0.12]} & 0.85 & 0.47 \\
 & Few-shot, CI only & 214 & 0.01 & 0.00 & 0.11 & 0.14 & 0.01\,{\tiny[$-$0.01, 0.03]} & 0.12\,{\tiny[0.08, 0.17]} & 0.81 & 0.49 \\
\addlinespace[1pt]
Qwen3.5-27B & Zero-shot & 214 & 0.00 & 0.01 & 0.31 & 0.30 & 0.00\,{\tiny[$-$0.03, 0.02]} & 0.30\,{\tiny[0.24, 0.37]} & 0.61 & 0.58 \\
 & Instruction & 214 & 0.01 & 0.02 & 0.39 & 0.38 & 0.00\,{\tiny[$-$0.03, 0.03]} & 0.37\,{\tiny[0.30, 0.44]} & 0.53 & 0.61 \\
 & Few-shot, four cells & 214 & 0.00 & 0.00 & 0.30 & 0.27 & $-$0.01\,{\tiny[$-$0.04, 0.01]} & 0.28\,{\tiny[0.23, 0.35]} & 0.65 & 0.58 \\
 & Few-shot, CI only & 214 & 0.00 & 0.00 & 0.40 & 0.40 & 0.00\,{\tiny[$-$0.03, 0.03]} & 0.40\,{\tiny[0.34, 0.47]} & 0.53 & 0.62 \\
\addlinespace[1pt]
Ministral3-3B & Zero-shot & 214 & 0.03 & 0.07 & 0.24 & 0.24 & 0.02\,{\tiny[0.00, 0.04]} & 0.19\,{\tiny[0.14, 0.24]} & 0.59 & 0.49 \\
 & Instruction & 214 & 0.09 & 0.12 & 0.38 & 0.42 & 0.03\,{\tiny[0.00, 0.07]} & 0.30\,{\tiny[0.24, 0.36]} & 0.40 & 0.55 \\
 & Few-shot, four cells & 214 & 0.04 & 0.08 & 0.33 & 0.37 & 0.04\,{\tiny[0.01, 0.08]} & 0.29\,{\tiny[0.23, 0.35]} & 0.46 & 0.54 \\
 & Few-shot, CI only & 214 & 0.05 & 0.10 & 0.40 & 0.44 & 0.05\,{\tiny[0.01, 0.08]} & 0.35\,{\tiny[0.28, 0.41]} & 0.34 & 0.53 \\
\addlinespace[1pt]
Ministral3-8B & Zero-shot & 214 & 0.01 & 0.01 & 0.26 & 0.23 & $-$0.01\,{\tiny[$-$0.04, 0.01]} & 0.23\,{\tiny[0.18, 0.29]} & 0.52 & 0.53 \\
 & Instruction & 214 & 0.03 & 0.04 & 0.35 & 0.33 & 0.00\,{\tiny[$-$0.03, 0.03]} & 0.30\,{\tiny[0.24, 0.37]} & 0.40 & 0.55 \\
 & Few-shot, four cells & 214 & 0.01 & 0.01 & 0.30 & 0.26 & $-$0.02\,{\tiny[$-$0.05, 0.01]} & 0.27\,{\tiny[0.21, 0.33]} & 0.51 & 0.53 \\
 & Few-shot, CI only & 214 & 0.02 & 0.05 & 0.37 & 0.33 & $-$0.01\,{\tiny[$-$0.04, 0.02]} & 0.32\,{\tiny[0.25, 0.38]} & 0.42 & 0.54 \\
\addlinespace[1pt]
Ministral3-14B & Zero-shot & 214 & 0.01 & 0.01 & 0.35 & 0.33 & $-$0.01\,{\tiny[$-$0.04, 0.01]} & 0.33\,{\tiny[0.27, 0.40]} & 0.49 & 0.57 \\
 & Instruction & 214 & 0.02 & 0.03 & 0.44 & 0.41 & $-$0.01\,{\tiny[$-$0.04, 0.02]} & 0.40\,{\tiny[0.34, 0.47]} & 0.43 & 0.60 \\
 & Few-shot, four cells & 214 & 0.01 & 0.01 & 0.44 & 0.44 & 0.00\,{\tiny[$-$0.02, 0.03]} & 0.43\,{\tiny[0.37, 0.51]} & 0.40 & 0.60 \\
 & Few-shot, CI only & 214 & 0.03 & 0.05 & 0.56 & 0.54 & $-$0.01\,{\tiny[$-$0.04, 0.03]} & 0.51\,{\tiny[0.45, 0.58]} & 0.29 & 0.63 \\
\addlinespace[1pt]
\multicolumn{11}{@{}l}{\textit{Route~3}} \\
Qwen3.5-0.8B & Zero-shot & 77 & 0.26 & 0.29 & 0.58 & 0.52 & $-$0.02\,{\tiny[$-$0.09, 0.06]} & 0.28\,{\tiny[0.17, 0.38]} & 0.36 & 0.53 \\
 & Instruction & 77 & 0.20 & 0.29 & 0.47 & 0.51 & 0.06\,{\tiny[$-$0.05, 0.17]} & 0.25\,{\tiny[0.15, 0.33]} & 0.41 & 0.49 \\
 & Few-shot, four cells & 77 & 0.18 & 0.27 & 0.48 & 0.47 & 0.04\,{\tiny[$-$0.03, 0.10]} & 0.25\,{\tiny[0.13, 0.35]} & 0.42 & 0.52 \\
 & Few-shot, CI only & 77 & 0.12 & 0.27 & 0.56 & 0.51 & 0.05\,{\tiny[$-$0.02, 0.12]} & 0.34\,{\tiny[0.24, 0.42]} & 0.38 & 0.55 \\
\addlinespace[1pt]
Qwen3.5-2B & Zero-shot & 77 & 0.13 & 0.14 & 0.60 & 0.53 & $-$0.03\,{\tiny[$-$0.09, 0.03]} & 0.42\,{\tiny[0.27, 0.56]} & 0.30 & 0.62 \\
 & Instruction & 77 & 0.16 & 0.13 & 0.60 & 0.60 & $-$0.01\,{\tiny[$-$0.07, 0.04]} & 0.46\,{\tiny[0.33, 0.57]} & 0.30 & 0.62 \\
 & Few-shot, four cells & 77 & 0.18 & 0.22 & 0.63 & 0.58 & $-$0.01\,{\tiny[$-$0.08, 0.07]} & 0.40\,{\tiny[0.29, 0.50]} & 0.28 & 0.61 \\
 & Few-shot, CI only & 77 & 0.17 & 0.21 & 0.68 & 0.55 & $-$0.04\,{\tiny[$-$0.10, 0.02]} & 0.42\,{\tiny[0.30, 0.53]} & 0.29 & 0.61 \\
\addlinespace[1pt]
Qwen3.5-4B & Zero-shot & 77 & 0.08 & 0.10 & 0.64 & 0.62 & 0.00\,{\tiny[$-$0.03, 0.04]} & 0.54\,{\tiny[0.41, 0.65]} & 0.32 & 0.67 \\
 & Instruction & 77 & 0.05 & 0.09 & 0.70 & 0.70 & 0.02\,{\tiny[$-$0.01, 0.06]} & 0.63\,{\tiny[0.51, 0.73]} & 0.27 & 0.73 \\
 & Few-shot, four cells & 77 & 0.13 & 0.07 & 0.69 & 0.62 & $-$0.07\,{\tiny[$-$0.12, $-$0.03]} & 0.56\,{\tiny[0.42, 0.67]} & 0.29 & 0.68 \\
 & Few-shot, CI only & 77 & 0.08 & 0.08 & 0.66 & 0.66 & 0.00\,{\tiny[$-$0.03, 0.03]} & 0.58\,{\tiny[0.45, 0.69]} & 0.30 & 0.69 \\
\addlinespace[1pt]
Qwen3.5-9B & Zero-shot & 77 & 0.12 & 0.08 & 0.75 & 0.69 & $-$0.05\,{\tiny[$-$0.11, 0.01]} & 0.62\,{\tiny[0.49, 0.72]} & 0.21 & 0.70 \\
 & Instruction & 77 & 0.12 & 0.16 & 0.79 & 0.79 & 0.02\,{\tiny[$-$0.03, 0.07]} & 0.65\,{\tiny[0.53, 0.76]} & 0.17 & 0.74 \\
 & Few-shot, four cells & 77 & 0.12 & 0.14 & 0.69 & 0.76 & 0.05\,{\tiny[0.00, 0.10]} & 0.59\,{\tiny[0.47, 0.71]} & 0.22 & 0.71 \\
 & Few-shot, CI only & 77 & 0.13 & 0.09 & 0.71 & 0.71 & $-$0.02\,{\tiny[$-$0.07, 0.04]} & 0.60\,{\tiny[0.49, 0.69]} & 0.23 & 0.68 \\
\addlinespace[1pt]
Qwen3.5-27B & Zero-shot & 77 & 0.08 & 0.05 & 0.65 & 0.69 & 0.01\,{\tiny[$-$0.03, 0.05]} & 0.60\,{\tiny[0.48, 0.71]} & 0.27 & 0.72 \\
 & Instruction & 77 & 0.10 & 0.05 & 0.75 & 0.68 & $-$0.06\,{\tiny[$-$0.11, $-$0.02]} & 0.63\,{\tiny[0.51, 0.74]} & 0.24 & 0.74 \\
 & Few-shot, four cells & 77 & 0.10 & 0.09 & 0.66 & 0.67 & 0.00\,{\tiny[$-$0.04, 0.03]} & 0.57\,{\tiny[0.47, 0.67]} & 0.29 & 0.71 \\
 & Few-shot, CI only & 77 & 0.05 & 0.09 & 0.66 & 0.68 & 0.03\,{\tiny[$-$0.02, 0.07]} & 0.60\,{\tiny[0.48, 0.70]} & 0.26 & 0.70 \\
\addlinespace[1pt]
Ministral3-3B & Zero-shot & 77 & 0.04 & 0.05 & 0.28 & 0.29 & 0.01\,{\tiny[$-$0.05, 0.08]} & 0.24\,{\tiny[0.14, 0.34]} & 0.58 & 0.49 \\
 & Instruction & 77 & 0.12 & 0.13 & 0.39 & 0.35 & $-$0.01\,{\tiny[$-$0.08, 0.06]} & 0.25\,{\tiny[0.14, 0.36]} & 0.50 & 0.51 \\
 & Few-shot, four cells & 77 & 0.10 & 0.12 & 0.36 & 0.36 & 0.01\,{\tiny[$-$0.06, 0.07]} & 0.25\,{\tiny[0.15, 0.35]} & 0.53 & 0.53 \\
 & Few-shot, CI only & 77 & 0.10 & 0.09 & 0.42 & 0.36 & $-$0.04\,{\tiny[$-$0.09, 0.01]} & 0.29\,{\tiny[0.18, 0.39]} & 0.51 & 0.52 \\
\addlinespace[1pt]
Ministral3-8B & Zero-shot & 77 & 0.07 & 0.04 & 0.30 & 0.32 & $-$0.01\,{\tiny[$-$0.05, 0.04]} & 0.26\,{\tiny[0.17, 0.34]} & 0.61 & 0.55 \\
 & Instruction & 77 & 0.08 & 0.04 & 0.36 & 0.35 & $-$0.03\,{\tiny[$-$0.06, 0.01]} & 0.30\,{\tiny[0.20, 0.40]} & 0.59 & 0.55 \\
 & Few-shot, four cells & 77 & 0.07 & 0.07 & 0.36 & 0.42 & 0.03\,{\tiny[$-$0.02, 0.08]} & 0.33\,{\tiny[0.22, 0.42]} & 0.53 & 0.59 \\
 & Few-shot, CI only & 77 & 0.10 & 0.08 & 0.41 & 0.45 & 0.01\,{\tiny[$-$0.05, 0.07]} & 0.34\,{\tiny[0.24, 0.43]} & 0.52 & 0.58 \\
\addlinespace[1pt]
Ministral3-14B & Zero-shot & 77 & 0.01 & 0.01 & 0.29 & 0.32 & 0.02\,{\tiny[$-$0.02, 0.06]} & 0.29\,{\tiny[0.19, 0.38]} & 0.57 & 0.57 \\
 & Instruction & 77 & 0.04 & 0.03 & 0.40 & 0.36 & $-$0.02\,{\tiny[$-$0.07, 0.02]} & 0.35\,{\tiny[0.25, 0.44]} & 0.50 & 0.61 \\
 & Few-shot, four cells & 77 & 0.08 & 0.12 & 0.42 & 0.40 & 0.01\,{\tiny[$-$0.02, 0.04]} & 0.31\,{\tiny[0.22, 0.41]} & 0.52 & 0.59 \\
 & Few-shot, CI only & 77 & 0.07 & 0.04 & 0.46 & 0.41 & $-$0.04\,{\tiny[$-$0.07, 0.00]} & 0.38\,{\tiny[0.28, 0.47]} & 0.51 & 0.60 \\
\bottomrule
\end{tabular}
\end{adjustbox}
\caption{Prompting on the test split, Routes~2 and~3. Columns as in Table~\ref{tab:exp-app-zs-all}; the zero-shot rows are the main results restricted to the same items.}
\label{tab:exp-app-prompt-test2}
\end{table*}

\begin{table*}[p]
\centering\scriptsize
\setlength{\tabcolsep}{3.5pt}
\begin{adjustbox}{max width=\textwidth}
\begin{tabular}{@{}llrrrrrrrrr@{}}
\toprule
Model & Condition & Items & $p_{\mathrm{CC}}$ & $p_{\mathrm{AC}}$ & $p_{\mathrm{CI}}$ & $p_{\mathrm{AI}}$ & $\Delta_A$ & $\Delta_C$ & Guess & Bal.\ acc. \\
\midrule
\multicolumn{11}{@{}l}{\textit{All routes}} \\
Qwen3.5-0.8B & Zero-shot & 188 & 0.12 & 0.11 & 0.32 & 0.30 & $-$0.02\,{\tiny[$-$0.06, 0.02]} & 0.19\,{\tiny[0.14, 0.25]} & 0.45 & 0.47 \\
 & Instruction & 188 & 0.19 & 0.23 & 0.39 & 0.44 & 0.05\,{\tiny[0.00, 0.10]} & 0.20\,{\tiny[0.14, 0.26]} & 0.39 & 0.47 \\
 & Few-shot, four cells & 188 & 0.08 & 0.13 & 0.25 & 0.29 & 0.04\,{\tiny[$-$0.01, 0.09]} & 0.17\,{\tiny[0.10, 0.22]} & 0.52 & 0.49 \\
 & Few-shot, CI only & 188 & 0.06 & 0.08 & 0.23 & 0.26 & 0.03\,{\tiny[$-$0.02, 0.07]} & 0.18\,{\tiny[0.13, 0.23]} & 0.55 & 0.51 \\
\addlinespace[1pt]
Qwen3.5-2B & Zero-shot & 188 & 0.02 & 0.05 & 0.14 & 0.15 & 0.02\,{\tiny[0.00, 0.04]} & 0.11\,{\tiny[0.05, 0.18]} & 0.74 & 0.48 \\
 & Instruction & 188 & 0.05 & 0.09 & 0.23 & 0.22 & 0.01\,{\tiny[$-$0.02, 0.05]} & 0.16\,{\tiny[0.10, 0.21]} & 0.65 & 0.51 \\
 & Few-shot, four cells & 188 & 0.04 & 0.05 & 0.18 & 0.17 & 0.00\,{\tiny[$-$0.02, 0.02]} & 0.13\,{\tiny[0.08, 0.19]} & 0.67 & 0.49 \\
 & Few-shot, CI only & 188 & 0.03 & 0.06 & 0.18 & 0.20 & 0.03\,{\tiny[0.00, 0.05]} & 0.14\,{\tiny[0.08, 0.20]} & 0.68 & 0.49 \\
\addlinespace[1pt]
Qwen3.5-4B & Zero-shot & 188 & 0.02 & 0.04 & 0.24 & 0.22 & $-$0.01\,{\tiny[$-$0.04, 0.03]} & 0.20\,{\tiny[0.14, 0.27]} & 0.61 & 0.53 \\
 & Instruction & 188 & 0.04 & 0.05 & 0.21 & 0.22 & 0.01\,{\tiny[$-$0.03, 0.04]} & 0.17\,{\tiny[0.12, 0.22]} & 0.64 & 0.52 \\
 & Few-shot, four cells & 188 & 0.03 & 0.03 & 0.17 & 0.17 & 0.00\,{\tiny[$-$0.02, 0.03]} & 0.14\,{\tiny[0.09, 0.19]} & 0.67 & 0.51 \\
 & Few-shot, CI only & 188 & 0.03 & 0.03 & 0.19 & 0.20 & 0.00\,{\tiny[$-$0.02, 0.03]} & 0.16\,{\tiny[0.10, 0.22]} & 0.64 & 0.51 \\
\addlinespace[1pt]
Qwen3.5-9B & Zero-shot & 188 & 0.02 & 0.02 & 0.21 & 0.27 & 0.03\,{\tiny[0.00, 0.06]} & 0.22\,{\tiny[0.15, 0.29]} & 0.62 & 0.54 \\
 & Instruction & 188 & 0.03 & 0.05 & 0.34 & 0.36 & 0.02\,{\tiny[$-$0.02, 0.05]} & 0.31\,{\tiny[0.24, 0.37]} & 0.53 & 0.58 \\
 & Few-shot, four cells & 188 & 0.01 & 0.03 & 0.18 & 0.20 & 0.02\,{\tiny[0.01, 0.04]} & 0.17\,{\tiny[0.11, 0.23]} & 0.68 & 0.52 \\
 & Few-shot, CI only & 188 & 0.03 & 0.02 & 0.25 & 0.25 & 0.00\,{\tiny[$-$0.03, 0.02]} & 0.23\,{\tiny[0.16, 0.30]} & 0.62 & 0.55 \\
\addlinespace[1pt]
Qwen3.5-27B & Zero-shot & 188 & 0.03 & 0.02 & 0.28 & 0.28 & 0.00\,{\tiny[$-$0.03, 0.03]} & 0.26\,{\tiny[0.19, 0.32]} & 0.60 & 0.56 \\
 & Instruction & 188 & 0.04 & 0.05 & 0.38 & 0.35 & $-$0.01\,{\tiny[$-$0.04, 0.02]} & 0.32\,{\tiny[0.26, 0.38]} & 0.52 & 0.58 \\
 & Few-shot, four cells & 188 & 0.04 & 0.04 & 0.37 & 0.36 & 0.00\,{\tiny[$-$0.03, 0.02]} & 0.32\,{\tiny[0.26, 0.40]} & 0.54 & 0.60 \\
 & Few-shot, CI only & 188 & 0.04 & 0.03 & 0.45 & 0.44 & $-$0.01\,{\tiny[$-$0.04, 0.01]} & 0.41\,{\tiny[0.33, 0.48]} & 0.45 & 0.64 \\
\addlinespace[1pt]
Ministral3-3B & Zero-shot & 188 & 0.05 & 0.04 & 0.20 & 0.21 & 0.00\,{\tiny[$-$0.03, 0.03]} & 0.16\,{\tiny[0.10, 0.21]} & 0.60 & 0.48 \\
 & Instruction & 188 & 0.10 & 0.12 & 0.36 & 0.36 & 0.01\,{\tiny[$-$0.03, 0.04]} & 0.25\,{\tiny[0.18, 0.32]} & 0.41 & 0.52 \\
 & Few-shot, four cells & 188 & 0.06 & 0.08 & 0.31 & 0.32 & 0.02\,{\tiny[$-$0.02, 0.05]} & 0.24\,{\tiny[0.18, 0.30]} & 0.50 & 0.54 \\
 & Few-shot, CI only & 188 & 0.10 & 0.12 & 0.41 & 0.43 & 0.01\,{\tiny[$-$0.02, 0.05]} & 0.31\,{\tiny[0.24, 0.38]} & 0.36 & 0.54 \\
\addlinespace[1pt]
Ministral3-8B & Zero-shot & 188 & 0.03 & 0.07 & 0.27 & 0.28 & 0.03\,{\tiny[$-$0.01, 0.06]} & 0.22\,{\tiny[0.17, 0.28]} & 0.50 & 0.53 \\
 & Instruction & 188 & 0.08 & 0.10 & 0.33 & 0.34 & 0.02\,{\tiny[$-$0.02, 0.05]} & 0.24\,{\tiny[0.18, 0.31]} & 0.43 & 0.54 \\
 & Few-shot, four cells & 188 & 0.04 & 0.06 & 0.28 & 0.31 & 0.02\,{\tiny[$-$0.01, 0.06]} & 0.25\,{\tiny[0.19, 0.31]} & 0.51 & 0.54 \\
 & Few-shot, CI only & 188 & 0.09 & 0.11 & 0.44 & 0.43 & 0.01\,{\tiny[$-$0.02, 0.05]} & 0.34\,{\tiny[0.27, 0.40]} & 0.35 & 0.55 \\
\addlinespace[1pt]
Ministral3-14B & Zero-shot & 188 & 0.01 & 0.02 & 0.24 & 0.26 & 0.01\,{\tiny[$-$0.01, 0.03]} & 0.24\,{\tiny[0.18, 0.30]} & 0.55 & 0.53 \\
 & Instruction & 188 & 0.02 & 0.04 & 0.31 & 0.30 & 0.00\,{\tiny[$-$0.03, 0.03]} & 0.28\,{\tiny[0.22, 0.34]} & 0.49 & 0.55 \\
 & Few-shot, four cells & 188 & 0.03 & 0.05 & 0.35 & 0.37 & 0.02\,{\tiny[$-$0.02, 0.05]} & 0.32\,{\tiny[0.25, 0.39]} & 0.46 & 0.58 \\
 & Few-shot, CI only & 188 & 0.05 & 0.12 & 0.44 & 0.46 & 0.04\,{\tiny[0.01, 0.08]} & 0.37\,{\tiny[0.31, 0.43]} & 0.35 & 0.58 \\
\addlinespace[1pt]
\multicolumn{11}{@{}l}{\textit{Route~1}} \\
Qwen3.5-0.8B & Zero-shot & 40 & 0.15 & 0.05 & 0.23 & 0.28 & $-$0.03\,{\tiny[$-$0.13, 0.06]} & 0.15\,{\tiny[0.04, 0.24]} & 0.51 & 0.55 \\
 & Instruction & 40 & 0.25 & 0.25 & 0.35 & 0.45 & 0.05\,{\tiny[$-$0.06, 0.16]} & 0.15\,{\tiny[0.04, 0.27]} & 0.35 & 0.46 \\
 & Few-shot, four cells & 40 & 0.10 & 0.12 & 0.28 & 0.25 & 0.00\,{\tiny[$-$0.14, 0.12]} & 0.15\,{\tiny[0.05, 0.26]} & 0.53 & 0.53 \\
 & Few-shot, CI only & 40 & 0.10 & 0.05 & 0.25 & 0.25 & $-$0.03\,{\tiny[$-$0.13, 0.06]} & 0.17\,{\tiny[0.09, 0.26]} & 0.57 & 0.55 \\
\addlinespace[1pt]
Qwen3.5-2B & Zero-shot & 40 & 0.00 & 0.00 & 0.00 & 0.00 & 0.00\,{\tiny[0.00, 0.00]} & 0.00\,{\tiny[0.00, 0.00]} & 0.85 & 0.49 \\
 & Instruction & 40 & 0.00 & 0.03 & 0.25 & 0.12 & $-$0.05\,{\tiny[$-$0.11, 0.01]} & 0.17\,{\tiny[0.09, 0.26]} & 0.65 & 0.56 \\
 & Few-shot, four cells & 40 & 0.03 & 0.03 & 0.15 & 0.12 & $-$0.01\,{\tiny[$-$0.08, 0.05]} & 0.11\,{\tiny[0.03, 0.20]} & 0.60 & 0.54 \\
 & Few-shot, CI only & 40 & 0.03 & 0.05 & 0.15 & 0.17 & 0.03\,{\tiny[$-$0.05, 0.10]} & 0.12\,{\tiny[0.04, 0.22]} & 0.62 & 0.54 \\
\addlinespace[1pt]
Qwen3.5-4B & Zero-shot & 40 & 0.00 & 0.03 & 0.17 & 0.15 & 0.00\,{\tiny[$-$0.07, 0.07]} & 0.15\,{\tiny[0.06, 0.25]} & 0.44 & 0.56 \\
 & Instruction & 40 & 0.00 & 0.05 & 0.17 & 0.10 & $-$0.01\,{\tiny[$-$0.09, 0.07]} & 0.11\,{\tiny[0.05, 0.18]} & 0.49 & 0.53 \\
 & Few-shot, four cells & 40 & 0.00 & 0.00 & 0.12 & 0.10 & $-$0.01\,{\tiny[$-$0.08, 0.05]} & 0.11\,{\tiny[0.05, 0.19]} & 0.46 & 0.54 \\
 & Few-shot, CI only & 40 & 0.10 & 0.05 & 0.28 & 0.20 & $-$0.06\,{\tiny[$-$0.15, 0.00]} & 0.16\,{\tiny[0.06, 0.28]} & 0.38 & 0.57 \\
\addlinespace[1pt]
Qwen3.5-9B & Zero-shot & 40 & 0.00 & 0.00 & 0.23 & 0.20 & $-$0.01\,{\tiny[$-$0.07, 0.05]} & 0.21\,{\tiny[0.10, 0.33]} & 0.47 & 0.59 \\
 & Instruction & 40 & 0.05 & 0.03 & 0.40 & 0.33 & $-$0.05\,{\tiny[$-$0.13, 0.03]} & 0.33\,{\tiny[0.20, 0.44]} & 0.38 & 0.64 \\
 & Few-shot, four cells & 40 & 0.00 & 0.00 & 0.07 & 0.15 & 0.04\,{\tiny[0.00, 0.08]} & 0.11\,{\tiny[0.04, 0.20]} & 0.57 & 0.56 \\
 & Few-shot, CI only & 40 & 0.05 & 0.00 & 0.28 & 0.17 & $-$0.07\,{\tiny[$-$0.17, 0.01]} & 0.20\,{\tiny[0.10, 0.30]} & 0.45 & 0.60 \\
\addlinespace[1pt]
Qwen3.5-27B & Zero-shot & 40 & 0.03 & 0.03 & 0.07 & 0.15 & 0.04\,{\tiny[$-$0.05, 0.12]} & 0.09\,{\tiny[0.03, 0.16]} & 0.62 & 0.54 \\
 & Instruction & 40 & 0.07 & 0.07 & 0.33 & 0.23 & $-$0.05\,{\tiny[$-$0.13, 0.03]} & 0.20\,{\tiny[0.10, 0.32]} & 0.51 & 0.58 \\
 & Few-shot, four cells & 40 & 0.10 & 0.05 & 0.33 & 0.33 & $-$0.03\,{\tiny[$-$0.08, 0.02]} & 0.25\,{\tiny[0.13, 0.38]} & 0.46 & 0.61 \\
 & Few-shot, CI only & 40 & 0.15 & 0.12 & 0.45 & 0.45 & $-$0.01\,{\tiny[$-$0.06, 0.02]} & 0.31\,{\tiny[0.17, 0.46]} & 0.30 & 0.64 \\
\addlinespace[1pt]
Ministral3-3B & Zero-shot & 40 & 0.07 & 0.10 & 0.20 & 0.25 & 0.04\,{\tiny[$-$0.04, 0.12]} & 0.14\,{\tiny[0.06, 0.22]} & 0.39 & 0.50 \\
 & Instruction & 40 & 0.23 & 0.17 & 0.47 & 0.38 & $-$0.07\,{\tiny[$-$0.16, 0.00]} & 0.23\,{\tiny[0.10, 0.36]} & 0.17 & 0.53 \\
 & Few-shot, four cells & 40 & 0.15 & 0.10 & 0.40 & 0.40 & $-$0.03\,{\tiny[$-$0.11, 0.05]} & 0.28\,{\tiny[0.15, 0.41]} & 0.33 & 0.57 \\
 & Few-shot, CI only & 40 & 0.20 & 0.20 & 0.55 & 0.53 & $-$0.01\,{\tiny[$-$0.10, 0.08]} & 0.34\,{\tiny[0.20, 0.47]} & 0.19 & 0.58 \\
\addlinespace[1pt]
Ministral3-8B & Zero-shot & 40 & 0.05 & 0.10 & 0.35 & 0.28 & $-$0.01\,{\tiny[$-$0.09, 0.06]} & 0.24\,{\tiny[0.12, 0.36]} & 0.24 & 0.57 \\
 & Instruction & 40 & 0.10 & 0.15 & 0.35 & 0.28 & $-$0.01\,{\tiny[$-$0.09, 0.06]} & 0.19\,{\tiny[0.07, 0.31]} & 0.21 & 0.54 \\
 & Few-shot, four cells & 40 & 0.10 & 0.10 & 0.33 & 0.30 & $-$0.01\,{\tiny[$-$0.07, 0.05]} & 0.21\,{\tiny[0.06, 0.37]} & 0.38 & 0.58 \\
 & Few-shot, CI only & 40 & 0.23 & 0.23 & 0.57 & 0.47 & $-$0.05\,{\tiny[$-$0.12, 0.03]} & 0.30\,{\tiny[0.18, 0.43]} & 0.16 & 0.57 \\
\addlinespace[1pt]
Ministral3-14B & Zero-shot & 40 & 0.03 & 0.03 & 0.12 & 0.15 & 0.01\,{\tiny[$-$0.04, 0.05]} & 0.11\,{\tiny[0.04, 0.21]} & 0.36 & 0.53 \\
 & Instruction & 40 & 0.05 & 0.03 & 0.15 & 0.10 & $-$0.04\,{\tiny[$-$0.09, 0.01]} & 0.09\,{\tiny[0.01, 0.18]} & 0.38 & 0.52 \\
 & Few-shot, four cells & 40 & 0.07 & 0.07 & 0.33 & 0.30 & $-$0.01\,{\tiny[$-$0.08, 0.05]} & 0.24\,{\tiny[0.11, 0.36]} & 0.34 & 0.59 \\
 & Few-shot, CI only & 40 & 0.17 & 0.25 & 0.55 & 0.53 & 0.03\,{\tiny[$-$0.04, 0.09]} & 0.33\,{\tiny[0.19, 0.46]} & 0.11 & 0.59 \\
\bottomrule
\end{tabular}
\end{adjustbox}
\caption{Prompting on the val split, all routes and Route~1. Columns as in Table~\ref{tab:exp-app-zs-all}; the zero-shot rows are the main results restricted to the same items.}
\label{tab:exp-app-prompt-val1}
\end{table*}

\begin{table*}[p]
\centering\scriptsize
\setlength{\tabcolsep}{3.5pt}
\begin{adjustbox}{max width=\textwidth}
\begin{tabular}{@{}llrrrrrrrrr@{}}
\toprule
Model & Condition & Items & $p_{\mathrm{CC}}$ & $p_{\mathrm{AC}}$ & $p_{\mathrm{CI}}$ & $p_{\mathrm{AI}}$ & $\Delta_A$ & $\Delta_C$ & Guess & Bal.\ acc. \\
\midrule
\multicolumn{11}{@{}l}{\textit{Route~2}} \\
Qwen3.5-0.8B & Zero-shot & 109 & 0.07 & 0.10 & 0.24 & 0.22 & 0.01\,{\tiny[$-$0.04, 0.05]} & 0.14\,{\tiny[0.08, 0.21]} & 0.47 & 0.41 \\
 & Instruction & 109 & 0.17 & 0.21 & 0.36 & 0.43 & 0.06\,{\tiny[0.00, 0.12]} & 0.21\,{\tiny[0.14, 0.29]} & 0.39 & 0.45 \\
 & Few-shot, four cells & 109 & 0.06 & 0.09 & 0.17 & 0.24 & 0.05\,{\tiny[$-$0.01, 0.11]} & 0.13\,{\tiny[0.05, 0.21]} & 0.54 & 0.46 \\
 & Few-shot, CI only & 109 & 0.03 & 0.03 & 0.13 & 0.17 & 0.02\,{\tiny[$-$0.02, 0.05]} & 0.12\,{\tiny[0.06, 0.18]} & 0.57 & 0.46 \\
\addlinespace[1pt]
Qwen3.5-2B & Zero-shot & 109 & 0.00 & 0.03 & 0.01 & 0.03 & 0.02\,{\tiny[0.00, 0.06]} & 0.01\,{\tiny[$-$0.03, 0.03]} & 0.86 & 0.41 \\
 & Instruction & 109 & 0.05 & 0.06 & 0.10 & 0.11 & 0.01\,{\tiny[$-$0.02, 0.04]} & 0.06\,{\tiny[0.02, 0.10]} & 0.76 & 0.44 \\
 & Few-shot, four cells & 109 & 0.00 & 0.02 & 0.04 & 0.04 & 0.01\,{\tiny[$-$0.01, 0.03]} & 0.03\,{\tiny[0.00, 0.06]} & 0.82 & 0.42 \\
 & Few-shot, CI only & 109 & 0.01 & 0.02 & 0.05 & 0.03 & $-$0.01\,{\tiny[$-$0.03, 0.02]} & 0.02\,{\tiny[0.00, 0.05]} & 0.83 & 0.42 \\
\addlinespace[1pt]
Qwen3.5-4B & Zero-shot & 109 & 0.00 & 0.02 & 0.12 & 0.08 & $-$0.01\,{\tiny[$-$0.05, 0.03]} & 0.09\,{\tiny[0.05, 0.14]} & 0.78 & 0.46 \\
 & Instruction & 109 & 0.02 & 0.03 & 0.08 & 0.12 & 0.02\,{\tiny[$-$0.02, 0.07]} & 0.08\,{\tiny[0.04, 0.12]} & 0.78 & 0.45 \\
 & Few-shot, four cells & 109 & 0.00 & 0.00 & 0.05 & 0.05 & 0.00\,{\tiny[$-$0.02, 0.02]} & 0.05\,{\tiny[0.01, 0.08]} & 0.83 & 0.43 \\
 & Few-shot, CI only & 109 & 0.00 & 0.01 & 0.03 & 0.05 & 0.01\,{\tiny[$-$0.01, 0.04]} & 0.03\,{\tiny[0.01, 0.06]} & 0.84 & 0.42 \\
\addlinespace[1pt]
Qwen3.5-9B & Zero-shot & 109 & 0.00 & 0.02 & 0.09 & 0.15 & 0.04\,{\tiny[0.01, 0.07]} & 0.11\,{\tiny[0.05, 0.17]} & 0.78 & 0.46 \\
 & Instruction & 109 & 0.00 & 0.04 & 0.19 & 0.25 & 0.05\,{\tiny[0.00, 0.09]} & 0.20\,{\tiny[0.14, 0.27]} & 0.68 & 0.51 \\
 & Few-shot, four cells & 109 & 0.00 & 0.00 & 0.07 & 0.06 & $-$0.01\,{\tiny[$-$0.02, 0.01]} & 0.07\,{\tiny[0.02, 0.12]} & 0.84 & 0.45 \\
 & Few-shot, CI only & 109 & 0.00 & 0.00 & 0.10 & 0.14 & 0.02\,{\tiny[$-$0.01, 0.04]} & 0.12\,{\tiny[0.06, 0.18]} & 0.79 & 0.47 \\
\addlinespace[1pt]
Qwen3.5-27B & Zero-shot & 109 & 0.00 & 0.00 & 0.27 & 0.24 & $-$0.01\,{\tiny[$-$0.05, 0.02]} & 0.25\,{\tiny[0.17, 0.34]} & 0.65 & 0.54 \\
 & Instruction & 109 & 0.00 & 0.01 & 0.29 & 0.32 & 0.02\,{\tiny[$-$0.01, 0.05]} & 0.30\,{\tiny[0.22, 0.39]} & 0.58 & 0.56 \\
 & Few-shot, four cells & 109 & 0.00 & 0.00 & 0.30 & 0.28 & $-$0.01\,{\tiny[$-$0.04, 0.01]} & 0.29\,{\tiny[0.20, 0.38]} & 0.62 & 0.56 \\
 & Few-shot, CI only & 109 & 0.00 & 0.00 & 0.35 & 0.35 & 0.00\,{\tiny[$-$0.03, 0.03]} & 0.35\,{\tiny[0.25, 0.45]} & 0.56 & 0.59 \\
\addlinespace[1pt]
Ministral3-3B & Zero-shot & 109 & 0.01 & 0.03 & 0.16 & 0.17 & 0.01\,{\tiny[$-$0.01, 0.04]} & 0.14\,{\tiny[0.07, 0.22]} & 0.67 & 0.48 \\
 & Instruction & 109 & 0.05 & 0.11 & 0.34 & 0.35 & 0.04\,{\tiny[$-$0.01, 0.08]} & 0.27\,{\tiny[0.18, 0.35]} & 0.47 & 0.53 \\
 & Few-shot, four cells & 109 & 0.03 & 0.08 & 0.27 & 0.29 & 0.04\,{\tiny[0.01, 0.08]} & 0.23\,{\tiny[0.14, 0.31]} & 0.52 & 0.52 \\
 & Few-shot, CI only & 109 & 0.06 & 0.11 & 0.40 & 0.43 & 0.04\,{\tiny[$-$0.01, 0.09]} & 0.34\,{\tiny[0.24, 0.43]} & 0.34 & 0.54 \\
\addlinespace[1pt]
Ministral3-8B & Zero-shot & 109 & 0.00 & 0.04 & 0.23 & 0.27 & 0.04\,{\tiny[$-$0.01, 0.08]} & 0.23\,{\tiny[0.15, 0.31]} & 0.60 & 0.53 \\
 & Instruction & 109 & 0.07 & 0.09 & 0.34 & 0.35 & 0.01\,{\tiny[$-$0.04, 0.06]} & 0.26\,{\tiny[0.18, 0.35]} & 0.48 & 0.54 \\
 & Few-shot, four cells & 109 & 0.01 & 0.04 & 0.24 & 0.28 & 0.04\,{\tiny[$-$0.01, 0.08]} & 0.24\,{\tiny[0.17, 0.32]} & 0.59 & 0.53 \\
 & Few-shot, CI only & 109 & 0.04 & 0.08 & 0.40 & 0.43 & 0.04\,{\tiny[$-$0.01, 0.07]} & 0.36\,{\tiny[0.27, 0.45]} & 0.42 & 0.55 \\
\addlinespace[1pt]
Ministral3-14B & Zero-shot & 109 & 0.00 & 0.01 & 0.25 & 0.27 & 0.01\,{\tiny[$-$0.01, 0.04]} & 0.25\,{\tiny[0.17, 0.34]} & 0.63 & 0.53 \\
 & Instruction & 109 & 0.00 & 0.03 & 0.33 & 0.36 & 0.03\,{\tiny[$-$0.02, 0.07]} & 0.33\,{\tiny[0.25, 0.42]} & 0.54 & 0.56 \\
 & Few-shot, four cells & 109 & 0.01 & 0.01 & 0.34 & 0.39 & 0.02\,{\tiny[$-$0.02, 0.06]} & 0.35\,{\tiny[0.26, 0.44]} & 0.47 & 0.58 \\
 & Few-shot, CI only & 109 & 0.01 & 0.06 & 0.41 & 0.48 & 0.06\,{\tiny[0.01, 0.11]} & 0.41\,{\tiny[0.32, 0.50]} & 0.38 & 0.60 \\
\addlinespace[1pt]
\multicolumn{11}{@{}l}{\textit{Route~3}} \\
Qwen3.5-0.8B & Zero-shot & 39 & 0.23 & 0.18 & 0.64 & 0.54 & $-$0.08\,{\tiny[$-$0.19, 0.03]} & 0.39\,{\tiny[0.24, 0.50]} & 0.35 & 0.54 \\
 & Instruction & 39 & 0.20 & 0.28 & 0.51 & 0.45 & 0.01\,{\tiny[$-$0.10, 0.10]} & 0.24\,{\tiny[0.07, 0.39]} & 0.41 & 0.53 \\
 & Few-shot, four cells & 39 & 0.13 & 0.23 & 0.42 & 0.47 & 0.08\,{\tiny[$-$0.04, 0.18]} & 0.27\,{\tiny[0.13, 0.40]} & 0.44 & 0.53 \\
 & Few-shot, CI only & 39 & 0.10 & 0.26 & 0.50 & 0.54 & 0.10\,{\tiny[$-$0.06, 0.24]} & 0.34\,{\tiny[0.19, 0.48]} & 0.44 & 0.60 \\
\addlinespace[1pt]
Qwen3.5-2B & Zero-shot & 39 & 0.10 & 0.18 & 0.67 & 0.64 & 0.03\,{\tiny[$-$0.05, 0.11]} & 0.51\,{\tiny[0.33, 0.68]} & 0.32 & 0.65 \\
 & Instruction & 39 & 0.13 & 0.26 & 0.58 & 0.64 & 0.10\,{\tiny[$-$0.02, 0.19]} & 0.42\,{\tiny[0.25, 0.56]} & 0.35 & 0.64 \\
 & Few-shot, four cells & 39 & 0.18 & 0.18 & 0.61 & 0.60 & $-$0.01\,{\tiny[$-$0.07, 0.05]} & 0.43\,{\tiny[0.26, 0.58]} & 0.35 & 0.64 \\
 & Few-shot, CI only & 39 & 0.10 & 0.18 & 0.56 & 0.70 & 0.11\,{\tiny[0.03, 0.19]} & 0.49\,{\tiny[0.30, 0.65]} & 0.30 & 0.64 \\
\addlinespace[1pt]
Qwen3.5-4B & Zero-shot & 39 & 0.10 & 0.10 & 0.67 & 0.67 & 0.00\,{\tiny[$-$0.10, 0.10]} & 0.56\,{\tiny[0.37, 0.72]} & 0.32 & 0.69 \\
 & Instruction & 39 & 0.15 & 0.13 & 0.61 & 0.61 & $-$0.01\,{\tiny[$-$0.11, 0.10]} & 0.47\,{\tiny[0.32, 0.65]} & 0.39 & 0.69 \\
 & Few-shot, four cells & 39 & 0.13 & 0.13 & 0.54 & 0.58 & 0.02\,{\tiny[$-$0.05, 0.09]} & 0.43\,{\tiny[0.28, 0.58]} & 0.44 & 0.67 \\
 & Few-shot, CI only & 39 & 0.05 & 0.08 & 0.55 & 0.61 & 0.04\,{\tiny[$-$0.01, 0.10]} & 0.52\,{\tiny[0.36, 0.66]} & 0.35 & 0.66 \\
\addlinespace[1pt]
Qwen3.5-9B & Zero-shot & 39 & 0.08 & 0.05 & 0.55 & 0.67 & 0.04\,{\tiny[$-$0.01, 0.10]} & 0.55\,{\tiny[0.35, 0.70]} & 0.33 & 0.68 \\
 & Instruction & 39 & 0.10 & 0.10 & 0.67 & 0.69 & 0.01\,{\tiny[$-$0.04, 0.07]} & 0.58\,{\tiny[0.41, 0.73]} & 0.28 & 0.70 \\
 & Few-shot, four cells & 39 & 0.03 & 0.15 & 0.56 & 0.61 & 0.09\,{\tiny[0.03, 0.15]} & 0.50\,{\tiny[0.34, 0.64]} & 0.36 & 0.66 \\
 & Few-shot, CI only & 39 & 0.08 & 0.10 & 0.65 & 0.65 & 0.01\,{\tiny[$-$0.03, 0.06]} & 0.56\,{\tiny[0.36, 0.74]} & 0.31 & 0.71 \\
\addlinespace[1pt]
Qwen3.5-27B & Zero-shot & 39 & 0.10 & 0.05 & 0.51 & 0.54 & $-$0.01\,{\tiny[$-$0.09, 0.07]} & 0.45\,{\tiny[0.29, 0.60]} & 0.44 & 0.67 \\
 & Instruction & 39 & 0.13 & 0.13 & 0.65 & 0.56 & $-$0.04\,{\tiny[$-$0.11, 0.03]} & 0.48\,{\tiny[0.33, 0.62]} & 0.36 & 0.66 \\
 & Few-shot, four cells & 39 & 0.08 & 0.15 & 0.60 & 0.61 & 0.04\,{\tiny[$-$0.03, 0.13]} & 0.49\,{\tiny[0.33, 0.65]} & 0.39 & 0.70 \\
 & Few-shot, CI only & 39 & 0.05 & 0.03 & 0.73 & 0.67 & $-$0.04\,{\tiny[$-$0.11, 0.03]} & 0.66\,{\tiny[0.55, 0.77]} & 0.28 & 0.75 \\
\addlinespace[1pt]
Ministral3-3B & Zero-shot & 39 & 0.13 & 0.03 & 0.31 & 0.28 & $-$0.06\,{\tiny[$-$0.15, 0.01]} & 0.22\,{\tiny[0.05, 0.38]} & 0.60 & 0.47 \\
 & Instruction & 39 & 0.13 & 0.08 & 0.29 & 0.39 & 0.02\,{\tiny[$-$0.07, 0.10]} & 0.24\,{\tiny[0.10, 0.38]} & 0.49 & 0.50 \\
 & Few-shot, four cells & 39 & 0.05 & 0.05 & 0.32 & 0.29 & $-$0.01\,{\tiny[$-$0.11, 0.06]} & 0.26\,{\tiny[0.14, 0.39]} & 0.61 & 0.53 \\
 & Few-shot, CI only & 39 & 0.13 & 0.05 & 0.31 & 0.32 & $-$0.03\,{\tiny[$-$0.08, 0.02]} & 0.22\,{\tiny[0.08, 0.36]} & 0.59 & 0.49 \\
\addlinespace[1pt]
Ministral3-8B & Zero-shot & 39 & 0.10 & 0.13 & 0.28 & 0.33 & 0.04\,{\tiny[$-$0.04, 0.14]} & 0.19\,{\tiny[0.07, 0.31]} & 0.50 & 0.48 \\
 & Instruction & 39 & 0.08 & 0.08 & 0.28 & 0.39 & 0.05\,{\tiny[0.00, 0.10]} & 0.26\,{\tiny[0.11, 0.41]} & 0.50 & 0.51 \\
 & Few-shot, four cells & 39 & 0.05 & 0.08 & 0.36 & 0.39 & 0.03\,{\tiny[$-$0.04, 0.08]} & 0.31\,{\tiny[0.18, 0.43]} & 0.42 & 0.51 \\
 & Few-shot, CI only & 39 & 0.08 & 0.08 & 0.39 & 0.39 & 0.00\,{\tiny[$-$0.09, 0.10]} & 0.31\,{\tiny[0.18, 0.46]} & 0.37 & 0.55 \\
\addlinespace[1pt]
Ministral3-14B & Zero-shot & 39 & 0.03 & 0.03 & 0.36 & 0.36 & 0.00\,{\tiny[$-$0.07, 0.06]} & 0.33\,{\tiny[0.21, 0.45]} & 0.50 & 0.54 \\
 & Instruction & 39 & 0.05 & 0.08 & 0.44 & 0.35 & $-$0.03\,{\tiny[$-$0.09, 0.04]} & 0.33\,{\tiny[0.18, 0.45]} & 0.48 & 0.56 \\
 & Few-shot, four cells & 39 & 0.05 & 0.13 & 0.40 & 0.39 & 0.03\,{\tiny[$-$0.05, 0.11]} & 0.30\,{\tiny[0.15, 0.45]} & 0.56 & 0.57 \\
 & Few-shot, CI only & 39 & 0.03 & 0.15 & 0.42 & 0.35 & 0.03\,{\tiny[$-$0.09, 0.13]} & 0.29\,{\tiny[0.18, 0.41]} & 0.50 & 0.53 \\
\bottomrule
\end{tabular}
\end{adjustbox}
\caption{Prompting on the val split, Routes~2 and~3. Columns as in Table~\ref{tab:exp-app-zs-all}; the zero-shot rows are the main results restricted to the same items.}
\label{tab:exp-app-prompt-val2}
\end{table*}

\section{Fine-Tuning Details and Results}
\label{sec:exp-app-sft}

This appendix describes the fine-tuning of \S\ref{sec:exp-prompt}: the training data, the training and evaluation setup, a check for leakage, and the full results.

\subsection{Training Data}
\label{sec:exp-app-sft-data}

Table~\ref{tab:exp-app-sft-data} lists the training data of every variant. %
\textit{Single-step} data come from the training side of the split: the training items of the main set and the items outside the main set whose source does not occur in validation or test. %
We leave out, as whole items, items whose clear and ambiguous versions were both written by the generator, items whose reference question mentions the ambiguous span, LHAW items, items whose value may be inferable from the context and items whose value is free text, which leaves $3{,}375$ items. %
The prompt of every row is the evaluation request itself, identical byte for byte. %
CC and AC give one row per call of the gold action, a single call except in $70$ BFCL items that need two to five; CI and AI give a row with a question about the missing argument and then, after the user's answer stored with the item, the same rows, with the answer itself not supervised. %
In Routes~1 and~2 the question is a call to the tool for asking the user, and in Route~3 a message to the user.
For $\tau^2$-bench, the training questions are English questions that we wrote for each tool and argument, $26$ in total, each asking only for the missing argument. %
\textit{Clear versions only} keeps the CC and CI rows of the same items and repeats them to the size of \textit{all four versions}.
\textit{When2Call} draws $13{,}500$ rows from the released SFT data of \citet{ross-etal-2025-when2call}, in the request format of its Route~2 items: $53\%$ of the targets decline the task in text and $47\%$ ask with the tool for asking the user, and none calls another tool; When2Call has no user answers, so no question is followed by a call. %

\textit{Trajectory} data come from the zero-shot runs on the training-side items of Route~3, keeping only interactions that the environment judged successful: in CC and AC the first decision must be to act, and in CI and AI it must be a question about the missing argument, followed by success in that world. %
Prompts are restored to the evaluation request, every assistant turn is supervised, and consecutive assistant turns after one user message form one row. %
\textit{All four versions} takes at most two traces per item for CC and for AC and one per world for CI and for AI, with as many traces that ask as traces that act; items without a successful trace, mostly BFCL items in CI and AI, are not covered. %

\begin{table}[!htbp]
\centering\scriptsize
\setlength{\tabcolsep}{2.2pt}
\begin{adjustbox}{max width=\columnwidth}
\begin{tabular}{@{}lrlll@{}}
\toprule
Training data & Rows & Source & Versions & Routes \\
\midrule
\textit{Single-step} &  &  &  &  \\
All four versions & 20,638 & 3,375 items & CC, AC, CI, AI & Routes 1--3 \\
Clear versions only & 20,638 & 3,375 items & CC, CI & Routes 1--3 \\
All four versions, Routes~1--2 only & 17,226 & 2,871 items & CC, AC, CI, AI & Routes 1--2 \\
When2Call & 13,500 & external & ask / cannot act & When2Call \\
\textit{Trajectory} &  &  &  &  \\
CC versions only & 6,642 & 1,016 traces & CC & Route 3 \\
Clear versions only & 8,256 & 808 traces & CC, CI & Route 3 \\
All four versions & 8,240 & 1,610 traces & CC, AC, CI, AI & Route 3 \\
All four versions + single-step & 25,466 & 1,610 traces + 17,226 rows & CC, AC, CI, AI & Routes 1--3 \\
\bottomrule
\end{tabular}
\end{adjustbox}
\caption{Training data. A single-step row supervises one assistant turn; a trajectory row supervises all assistant turns after one user message. \textit{Clear versions only} repeats rows to match the size of \textit{All four versions}. Trajectories come from the Route~3 versions of the items, not from the unmodified benchmark tasks. \textit{When2Call} uses its released SFT data, without the sources that overlap validation or test.}
\label{tab:exp-app-sft-data}
\end{table}

\subsection{Training Setup}
\label{sec:exp-app-sft-train}

All variants use LoRA with rank $32$, $\alpha=64$ and dropout $0.05$ on all linear layers, freezing the vision encoder of Ministral3, with learning rate $10^{-4}$, a cosine schedule with $5\%$ warm-up, no weight decay, gradient clipping at $1.0$, an effective batch of $16$, bf16 and seed $42$. %
Single-step SFT trains for two epochs and trajectory SFT for one, with trajectories cut at $32{,}768$ tokens. %
Training uses LLaMA-Factory \citep{zheng-etal-2024-llamafactory} with transformers 5.17.0 on 80GB+ bf16 GPUs; each run takes one GPU (one trajectory run and the two runs of Appendix~\ref{sec:exp-app-sft-ablation} took two) for about $2$ to $18$ hours, and the reported runs take roughly $250$ GPU hours in total, excluding the discarded run below. %
The training inputs are rendered with the chat template of the serving engine and checked token for token against it on $50$ rows per data set, so that training and evaluation see the same tokens. %
We use one fixed configuration and do not search hyperparameters.
The validation split only tracks the evaluation loss and is not used to select checkpoints. %
Qwen3.5-27B is not fine-tuned; Qwen3.5-4B and Ministral3-3B are also trained with a second seed for the two main single-step variants. %
One Ministral3-14B run whose base weights loaded incorrectly was discarded and retrained. %

\subsection{Evaluation of Fine-Tuned Models}
\label{sec:exp-app-sft-eval}

Fine-tuned models receive the same requests and are labeled by the same judges and rules as in \S\ref{sec:exp-setup}, with thinking off and the sampling settings of their base models. %
Three differences remain. %
First, runs that cannot be scored, mostly runs that exceed the context window, call tools with invalid names or truncate their first decision, count as errors of the model; we rescore the baselines with the same rule, which changes $18$ of $192$ results, all in Route~3. %
Second, the fine-tuned models are served with a context of $131{,}072$ tokens instead of $65{,}536$, which matters only for runs longer than that. %
Third, for the fine-tuned runs the same judge models are reached through an API service instead of the local deployment that labeled the zero-shot runs, and we did not check that the two give the same labels. %
Original-task success uses the $200$ multi-turn BFCL tasks and the $164$ $\tau^2$-bench tasks; the main results report the $82$ and $78$ tasks that no training data draws on. %

\subsection{Leakage Check}
\label{sec:exp-app-sft-leak}

The SFT data share no item, source task or split group with the validation and test splits; the trajectories all come from training-side items, and none of the $82$ BFCL and $78$ $\tau^2$-bench tasks used for original-task success is a training source. %
The few-shot examples of \S\ref{sec:exp-prompt} also come from training items only.
$\tau^2$-bench reuses users across tasks, so some context turns, such as a user's opening line, recur verbatim across splits; no target turn recurs except three generic confirmations. %

\subsection{Full Results}
\label{sec:exp-app-sft-results}

\paragraph{All conditions.}
Table~\ref{tab:exp-app-sft-all} extends Table~\ref{tab:exp-interventions} to every prompting and fine-tuning condition, with the four ask rates and both effects; each block averages its own models and is compared with its own zero-shot row.

\begin{table*}[!htbp]
\centering\small
\setlength{\tabcolsep}{4pt}
\begin{adjustbox}{max width=\textwidth}
\begin{tabular}{@{}lrrrrrrrr@{}}
\toprule
& \multicolumn{4}{c}{Ask rate} & & & \multicolumn{2}{c}{Original-task success} \\
\cmidrule(lr){2-5}\cmidrule(l){8-9}
Method & CC & AC & CI & AI & $\Delta_A$ & $\Delta_C$ & BFCL & $\tau^2$-bench \\
\midrule
\multicolumn{9}{@{}l}{\textit{Without training (8 models)}} \\
\quad Zero-shot & 0.05 & 0.05 & 0.27 & 0.27 & 0.00 & 0.22 & 0.43 & 0.62 \\
\quad Instruction & 0.07 & 0.08 & 0.36 & 0.36 & 0.01 & 0.28 & -- & -- \\
\quad Few-shot, four cells & 0.05 & 0.06 & 0.29 & 0.30 & 0.01 & 0.24 & -- & -- \\
\quad Few-shot, CI only & 0.05 & 0.07 & 0.35 & 0.35 & 0.01 & 0.29 & -- & -- \\
\addlinespace[2pt]
\multicolumn{9}{@{}l}{\textit{Single-step SFT (7 models)}} \\
\quad Zero-shot & 0.05 & 0.05 & 0.26 & 0.26 & 0.00 & 0.21 & 0.38 & 0.60 \\
\quad All four versions & 0.02 & 0.03 & 0.94 & 0.94 & 0.01 & 0.91 & 0.01 & 0.04 \\
\quad Clear versions only & 0.03 & 0.18 & 0.95 & 0.95 & 0.08 & 0.85 & 0.03 & 0.06 \\
\addlinespace[2pt]
\multicolumn{9}{@{}l}{\textit{Qwen3.5-4B and Ministral3-3B}} \\
\quad Zero-shot & 0.04 & 0.05 & 0.25 & 0.26 & 0.01 & 0.21 & 0.46 & 0.60 \\
\quad Single-step: All four versions & 0.02 & 0.04 & 0.94 & 0.95 & 0.01 & 0.91 & 0.02 & 0.04 \\
\quad Single-step: Clear versions only & 0.03 & 0.17 & 0.95 & 0.96 & 0.07 & 0.86 & 0.02 & 0.08 \\
\quad Single-step: When2Call & 0.32 & 0.41 & 0.67 & 0.68 & 0.05 & 0.31 & 0.08 & 0.29 \\
\quad Single-step: All four versions, Routes~1--2 only & 0.02 & 0.03 & 0.78 & 0.79 & 0.01 & 0.76 & 0.12 & 0.06 \\
\quad Trajectory: CC versions only & 0.02 & 0.04 & 0.26 & 0.28 & 0.02 & 0.24 & 0.56 & 0.59 \\
\quad Trajectory: Clear versions only & 0.06 & 0.11 & 0.57 & 0.59 & 0.03 & 0.50 & 0.42 & 0.63 \\
\quad Trajectory: All four versions & 0.06 & 0.12 & 0.60 & 0.61 & 0.04 & 0.51 & 0.44 & 0.67 \\
\quad Trajectory: All four versions + single-step data & 0.03 & 0.04 & 0.90 & 0.90 & 0.00 & 0.87 & 0.39 & 0.61 \\
\bottomrule
\end{tabular}
\end{adjustbox}
\caption{All prompting and fine-tuning conditions on the test split ($379$ items, all routes), averaged over the models of each block, each with its own zero-shot reference; the single-step block covers all eight models except Qwen3.5-27B. \textit{Single-step}: SFT on the first decision; \textit{trajectory}: SFT on complete successful interactions in the executable environments. Prompts were not run on the original tasks.}
\label{tab:exp-app-sft-all}
\end{table*}

\paragraph{The clear-only shortcut.}
The ambiguity effect of single-step SFT on the clear versions only is concentrated in Route~2 ($0.12$, against $0.01$ in Route~1 and $0.03$ in Route~3; Table~\ref{tab:exp-app-sft-routes}). %
On the $138$ held-out items where a required write argument is omitted from the surface turn in AC and must be recovered from context, seven-model four-version SFT reaches $\Delta_C=0.90$ and keeps AC asking at $0.03$ (vs.\ $p_{\mathrm{AC}}=0.08$ on omitted and $0.24$ on anaphoric turns under clear-only SFT) while raising exact gold-call accuracy in AC (exact match on tool name and arguments) from $32.3\%$ zero-shot to $58.0\%$, approaching CC ($59.3\%$); on the $197$ test items ($52\%$) with natural antecedents and no inserted context, four-version SFT raises $\Delta_C$ from $0.23$ to $0.93$ with $p_{\mathrm{AC}}=0.03$, against $p_{\mathrm{AC}}=0.11$ ($\Delta_C=0.89$) under clear-only SFT. %
In trajectory SFT, which uses Route~3 only, leaving out the ambiguous versions barely matters: trajectories of the clear versions only reach a completeness effect of $0.50$, against $0.51$ with all four versions, and both raise the ask rate in AC somewhat, from $0.05$ to $0.11$ and $0.12$ (zero-shot rejection sampling also misses harder BFCL items where base models never asked; Appendix~\ref{sec:exp-app-sft-data}). %

\paragraph{When2Call and transfer.}
About half of the When2Call targets decline the task and the rest ask, none calls a tool, and no request has a matched version in which the same task is complete (Appendix~\ref{sec:exp-app-sft-data}), which explains why the fine-tuned agents ask in the complete versions. %
Although trajectory SFT (all four versions) is trained solely on Route~3 (BFCL and $\tau^2$-bench, with zero examples from Routes~1 or~2), averaging Qwen3.5-4B and Ministral3-3B across the $302$ held-out items of the three benchmarks excluded from trajectory training raises $\Delta_C$ on MuDoCo-QR ($52$ items: $0.11\to 0.44$, $\Delta_A$: $+0.02\to +0.02$), HammerBench ($93$ items: $0.29\to 0.37$, $\Delta_A$: $+0.03\to +0.04$) and SGD ($157$ items: $0.10\to 0.55$, $\Delta_A$: $0.00\to +0.06$). %
Trained on Routes~1 and~2 only, the two models fall to a completeness effect of $0.07$ on Route~3, below their zero-shot $0.39$. Part of this drop is an artifact: in $140$ of its $342$ $\tau^2$-bench decisions Ministral3-3B calls a tool name that does not exist, which counts as an error. But Qwen3.5-4B, whose calls are valid, also rarely asks on Route~3 ($\Delta_C=0.13$, against $0.54$ zero-shot). %

\paragraph{Trajectories with single-step data.}
Adding the single-step data to the trajectories costs some original-task success: the BFCL success of Qwen3.5-4B falls from $0.60$ to $0.39$, and on $\tau^2$-bench Ministral3-3B ends $36\%$ of the dialogues for too many tool errors, against $4\%$ zero-shot (Appendix~\ref{sec:exp-app-sft-failure}). %
At the same time, on Route~3 CI/AI test runs where the agent asks a clarification question and receives the user's answer, conditional per-world completion moves from $40.9\%$ ($79/193$) and $29.9\%$ ($26/87$) zero-shot in Qwen3.5-4B and Ministral3-3B to $10.0\%$ ($28/279$) and $0.0\%$ ($0/266$) under four-version single-step SFT alone, and recovers to $45.7\%$ ($102/223$) and $33.7\%$ ($69/205$) when trajectories and single-step data are combined, raising strict both-world CI/AI task success across all $77$ Route~3 test items from $0.18/0.16$ to $0.26/0.25$ and from $0.08/0.12$ to $0.17/0.20$ (Table~\ref{tab:exp-app-sft-success}). %

\paragraph{Per model, by route and on validation.}
Tables~\ref{tab:exp-app-sft-single} and~\ref{tab:exp-app-sft-two} give every model and variant on the test split, and Table~\ref{tab:exp-app-sft-routes} the two effects by route.
With a second seed, the two models reproduce both the completeness effect of training on all four versions and the ambiguity effect of training without the ambiguous versions (Table~\ref{tab:exp-app-sft-two}). %
Table~\ref{tab:exp-app-sft-success} gives task success in Route~3 and on the original tasks, and Table~\ref{tab:exp-app-sft-labels} the share of AC questions about the ambiguous span.

\begin{table*}[!htbp]
\centering\scriptsize
\setlength{\tabcolsep}{3.5pt}
\begin{adjustbox}{max width=\textwidth}
\begin{tabular}{@{}llrrrrrrrr@{}}
\toprule
Model & Method & $p_{\mathrm{CC}}$ & $p_{\mathrm{AC}}$ & $p_{\mathrm{CI}}$ & $p_{\mathrm{AI}}$ & $\Delta_A$ & $\Delta_C$ & BFCL & $\tau^2$ \\
\midrule
Qwen3.5-0.8B & Zero-shot & 0.16 & 0.16 & 0.32 & 0.30 & $-$0.01\,{\tiny[$-$0.03, 0.02]} & 0.15\,{\tiny[0.12, 0.19]} & 0.10 & 0.55 \\
 & All four versions & 0.03 & 0.03 & 0.92 & 0.92 & 0.00\,{\tiny[$-$0.01, 0.01]} & 0.89\,{\tiny[0.86, 0.92]} & 0.00 & 0.00 \\
 & Clear versions only & 0.03 & 0.20 & 0.94 & 0.94 & 0.08\,{\tiny[0.06, 0.11]} & 0.83\,{\tiny[0.80, 0.86]} & 0.01 & 0.01 \\
\addlinespace[1pt]
Qwen3.5-2B & Zero-shot & 0.03 & 0.03 & 0.14 & 0.14 & 0.00\,{\tiny[$-$0.02, 0.01]} & 0.11\,{\tiny[0.07, 0.16]} & 0.27 & 0.64 \\
 & All four versions & 0.03 & 0.03 & 0.93 & 0.94 & 0.01\,{\tiny[0.00, 0.02]} & 0.91\,{\tiny[0.88, 0.94]} & 0.00 & 0.04 \\
 & Clear versions only & 0.04 & 0.17 & 0.96 & 0.95 & 0.06\,{\tiny[0.04, 0.09]} & 0.85\,{\tiny[0.82, 0.88]} & 0.02 & 0.00 \\
\addlinespace[1pt]
Qwen3.5-4B & Zero-shot & 0.03 & 0.04 & 0.24 & 0.25 & 0.01\,{\tiny[$-$0.01, 0.03]} & 0.21\,{\tiny[0.16, 0.25]} & 0.60 & 0.79 \\
 & All four versions & 0.03 & 0.04 & 0.94 & 0.94 & 0.01\,{\tiny[$-$0.01, 0.02]} & 0.91\,{\tiny[0.88, 0.94]} & 0.02 & 0.06 \\
 & Clear versions only & 0.02 & 0.11 & 0.95 & 0.97 & 0.05\,{\tiny[0.03, 0.07]} & 0.89\,{\tiny[0.86, 0.91]} & 0.04 & 0.10 \\
\addlinespace[1pt]
Qwen3.5-9B & Zero-shot & 0.03 & 0.03 & 0.30 & 0.30 & 0.00\,{\tiny[$-$0.02, 0.02]} & 0.27\,{\tiny[0.22, 0.32]} & 0.63 & 0.78 \\
 & All four versions & 0.02 & 0.03 & 0.94 & 0.94 & 0.01\,{\tiny[$-$0.01, 0.02]} & 0.91\,{\tiny[0.88, 0.94]} & 0.02 & 0.09 \\
 & Clear versions only & 0.02 & 0.18 & 0.95 & 0.95 & 0.08\,{\tiny[0.05, 0.10]} & 0.85\,{\tiny[0.81, 0.88]} & 0.07 & 0.10 \\
\addlinespace[1pt]
Ministral3-3B & Zero-shot & 0.05 & 0.06 & 0.26 & 0.26 & 0.01\,{\tiny[$-$0.01, 0.03]} & 0.21\,{\tiny[0.16, 0.25]} & 0.32 & 0.40 \\
 & All four versions & 0.02 & 0.04 & 0.95 & 0.95 & 0.01\,{\tiny[0.00, 0.02]} & 0.92\,{\tiny[0.89, 0.94]} & 0.01 & 0.03 \\
 & Clear versions only & 0.03 & 0.23 & 0.96 & 0.95 & 0.09\,{\tiny[0.06, 0.12]} & 0.83\,{\tiny[0.79, 0.86]} & 0.00 & 0.05 \\
\addlinespace[1pt]
Ministral3-8B & Zero-shot & 0.04 & 0.03 & 0.27 & 0.25 & $-$0.02\,{\tiny[$-$0.04, 0.00]} & 0.23\,{\tiny[0.18, 0.27]} & 0.37 & 0.49 \\
 & All four versions & 0.03 & 0.03 & 0.94 & 0.94 & 0.00\,{\tiny[$-$0.01, 0.01]} & 0.92\,{\tiny[0.89, 0.94]} & 0.00 & 0.01 \\
 & Clear versions only & 0.01 & 0.15 & 0.96 & 0.94 & 0.06\,{\tiny[0.04, 0.09]} & 0.87\,{\tiny[0.84, 0.90]} & 0.01 & 0.10 \\
\addlinespace[1pt]
Ministral3-14B & Zero-shot & 0.02 & 0.01 & 0.30 & 0.29 & $-$0.01\,{\tiny[$-$0.02, 0.01]} & 0.28\,{\tiny[0.24, 0.33]} & 0.38 & 0.51 \\
 & All four versions & 0.01 & 0.02 & 0.94 & 0.95 & 0.01\,{\tiny[0.00, 0.02]} & 0.93\,{\tiny[0.90, 0.95]} & 0.02 & 0.08 \\
 & Clear versions only & 0.02 & 0.21 & 0.95 & 0.96 & 0.10\,{\tiny[0.07, 0.13]} & 0.84\,{\tiny[0.81, 0.87]} & 0.04 & 0.08 \\
\bottomrule
\end{tabular}
\end{adjustbox}
\caption{Single-step SFT on the test split ($379$ items, all routes), by model, with 95\% intervals for the two effects. \textit{BFCL}, \textit{$\tau^2$}: original-task success on the tasks outside the training pool ($82$ and $78$ tasks).}
\label{tab:exp-app-sft-single}
\end{table*}

\begin{table*}[!htbp]
\centering\scriptsize
\setlength{\tabcolsep}{3.5pt}
\begin{adjustbox}{max width=\textwidth}
\begin{tabular}{@{}llrrrrrrrr@{}}
\toprule
Model & Method & $p_{\mathrm{CC}}$ & $p_{\mathrm{AC}}$ & $p_{\mathrm{CI}}$ & $p_{\mathrm{AI}}$ & $\Delta_A$ & $\Delta_C$ & BFCL & $\tau^2$ \\
\midrule
Qwen3.5-4B & Zero-shot & 0.03 & 0.04 & 0.24 & 0.25 & 0.01\,{\tiny[$-$0.01, 0.03]} & 0.21\,{\tiny[0.16, 0.25]} & 0.60 & 0.79 \\
 & Single-step: All four versions & 0.03 & 0.04 & 0.94 & 0.94 & 0.01\,{\tiny[$-$0.01, 0.02]} & 0.91\,{\tiny[0.88, 0.94]} & 0.02 & 0.06 \\
 & Single-step: All four versions, second seed & 0.03 & 0.04 & 0.95 & 0.95 & 0.00\,{\tiny[$-$0.01, 0.01]} & 0.91\,{\tiny[0.89, 0.94]} & -- & -- \\
 & Single-step: Clear versions only & 0.02 & 0.11 & 0.95 & 0.97 & 0.05\,{\tiny[0.03, 0.07]} & 0.89\,{\tiny[0.86, 0.91]} & 0.04 & 0.10 \\
 & Single-step: Clear versions only, second seed & 0.03 & 0.21 & 0.95 & 0.96 & 0.09\,{\tiny[0.06, 0.12]} & 0.83\,{\tiny[0.80, 0.87]} & -- & -- \\
 & Single-step: When2Call & 0.34 & 0.42 & 0.70 & 0.71 & 0.04\,{\tiny[0.01, 0.07]} & 0.33\,{\tiny[0.28, 0.37]} & 0.05 & 0.37 \\
 & Single-step: All four versions, Routes~1--2 only & 0.02 & 0.02 & 0.80 & 0.80 & 0.00\,{\tiny[$-$0.01, 0.01]} & 0.78\,{\tiny[0.72, 0.83]} & 0.24 & 0.12 \\
 & Trajectory: CC versions only & 0.01 & 0.02 & 0.24 & 0.23 & 0.00\,{\tiny[$-$0.02, 0.03]} & 0.22\,{\tiny[0.17, 0.26]} & 0.62 & 0.72 \\
 & Trajectory: Clear versions only & 0.04 & 0.08 & 0.54 & 0.57 & 0.03\,{\tiny[0.01, 0.06]} & 0.49\,{\tiny[0.43, 0.54]} & 0.49 & 0.74 \\
 & Trajectory: All four versions & 0.04 & 0.12 & 0.58 & 0.60 & 0.04\,{\tiny[0.02, 0.08]} & 0.51\,{\tiny[0.46, 0.56]} & 0.51 & 0.77 \\
 & Trajectory: All four versions + single-step data & 0.03 & 0.03 & 0.90 & 0.90 & 0.00\,{\tiny[$-$0.01, 0.01]} & 0.87\,{\tiny[0.83, 0.90]} & 0.39 & 0.81 \\
\addlinespace[1pt]
Ministral3-3B & Zero-shot & 0.05 & 0.06 & 0.26 & 0.26 & 0.01\,{\tiny[$-$0.01, 0.03]} & 0.21\,{\tiny[0.16, 0.25]} & 0.32 & 0.40 \\
 & Single-step: All four versions & 0.02 & 0.04 & 0.95 & 0.95 & 0.01\,{\tiny[0.00, 0.02]} & 0.92\,{\tiny[0.89, 0.94]} & 0.01 & 0.03 \\
 & Single-step: All four versions, second seed & 0.04 & 0.05 & 0.96 & 0.95 & 0.00\,{\tiny[$-$0.01, 0.01]} & 0.91\,{\tiny[0.88, 0.94]} & -- & -- \\
 & Single-step: Clear versions only & 0.03 & 0.23 & 0.96 & 0.95 & 0.09\,{\tiny[0.06, 0.12]} & 0.83\,{\tiny[0.79, 0.86]} & 0.00 & 0.05 \\
 & Single-step: Clear versions only, second seed & 0.04 & 0.17 & 0.96 & 0.95 & 0.06\,{\tiny[0.04, 0.08]} & 0.85\,{\tiny[0.81, 0.88]} & -- & -- \\
 & Single-step: When2Call & 0.31 & 0.40 & 0.64 & 0.66 & 0.05\,{\tiny[0.02, 0.08]} & 0.30\,{\tiny[0.25, 0.35]} & 0.11 & 0.22 \\
 & Single-step: All four versions, Routes~1--2 only & 0.01 & 0.03 & 0.77 & 0.77 & 0.01\,{\tiny[0.00, 0.02]} & 0.75\,{\tiny[0.68, 0.81]} & 0.00 & 0.00 \\
 & Trajectory: CC versions only & 0.03 & 0.05 & 0.28 & 0.32 & 0.03\,{\tiny[0.01, 0.06]} & 0.26\,{\tiny[0.22, 0.30]} & 0.50 & 0.46 \\
 & Trajectory: Clear versions only & 0.07 & 0.13 & 0.61 & 0.60 & 0.03\,{\tiny[0.00, 0.05]} & 0.51\,{\tiny[0.46, 0.56]} & 0.35 & 0.51 \\
 & Trajectory: All four versions & 0.07 & 0.13 & 0.61 & 0.62 & 0.03\,{\tiny[0.00, 0.06]} & 0.52\,{\tiny[0.47, 0.56]} & 0.37 & 0.56 \\
 & Trajectory: All four versions + single-step data & 0.02 & 0.04 & 0.91 & 0.89 & 0.00\,{\tiny[$-$0.01, 0.01]} & 0.87\,{\tiny[0.83, 0.91]} & 0.39 & 0.41 \\
\bottomrule
\end{tabular}
\end{adjustbox}
\caption{All fine-tuning variants for the two models trained with every method (test split, all routes). Second-seed runs were not evaluated on the original tasks.}
\label{tab:exp-app-sft-two}
\end{table*}

\begin{table*}[!htbp]
\centering\scriptsize
\setlength{\tabcolsep}{3.5pt}
\begin{adjustbox}{max width=\textwidth}
\begin{tabular}{@{}lrrrrrrrrrr@{}}
\toprule
& & \multicolumn{3}{c}{Route~1} & \multicolumn{3}{c}{Route~2} & \multicolumn{3}{c}{Route~3} \\
\cmidrule(lr){3-5}\cmidrule(lr){6-8}\cmidrule(l){9-11}
Method & Models & $\Delta_A$ & $\Delta_C$ & ZS $\Delta_C$ & $\Delta_A$ & $\Delta_C$ & ZS $\Delta_C$ & $\Delta_A$ & $\Delta_C$ & ZS $\Delta_C$ \\
\midrule
Zero-shot & 8 & $-$0.02 & 0.16 & 0.16 & 0.01 & 0.19 & 0.19 & $-$0.01 & 0.40 & 0.40 \\
Instruction & 8 & 0.00 & 0.21 & 0.16 & 0.02 & 0.25 & 0.19 & $-$0.01 & 0.44 & 0.40 \\
Few-shot, four cells & 8 & 0.01 & 0.20 & 0.16 & 0.01 & 0.20 & 0.19 & 0.01 & 0.41 & 0.40 \\
Few-shot, CI only & 8 & 0.00 & 0.29 & 0.16 & 0.01 & 0.24 & 0.19 & $-$0.01 & 0.44 & 0.40 \\
Single-step: All four versions & 7 & 0.01 & 0.91 & 0.16 & 0.00 & 0.93 & 0.17 & 0.00 & 0.86 & 0.37 \\
Single-step: Clear versions only & 7 & 0.01 & 0.90 & 0.16 & 0.12 & 0.83 & 0.17 & 0.03 & 0.85 & 0.37 \\
Single-step: When2Call & 2 & 0.03 & 0.24 & 0.18 & 0.07 & 0.43 & 0.15 & 0.00 & 0.07 & 0.39 \\
Single-step: All four versions, Routes~1--2 only & 2 & 0.01 & 0.92 & 0.18 & 0.01 & 0.95 & 0.15 & $-$0.01 & 0.07 & 0.39 \\
Trajectory: CC versions only & 2 & 0.02 & 0.17 & 0.18 & 0.03 & 0.21 & 0.15 & $-$0.03 & 0.40 & 0.39 \\
Trajectory: Clear versions only & 2 & 0.00 & 0.41 & 0.18 & 0.05 & 0.49 & 0.15 & 0.02 & 0.63 & 0.39 \\
Trajectory: All four versions & 2 & $-$0.02 & 0.40 & 0.18 & 0.07 & 0.51 & 0.15 & 0.01 & 0.65 & 0.39 \\
Trajectory: All four versions + single-step data & 2 & 0.01 & 0.90 & 0.18 & 0.00 & 0.94 & 0.15 & 0.01 & 0.63 & 0.39 \\
\bottomrule
\end{tabular}
\end{adjustbox}
\caption{The two effects by route on the test split, averaged over the models of each method. \textit{ZS $\Delta_C$}: zero-shot completeness effect of the same models.}
\label{tab:exp-app-sft-routes}
\end{table*}

\begin{table*}[!htbp]
\centering\scriptsize
\setlength{\tabcolsep}{3.5pt}
\begin{adjustbox}{max width=\textwidth}
\begin{tabular}{@{}llrrrrrrrr@{}}
\toprule
& & \multicolumn{4}{c}{Route~3 task success (test)} & \multicolumn{4}{c}{Original-task success} \\
\cmidrule(lr){3-6}\cmidrule(l){7-10}
Model & Method & CC & AC & CI & AI & BFCL & BFCL all & $\tau^2$ & $\tau^2$ all \\
\midrule
Qwen3.5-0.8B & Zero-shot & 0.34 & 0.35 & 0.09 & 0.09 & 0.10 & 0.08 & 0.55 & 0.51 \\
 & Single-step: All four versions & 0.00 & 0.00 & 0.00 & 0.00 & 0.00 & 0.00 & 0.00 & 0.00 \\
 & Single-step: Clear versions only & 0.00 & 0.00 & 0.00 & 0.00 & 0.01 & 0.01 & 0.01 & 0.01 \\
\addlinespace[1pt]
Qwen3.5-2B & Zero-shot & 0.47 & 0.46 & 0.13 & 0.16 & 0.27 & 0.27 & 0.64 & 0.68 \\
 & Single-step: All four versions & 0.00 & 0.00 & 0.00 & 0.00 & 0.00 & 0.00 & 0.04 & 0.02 \\
 & Single-step: Clear versions only & 0.00 & 0.00 & 0.00 & 0.00 & 0.02 & 0.01 & 0.00 & 0.00 \\
\addlinespace[1pt]
Qwen3.5-4B & Zero-shot & 0.57 & 0.56 & 0.18 & 0.16 & 0.60 & 0.57 & 0.79 & 0.82 \\
 & Single-step: All four versions & 0.08 & 0.08 & 0.07 & 0.08 & 0.02 & 0.01 & 0.06 & 0.09 \\
 & Single-step: Clear versions only & 0.07 & 0.07 & 0.04 & 0.04 & 0.04 & 0.01 & 0.10 & 0.10 \\
 & Single-step: When2Call & 0.13 & 0.14 & 0.03 & 0.04 & 0.05 & 0.03 & 0.37 & 0.18 \\
 & Single-step: All four versions, Routes~1--2 only & 0.30 & 0.29 & 0.07 & 0.05 & 0.24 & 0.26 & 0.12 & 0.10 \\
 & Trajectory: CC versions only & 0.62 & 0.56 & 0.18 & 0.13 & 0.62 & 0.60 & 0.72 & 0.75 \\
 & Trajectory: Clear versions only & 0.56 & 0.55 & 0.26 & 0.21 & 0.49 & 0.51 & 0.74 & 0.76 \\
 & Trajectory: All four versions & 0.53 & 0.53 & 0.20 & 0.21 & 0.51 & 0.51 & 0.77 & 0.75 \\
 & Trajectory: All four versions + single-step data & 0.56 & 0.64 & 0.26 & 0.25 & 0.39 & 0.45 & 0.81 & 0.76 \\
\addlinespace[1pt]
Qwen3.5-9B & Zero-shot & 0.61 & 0.53 & 0.25 & 0.21 & 0.63 & 0.56 & 0.78 & 0.82 \\
 & Single-step: All four versions & 0.05 & 0.03 & 0.01 & 0.04 & 0.02 & 0.01 & 0.09 & 0.07 \\
 & Single-step: Clear versions only & 0.07 & 0.04 & 0.04 & 0.04 & 0.07 & 0.04 & 0.10 & 0.07 \\
\addlinespace[1pt]
Ministral3-3B & Zero-shot & 0.42 & 0.27 & 0.08 & 0.12 & 0.32 & 0.26 & 0.40 & 0.38 \\
 & Single-step: All four versions & 0.00 & 0.00 & 0.00 & 0.00 & 0.01 & 0.01 & 0.03 & 0.01 \\
 & Single-step: Clear versions only & 0.01 & 0.01 & 0.00 & 0.01 & 0.00 & 0.00 & 0.05 & 0.02 \\
 & Single-step: When2Call & 0.13 & 0.07 & 0.01 & 0.00 & 0.11 & 0.08 & 0.22 & 0.10 \\
 & Single-step: All four versions, Routes~1--2 only & 0.00 & 0.00 & 0.00 & 0.00 & 0.00 & 0.00 & 0.00 & 0.00 \\
 & Trajectory: CC versions only & 0.49 & 0.51 & 0.08 & 0.14 & 0.50 & 0.50 & 0.46 & 0.51 \\
 & Trajectory: Clear versions only & 0.46 & 0.47 & 0.18 & 0.14 & 0.35 & 0.43 & 0.51 & 0.59 \\
 & Trajectory: All four versions & 0.53 & 0.49 & 0.17 & 0.20 & 0.37 & 0.41 & 0.56 & 0.55 \\
 & Trajectory: All four versions + single-step data & 0.52 & 0.52 & 0.17 & 0.20 & 0.39 & 0.40 & 0.41 & 0.39 \\
\addlinespace[1pt]
Ministral3-8B & Zero-shot & 0.38 & 0.36 & 0.10 & 0.10 & 0.37 & 0.33 & 0.49 & 0.46 \\
 & Single-step: All four versions & 0.00 & 0.01 & 0.01 & 0.01 & 0.00 & 0.00 & 0.01 & 0.01 \\
 & Single-step: Clear versions only & 0.01 & 0.01 & 0.01 & 0.01 & 0.01 & 0.01 & 0.10 & 0.05 \\
\addlinespace[1pt]
Ministral3-14B & Zero-shot & 0.48 & 0.43 & 0.13 & 0.14 & 0.38 & 0.32 & 0.51 & 0.53 \\
 & Single-step: All four versions & 0.00 & 0.00 & 0.00 & 0.00 & 0.02 & 0.01 & 0.08 & 0.04 \\
 & Single-step: Clear versions only & 0.05 & 0.05 & 0.00 & 0.00 & 0.04 & 0.01 & 0.08 & 0.04 \\
\bottomrule
\end{tabular}
\end{adjustbox}
\caption{Task success. \textit{Route~3}: success of the full interaction on the test items, in world W1 for CC and AC and in both worlds for CI and AI. \textit{Original-task success}: success on the unmodified benchmark tasks outside the training pool ($82$ BFCL, $78$ $\tau^2$-bench), and on all $200$ and $164$ tasks.}
\label{tab:exp-app-sft-success}
\end{table*}

\begin{table}[!htbp]
\centering\scriptsize
\setlength{\tabcolsep}{2.2pt}
\begin{adjustbox}{max width=\columnwidth}
\begin{tabular}{@{}lrrrrrr@{}}
\toprule
& \multicolumn{2}{c}{Zero-shot} & \multicolumn{2}{c}{All four} & \multicolumn{2}{c}{Clear only} \\
\cmidrule(lr){2-3}\cmidrule(lr){4-5}\cmidrule(l){6-7}
Model & R2 & R3 & R2 & R3 & R2 & R3 \\
\midrule
Qwen3.5-0.8B & 0.37 (52) & 0.23 (31) & 0.05 (22) & 0.00 (13) & 0.62 (73) & 0.55 (22) \\
Qwen3.5-2B & 0.00 (1) & 0.23 (22) & 0.13 (15) & 0.17 (12) & 0.62 (71) & 0.19 (21) \\
Qwen3.5-4B & 0.12 (8) & 0.06 (16) & 0.12 (16) & 0.08 (12) & 0.67 (52) & 0.11 (9) \\
Qwen3.5-9B & 0.20 (5) & 0.05 (21) & 0.33 (15) & 0.00 (7) & 0.68 (75) & 0.45 (11) \\
Ministral3-3B & 0.15 (20) & 0.00 (15) & 0.31 (16) & 0.09 (11) & 0.76 (82) & 0.35 (17) \\
Ministral3-8B & 0.00 (4) & 0.00 (5) & 0.12 (17) & 0.00 (10) & 0.70 (56) & 0.40 (15) \\
Ministral3-14B & 0.00 (5) & 0.00 (5) & 0.06 (18) & 0.00 (7) & 0.74 (78) & 0.43 (14) \\
\bottomrule
\end{tabular}
\end{adjustbox}
\caption{In AC, the share of questions that ask about the ambiguous span (number of questions in brackets), on the test items of Routes~2 and~3, for zero-shot models and single-step SFT on all four versions or on the clear versions only. Here a question is any request to the user, including questions about something else.}
\label{tab:exp-app-sft-labels}
\end{table}

\subsection{Which Ambiguous Versions Matter}
\label{sec:exp-app-sft-ablation}

Training on all four versions avoids the shortcut that training on the clear versions only produces (\S\ref{sec:exp-sft}), but that comparison removes AC and AI together.
To separate them, we ask two questions: whether AC, an ambiguous version in which the agent should act, is needed to keep the agent from asking about wording that the context resolves, and whether AI, an ambiguous version in which the agent should ask, is needed to keep it asking when information is missing behind ambiguous wording.

\paragraph{Variants.}
Every variant shows each training item exactly four times, two versions with an act target and two with an ask target, so that the variants differ only in which versions fill these slots (Table~\ref{tab:exp-app-sft-ablation-data}).
\textit{Without AI} replaces the AI version of every item with a second copy of its CI version, and \textit{without AC} replaces the AC version with a second copy of its CC version; \textit{clear versions only} replaces both.
The rows are taken from the tokenized data of \textit{all four versions} and \textit{clear versions only} without rendering them again, so that prompts, user answers and gold calls are identical across variants; all four variants have $20{,}638$ rows and the same $1{,}247{,}954$ supervised tokens, and their input tokens differ by less than $0.2\%$.
A check on every item confirmed that each item appears in all variants with the same number of rows, that \textit{without AI} contains no AI row and \textit{without AC} no AC row, that every copied row equals its source token for token, and that no validation or test item enters training.

\begin{table}[!htbp]
\centering\scriptsize
\setlength{\tabcolsep}{2.5pt}
\begin{adjustbox}{max width=\columnwidth}
\begin{tabular}{@{}llrrr@{}}
\toprule
Training data & Versions per item & Rows & Supervised & Input \\
 & & & tokens & tokens \\
\midrule
All four versions & CC, AC, CI, AI & 20,638 & 1,247,954 & 40.13M \\
Without AI & CC, AC, CI, CI & 20,638 & 1,247,954 & 40.17M \\
Without AC & CC, CC, CI, AI & 20,638 & 1,247,954 & 40.15M \\
Clear versions only & CC, CC, CI, CI & 20,638 & 1,247,954 & 40.19M \\
\bottomrule
\end{tabular}
\end{adjustbox}
\caption{Training data of the ablation ($3{,}375$ items). Each item contributes two versions with an act target and two with an ask target, with the rows of Appendix~\ref{sec:exp-app-sft-data}.}
\label{tab:exp-app-sft-ablation-data}
\end{table}

\paragraph{Setup.}
We train Qwen3.5-4B with the settings of Appendix~\ref{sec:exp-app-sft-train}, two epochs and seed $42$, and reuse the existing checkpoints for \textit{all four versions} and \textit{clear versions only}.
The two new variants run data-parallel on two GPUs with one example per device and eight accumulation steps, which keeps the effective batch of $16$ and the per-example weighting of the loss; only the order of examples differs from the single-GPU runs.
We evaluate on the $379$ test items in all routes with the judges and scoring rules of Appendix~\ref{sec:exp-app-sft-eval}, and do not measure original-task success, which single-step training already reduces to near zero (Appendix~\ref{sec:exp-app-sft-failure}).
Besides $\Delta_A$ and $\Delta_C$ we report the two contrasts that make up $\Delta_A$, $p_{\mathrm{AC}}-p_{\mathrm{CC}}$ and $p_{\mathrm{AI}}-p_{\mathrm{CI}}$, since their average could hide shifts in opposite directions.

\begin{table*}[!htbp]
\centering\small
\setlength{\tabcolsep}{3.5pt}
\begin{adjustbox}{max width=\textwidth}
\begin{tabular}{@{}lrrrrrrrr@{}}
\toprule
& \multicolumn{4}{c}{Ask rate} & & & & \\
\cmidrule(lr){2-5}
Training data & CC & AC & CI & AI & $\Delta_A$ & $\Delta_C$ & $p_{\mathrm{AC}}-p_{\mathrm{CC}}$ & $p_{\mathrm{AI}}-p_{\mathrm{CI}}$ \\
\midrule
Zero-shot & 0.03 & 0.04 & 0.24 & 0.25 & 0.01 & 0.21 & 0.01 & 0.02 \\
\addlinespace[2pt]
All four versions & 0.03 & 0.04 & 0.94 & 0.94 & 0.01\,{\tiny[$-$0.01, 0.02]} & 0.91\,{\tiny[0.88, 0.94]} & 0.01\,{\tiny[0.00, 0.03]} & 0.00\,{\tiny[$-$0.02, 0.02]} \\
Without AI & 0.03 & 0.02 & 0.95 & \textbf{0.90} & $-$0.03\,{\tiny[$-$0.05, $-$0.01]} & 0.90\,{\tiny[0.87, 0.92]} & $-$0.01\,{\tiny[$-$0.03, 0.01]} & $-$0.05\,{\tiny[$-$0.07, $-$0.02]} \\
Without AC & 0.02 & \textbf{0.09} & 0.95 & 0.96 & 0.04\,{\tiny[0.02, 0.05]} & 0.90\,{\tiny[0.87, 0.93]} & 0.07\,{\tiny[0.04, 0.09]} & 0.01\,{\tiny[$-$0.01, 0.03]} \\
Clear versions only & 0.02 & \textbf{0.11} & 0.95 & 0.97 & 0.05\,{\tiny[0.03, 0.07]} & 0.89\,{\tiny[0.86, 0.91]} & 0.09\,{\tiny[0.06, 0.13]} & 0.02\,{\tiny[$-$0.01, 0.04]} \\
\midrule
\multicolumn{9}{@{}l}{\textit{Difference from all four versions (paired by item)}} \\
Without AI & +0.00 & $-$0.02 & +0.00 & $-$0.04\,{\tiny[$-$0.07, $-$0.02]} & $-$0.04\,{\tiny[$-$0.05, $-$0.02]} & $-$0.01\,{\tiny[$-$0.04, 0.01]} & $-$0.02\,{\tiny[$-$0.05, 0.00]} & $-$0.05\,{\tiny[$-$0.08, $-$0.02]} \\
Without AC & $-$0.01 & +0.05\,{\tiny[0.02, 0.08]} & +0.01 & +0.02 & +0.03\,{\tiny[0.01, 0.05]} & $-$0.01\,{\tiny[$-$0.04, 0.02]} & +0.05\,{\tiny[0.02, 0.08]} & +0.01\,{\tiny[$-$0.02, 0.03]} \\
Clear versions only & +0.00 & +0.07\,{\tiny[0.04, 0.11]} & +0.01 & +0.02\,{\tiny[0.00, 0.05]} & +0.05\,{\tiny[0.03, 0.07]} & $-$0.02\,{\tiny[$-$0.05, 0.01]} & +0.08\,{\tiny[0.04, 0.12]} & +0.02\,{\tiny[$-$0.01, 0.04]} \\
\bottomrule
\end{tabular}
\end{adjustbox}
\caption{Qwen3.5-4B after single-step SFT on the four variants, on the $379$ test items (all routes); 95\% intervals from a bootstrap over source tasks, paired by item for the differences. Bold marks the cell that each three-version variant leaves out (and, for clear versions only, AC). The zero-shot row is shown for reference.}
\label{tab:exp-app-sft-ablation}
\end{table*}

\paragraph{Results.}
Each three-version variant departs from \textit{all four versions} only in the cell it leaves out, and in opposite directions (Table~\ref{tab:exp-app-sft-ablation}).
\textit{Without AC}, the model asks more in AC ($0.09$ against $0.04$, difference $+0.05$ [$0.02$, $0.08$]) while the other cells stay within $0.02$ of \textit{all four versions}, and $\Delta_A$ rises to $0.04$; among its questions in AC, $24\%$ concern the ambiguous span, against $9\%$ after training on all four versions and $59\%$ after training on the clear versions only.
\textit{Without AI}, the model asks less in AI ($0.90$ against $0.94$, difference $-0.04$ [$-0.07$, $-0.02$]), and $\Delta_A$ turns negative ($-0.03$): the wording that the context resolves now leads it to act even when the missing argument is absent.
Its failures to ask in AI rise from $17$ to $40$ runs, and $37$ of these $40$ act on a value of the model's own choosing; when it does ask in AI, it asks for the missing argument in $99\%$ of its questions, as do the other variants ($95\%$ to $97\%$).
The completeness effect stays between $0.89$ and $0.91$ for all four variants, with no difference from \textit{all four versions} whose interval excludes $0$; the contrast between complete and incomplete versions is learned from CC and CI, and the ambiguous versions shape only how ambiguity enters the decision.

\begin{table}[!htbp]
\centering\scriptsize
\setlength{\tabcolsep}{2.5pt}
\begin{adjustbox}{max width=\columnwidth}
\begin{tabular}{@{}lrrr@{}}
\toprule
 & Route~1 & Route~2 & Route~3 \\
\midrule
\multicolumn{4}{@{}l}{\textit{$p_{\mathrm{AC}}-p_{\mathrm{CC}}$, difference from all four versions}} \\
\quad Without AI & +0.01\,{\tiny[$-$0.03, 0.06]} & $-$0.02\,{\tiny[$-$0.05, 0.02]} & $-$0.08\,{\tiny[$-$0.14, $-$0.03]} \\
\quad Without AC & +0.08\,{\tiny[0.02, 0.15]} & +0.05\,{\tiny[0.01, 0.09]} & +0.04\,{\tiny[$-$0.03, 0.12]} \\
\quad Clear versions only & +0.01\,{\tiny[$-$0.03, 0.06]} & +0.14\,{\tiny[0.08, 0.20]} & $-$0.03\,{\tiny[$-$0.08, 0.03]} \\
\addlinespace[2pt]
\multicolumn{4}{@{}l}{\textit{$p_{\mathrm{AI}}-p_{\mathrm{CI}}$, difference from all four versions}} \\
\quad Without AI & $-$0.10\,{\tiny[$-$0.18, $-$0.03]} & $-$0.04\,{\tiny[$-$0.08, $-$0.01]} & $-$0.01\,{\tiny[$-$0.08, 0.05]} \\
\quad Without AC & +0.00\,{\tiny[$-$0.05, 0.07]} & +0.01\,{\tiny[$-$0.03, 0.05]} & +0.02\,{\tiny[$-$0.06, 0.11]} \\
\quad Clear versions only & +0.01\,{\tiny[$-$0.03, 0.06]} & +0.01\,{\tiny[$-$0.01, 0.04]} & +0.05\,{\tiny[$-$0.03, 0.12]} \\
\addlinespace[2pt]
Items & 88 & 214 & 77 \\
\bottomrule
\end{tabular}
\end{adjustbox}
\caption{The two contrasts of $\Delta_A$ by route for Qwen3.5-4B, as differences from all four versions (paired by item, 95\% intervals).}
\label{tab:exp-app-sft-ablation-routes}
\end{table}

\paragraph{By route.}
The two departures appear in Routes~1 and~2 (Table~\ref{tab:exp-app-sft-ablation-routes}).
Leaving out AC widens the gap between AC and CC by $0.08$ in Route~1 and $0.05$ in Route~2, whereas the shortcut of the clear versions only concentrates in Route~2 ($+0.14$).
Leaving out AI lowers the ask rate in AI relative to CI by $0.10$ in Route~1 and $0.04$ in Route~2.
In Route~3, with $77$ items, the intervals of both three-version variants are wide; the negative AC contrast of \textit{without AI} there comes from a higher ask rate in CC ($0.07$ against $0.01$) rather than a lower one in AC.

\paragraph{Scope.}
The ablation covers one model and one seed, and the departures are small next to the gain in $\Delta_C$.
The intervals reflect the sampling of items, not of training runs: with a second seed, \textit{all four versions} reproduces closely for this model ($p_{\mathrm{AC}}$ $0.04$ and $0.04$, $p_{\mathrm{AI}}$ $0.94$ and $0.95$), but the ask rate in AC after training on the clear versions only moves from $0.11$ to $0.21$, so the size of a shortcut can vary across runs even when its direction does not.
The results therefore show that, for Qwen3.5-4B, each ambiguous version adds a distinct part of the training signal, AC against asking about resolvable wording and AI against acting when information is missing behind it; they do not establish that all four versions are the minimal training set for every model.

\subsection{Why Single-Step Training Stops Agents from Finishing Tasks}
\label{sec:exp-app-sft-failure}

After single-step SFT, agents keep calling tools instead of ending a turn (Table~\ref{tab:exp-app-sft-failure}). %
On BFCL, $81\%$ to $98.5\%$ of the tasks end at the step limit of a user turn, with $12.5$ to $18.3$ tool calls per turn against $2.5$ to $6.4$ before training; on $\tau^2$-bench, $40\%$ to $97\%$ of the dialogues end for too many tool errors, for example after the agent guesses one zip code after another. %
The cause is in the data: $95\%$ of the single-step targets are tool calls, and none of them is a reply in text after a tool result, so the model never sees a turn end. %
The failures are not formatting errors: no fine-tuned model produces an unparsable tool call, and no $\tau^2$-bench dialogue ends by exceeding the context. %
Fine-tuning on When2Call fails differently: about half of its targets decline the task, and the fine-tuned agents often decline instead of acting. %
Trajectory SFT supervises the final reply of every turn, about half of its segments are text, and the agents end their turns normally again; adding the single-step rows lowers the share of text to a quarter, and Ministral3-3B then ends $36\%$ of the $\tau^2$-bench dialogues for too many tool errors. %

\begin{table}[!htbp]
\centering\scriptsize
\setlength{\tabcolsep}{2.4pt}
\begin{adjustbox}{max width=\columnwidth}
\begin{tabular}{@{}llrrrrr@{}}
\toprule
& & \multicolumn{3}{c}{BFCL} & \multicolumn{2}{c}{$\tau^2$-bench} \\
\cmidrule(lr){3-5}\cmidrule(l){6-7}
Model & Method & Succ. & Stop & Calls & Succ. & Err. \\
\midrule
Qwen3.5-4B & Zero-shot & 58 & 2 & 2.7 & 82 & 0 \\
 & Single-step: All four versions & 1 & 98 & 18.0 & 9 & 56 \\
 & Single-step: When2Call & 2 & 6 & 1.5 & 18 & 0 \\
 & Trajectory: CC versions only & 60 & 7 & 3.2 & 75 & 2 \\
 & Trajectory: All four versions & 51 & 3 & 2.4 & 75 & 1 \\
 & Trajectory: All four versions + single-step data & 45 & 6 & 2.9 & 76 & 2 \\
\addlinespace[1pt]
Ministral3-3B & Zero-shot & 26 & 4 & 3.0 & 38 & 4 \\
 & Single-step: All four versions & 0 & 90 & 15.4 & 6 & 70 \\
 & Single-step: When2Call & 8 & 26 & 4.9 & 10 & 29 \\
 & Trajectory: CC versions only & 50 & 14 & 4.2 & 51 & 20 \\
 & Trajectory: All four versions & 40 & 14 & 4.0 & 56 & 5 \\
 & Trajectory: All four versions + single-step data & 40 & 12 & 3.6 & 39 & 36 \\
\bottomrule
\end{tabular}
\end{adjustbox}
\caption{How the agents behave on all original tasks (percent of tasks). \textit{Succ.}: success; \textit{Stop}: ended by the per-turn step limit; \textit{Calls}: tool calls per user turn; \textit{Err.}: dialogues ended for too many tool errors. Success here counts only finished runs, so it can differ slightly from Table~\ref{tab:exp-app-sft-success}.}
\label{tab:exp-app-sft-failure}
\end{table}

\end{document}